\ifx\pdfminorversion\undefined\else\pdfminorversion=7\fi
\RequirePackage{fix-cm}
\documentclass[10pt]{article}
\usepackage{iftex}
\ifPDFTeX
  \usepackage[T1]{fontenc}
  \usepackage[utf8]{inputenc}
\fi
\usepackage{textcomp}

\let\OriginalAddContentsLine\addcontentsline

\PassOptionsToPackage{sort&compress}{natbib}
\usepackage[preprint]{tmlr}
\setcitestyle{numbers,square,citesep={,}}

\let\addcontentsline\OriginalAddContentsLine

\usepackage{mathtools}

\usepackage{newtxtext,newtxmath}

\usepackage{amsmath}
\makeatletter
\@ifpackageloaded{newtxmath}{}{\usepackage{amsfonts}}
\makeatother
\usepackage{bm}

\def\figref#1{figure~\ref{#1}}

\def\secref#1{section~\ref{#1}}

\def\eqref#1{equation~\ref{#1}}

\def\1{\bm{1}}

\makeatletter
\@ifundefined{mathsfit}{%
  \DeclareMathAlphabet{\mathsfit}{\encodingdefault}{\sfdefault}{m}{sl}%
  \SetMathAlphabet{\mathsfit}{bold}{\encodingdefault}{\sfdefault}{bx}{n}%
}{}
\makeatother

\makeatletter
\@ifundefined{argmax}{}{}
\@ifundefined{argmin}{}{}

\@ifundefined{sign}{}{}
\@ifundefined{Tr}{}{}
\makeatother

\ifPDFTeX
  \usepackage[protrusion=false,expansion=false,nopatch=eqnum]{microtype}
  \DisableLigatures[-]{encoding = T1, family = tt*}
\fi
\ifXeTeX
\fi
\usepackage{xspace}
\usepackage{hyperref}
\hypersetup{
    hidelinks,
    linktoc=all,
    bookmarksnumbered=true,
    bookmarksopen=true
}

\usepackage{url}
\usepackage{graphicx}
\usepackage{xcolor}
\usepackage{colortbl}
\usepackage{array}
\usepackage{longtable}
\usepackage{multirow}
\usepackage{makecell}
\usepackage{tikz}
\usetikzlibrary{arrows.meta,positioning,fit,calc}
\usepackage{enumitem,tabularx,booktabs}

\DeclareRobustCommand{\tblyes}{\tikz[baseline=-0.42ex]\filldraw[black,line width=0.42pt] (0,0) circle (0.58ex);}
\DeclareRobustCommand{\tblhalf}{\tikz[baseline=-0.42ex]{\draw[black,line width=0.42pt] (0,0) circle (0.58ex);\fill[black] (0,0.58ex) arc (90:270:0.58ex) -- cycle;}}
\DeclareRobustCommand{\tblno}{\tikz[baseline=-0.42ex]\draw[black,line width=0.42pt] (0,0) circle (0.58ex);}
\makeatletter
\let\OrigLTMakecaption\LT@makecaption
\def\LT@makecaption#1#2#3{\OrigLTMakecaption{#1}{\normalsize #2}{\normalsize #3}}
\makeatother
\newcolumntype{Y}{>{\raggedright\arraybackslash}X}

\fancypagestyle{firstpage}{%
  \fancyhf{}%
  \fancyhead[C]{\raisebox{-0.30in}[0pt][0pt]{\includegraphics[width=\textwidth]{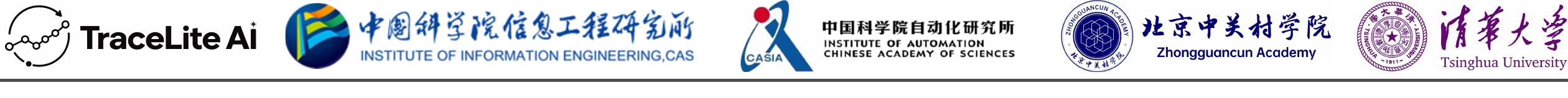}}}%
  \fancyfoot[C]{\thepage}%
}

\usepackage[most]{tcolorbox}
\definecolor{tlBlue}{HTML}{3B69AE}
\definecolor{tlFrame}{HTML}{8FAFD6}
\definecolor{tlFill}{HTML}{FBFBFE}
\definecolor{tlIcon}{HTML}{24292F}
\definecolor{failFrame}{HTML}{E03E5C}
\definecolor{failFill}{HTML}{FFF5F7}
\definecolor{passFrame}{HTML}{2B42B0}
\definecolor{passFill}{HTML}{F4F7FF}
\definecolor{tblBanner}{HTML}{EBF1F9}
\definecolor{tblPrimary}{HTML}{F3F7FD}
\definecolor{tblSub}{HTML}{526071}

\renewenvironment{abstract}{%
  \vskip 0pt
  \begin{tcolorbox}[enhanced, colback=tlFill, colframe=tlFrame, boxrule=0.6pt,
    arc=2.5mm, left=4.5mm, right=4.5mm, top=2.0mm, bottom=2.2mm]
  \centerline{\large\bfseries\color{tlBlue} Abstract}\par\vspace{0.4ex}%
}{\par\end{tcolorbox}\vskip 0.6ex}

\newlength{\iconsize}
\newcommand{\iconmail}{\tikz[baseline=0pt,x=\iconsize,y=\iconsize]{%
  \fill[tlIcon,rounded corners=0.05\iconsize] (0,-0.02) rectangle (1,0.72);
  \draw[white,line width=0.07\iconsize,line join=round] (0.07,0.65) -- (0.5,0.30) -- (0.93,0.65);}}
\newcommand{\iconweb}{\tikz[baseline=0pt,x=\iconsize,y=\iconsize]{%
  \fill[tlIcon] (0.5,0.35) circle (0.5);
  \begin{scope}
    \clip (0.5,0.35) circle (0.5);
    \draw[white,line width=0.07\iconsize] (0.5,0.35) ellipse (0.21 and 0.5);
    \draw[white,line width=0.07\iconsize] (0,0.35) -- (1,0.35);
    \draw[white,line width=0.07\iconsize] (0,0.61) -- (1,0.61);
    \draw[white,line width=0.07\iconsize] (0,0.09) -- (1,0.09);
  \end{scope}}}
\newcommand{\icongithub}{\raisebox{-0.15\iconsize}{\includegraphics[height=\iconsize]{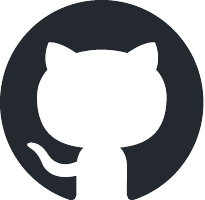}}}
\newcommand{\contactline}[3]{\noindent\makebox[1.0em][c]{#1}\hspace{0.45em}\textbf{#2:}~#3\par}

\newcommand{\bench}{TwinEnv-Bench\xspace}

\newcommand{\passat}[1]{\text{Pass@}#1\xspace}
\newcommand{\passhat}[1]{\text{Pass}^{#1}\xspace}
\def\tabref#1{Table~\ref{#1}}
\def\figref#1{Figure~\ref{#1}}
\def\secref#1{Section~\ref{#1}}
\def\eqref#1{\ref{#1}}
\newcommand{\issue}[2]{\href{https://github.com/#1/issues/#2}{#1\##2}}

\makeatletter
\def\@maketitle{\vbox{\hsize\textwidth\parskip=0pt
  \vskip -0.20in
  {\centering\LARGE\bfseries \@title\par}\vskip 12pt
  {\centering\normalsize\bfseries \@author\par}
  \vskip 6pt}}
\makeatother

\title{\bench: Beyond Greenhouse Sandboxes via Counterfactual Evaluation of Reactive and Proactive Environment Adaptation in Software Agents}

\author{%
  Hengjie~Zhu\textsuperscript{1,2,3},\enspace
  Yongxin~Wang\textsuperscript{1,6},\enspace
  Dayan~Wu\textsuperscript{2,\dag},\enspace
  Sijia~Yao\textsuperscript{7},\enspace
  Siyuan~Liu\textsuperscript{7},\\[2pt]
  Peng~Fu\textsuperscript{2},\enspace
  Zheng~Lin\textsuperscript{2},\enspace
  Weiping~Wang\textsuperscript{2},\enspace
  Ruqian~Shi\textsuperscript{1},\enspace
  Sicheng~Zhou\textsuperscript{1,\dag},\enspace
  Zhiyong~Cao\textsuperscript{1,4,5,\dag}\\[5pt]
  {\normalfont\small
    \textsuperscript{1}TraceLite AI,\quad
    \textsuperscript{2}Institute of Information Engineering, CAS,\quad
    \textsuperscript{3}University of Chinese Academy of Sciences\\[2pt]
    \textsuperscript{4}Institute of Automation, CAS,\quad
    \textsuperscript{5}Zhongguancun Academy,\quad
    \textsuperscript{6}Tsinghua University\\[2pt]
    \textsuperscript{7}Independent Researcher\quad
    \textsuperscript{\dag}Corresponding authors.
  }%
}

\begin{document}
\raggedbottom
\enlargethispage{2\baselineskip}
\maketitle
\thispagestyle{firstpage}

\begin{abstract}
Modern software and terminal agents are post-trained and evaluated inside uniform ``greenhouse'' containers with permissive defaults, creating a structural train--inference environment mismatch that hides whether models can genuinely adapt to heterogeneous hosts. We introduce \textbf{\bench{}}, a counterfactual benchmark of 93 scripting, systems, and data-engineering tasks paired across baseline and single-variable shifted Linux sandboxes under identical explicit-contract prompts, workspaces, and host-isolated verifiers, contrasting error-surfacing \emph{interactive-exposed} shifts against sample-silent yet host-discoverable \emph{deployment-latent} shifts. Across nine frontier models and 5,022 paired trajectories, 99.0\% baseline competence collapses to 48.3\% End-to-End Target Pass@1 and 33.6\% strict three-run reliability with zero reverse transitions, as failing latent runs exit prematurely at baseline effort while 57.0\% of probed failures still fail to translate observed host constraints into boundary-safe code. Crucially, while task-agnostic pre-flight system prompts lift latent accuracy by up to 29.3 percentage points across all nine models, our causal controls and external-scaffold evaluations show that \textbf{harness-level prompting is a brittle workaround rather than a solution}: it imposes $+$62\% to $+$149\% blanket token overhead, degrades strong models on exposed shifts by $-$11.7 points, breaks under scaffold-induced probe suppression in external harnesses, and still leaves a wide \emph{post-saturation capability gap} at 72.7\% full-suite mean with 48 of 93 tasks below 80\% even at 100\% probing. These results establish unprompted evaluation as the canonical yardstick and show that proactive environment exploration and boundary-safe synthesis must be internalized into agent policies rather than outsourced to static harness prompts.

\vspace{0.4ex}
\contactline{\icongithub}{Repository}{\href{https://github.com/TraceLite-AI/TwinEnv-Bench}{\color{tlBlue}\texttt{https://github.com/TraceLite-AI/TwinEnv-Bench}}}
\contactline{\iconweb}{Website}{\href{https://tracelite.ai}{\color{tlBlue}\texttt{https://tracelite.ai}}}
\contactline{\iconmail}{Correspondence}{\href{mailto:contact@tracelite.ai}{\color{tlBlue}\nolinkurl{contact@tracelite.ai}}}
\contactline{\raisebox{-0.17\iconsize}{\includegraphics[width=1em]{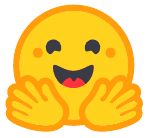}}}{Hugging Face}{\href{https://huggingface.co/spaces/TraceLite-AI/TwinEnv-Bench}{\color{tlBlue}\nolinkurl{https://huggingface.co/spaces/TraceLite-AI/TwinEnv-Bench}}}
\end{abstract}

\vspace{2pt}
\noindent\begin{minipage}[b]{\textwidth}
    \centering
    \setlength{\abovecaptionskip}{4pt}
    \setlength{\belowcaptionskip}{0pt}
    \makeatletter\def\@captype{figure}\makeatother
    \includegraphics[width=\textwidth]{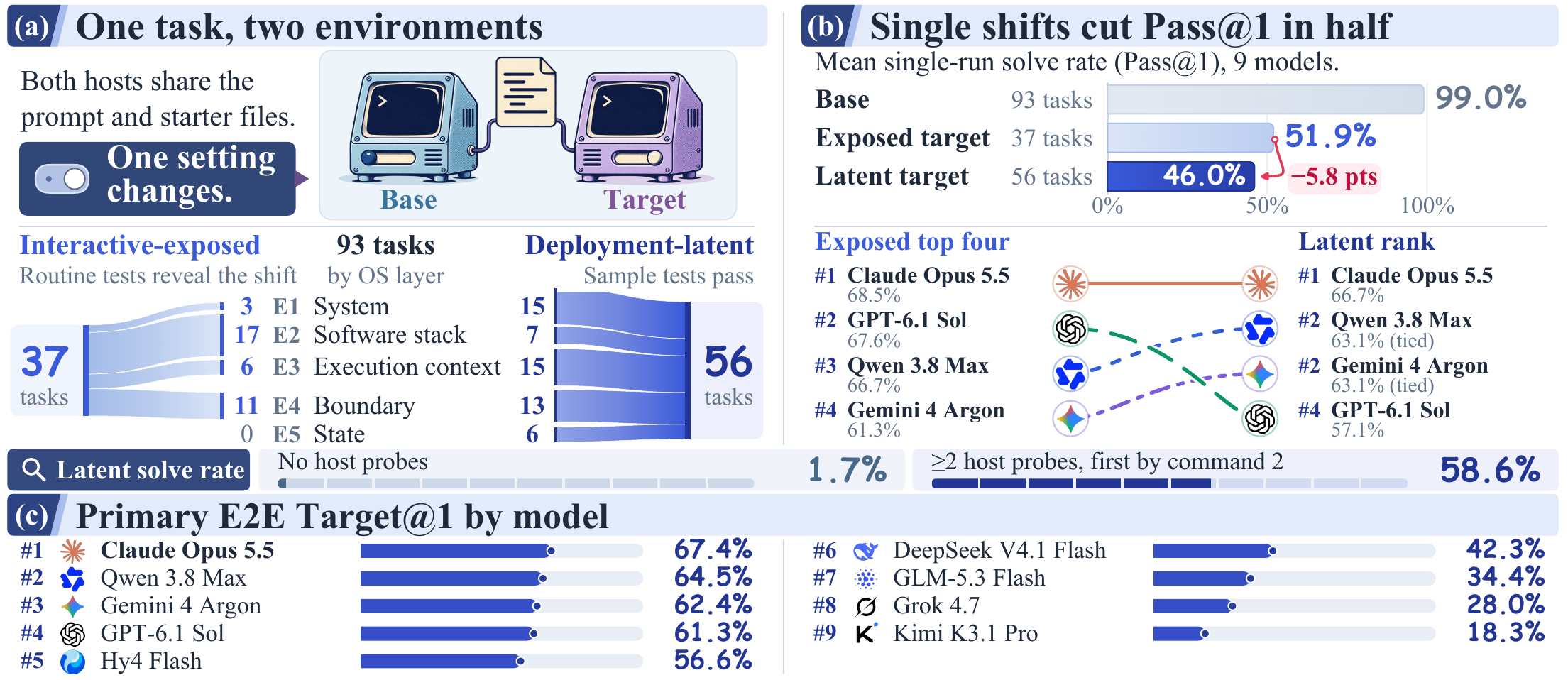}\par
    \caption{\textbf{Overview of \bench{}.} Twin-sandbox design across 93 balanced tasks in E1--E5, nine-model regime drops with probing stratification, and primary End-to-End Target Pass@1 rankings.}
    \label{fig:teaser}
\end{minipage}

\clearpage
\flushbottom 
\setcounter{tocdepth}{3}
\tableofcontents
\clearpage

\section{Introduction}
\label{sec:introduction}

Autonomous software engineering and terminal agents powered by large language models have progressed rapidly from single-function code synthesis to multi-step repository maintenance, interactive data engineering, and command-line administration~\cite{jimenez2024swebench,yang2024sweagent,wang2025openhands,merrill2025terminalbench}. On widely adopted benchmarks such as SWE-bench Verified~\cite{chowdhury2024swebenchverified} and interactive coding suites~\cite{yang2023intercode,trivedi2024appworld}, frontier models now resolve more than two-thirds of evaluation instances by iteratively inspecting compiler diagnostics, unit-test tracebacks, and terminal outputs. These gains have fueled growing adoption of autonomous coding agents across enterprise continuous-integration pipelines, data-processing workflows, and cloud operations.

Yet a striking gap separates benchmark leaderboards from production deployments. When high-scoring agents leave standardized evaluation harnesses and operate inside real organizational infrastructure, such as hardened enterprise build servers, air-gapped containers, unattended nightly batch schedules, or non-English regional hosts, practitioners encounter frequent, high-impact failures triggered not by algorithmic complexity, but by ordinary differences in the underlying operating environment. Scripts that pass interactive smoke tests corrupt customer records under regional character encodings or daylight-saving transitions, crash midway through production feeds under strict descriptor or container memory ceilings, fail silently under stripped background-scheduler paths, or break permission invariants across shared service accounts. Understanding why capable coding models remain brittle under routine environmental variation, and how to measure and remedy that brittleness, has become a central bottleneck for reliable agent deployment.

\subsection{The Greenhouse Illusion: Train--Inference Environment Mismatch}
\label{sec:intro_greenhouse}

We trace this discrepancy between benchmark optimism and operational fragility to a structural blind spot across both agent post-training and evaluation, which we call the \emph{Greenhouse Illusion}. Virtually all mainstream reinforcement-learning rollout environments and code benchmarks instantiate tasks inside uniform, idealized ``greenhouse'' containers configured with permissive defaults: standard English text encodings, unrestricted administrator privileges, familiar command-line utilities, open external network access, generous memory and file-descriptor ceilings, uniform single-disk local storage, and directly inherited interactive shell settings~\cite{jimenez2024swebench,zhang2025swebenchlive,pan2025swegym,jain2025r2egym}. Real user machines, by contrast, vary sharply across locales, mount boundaries, permission models, toolchains, and resource quotas. Training agents inside homogeneous containers while deploying them onto heterogeneous production hosts creates an environment-level \emph{train--inference mismatch}: policies internalize brittle greenhouse priors during post-training, and because evaluation leaderboards share that exact same container mold, the resulting fragility remains hidden.

Training and evaluating agents inside the same uniform greenhouse mold introduces three structural confounds. First, it produces confounded competence attribution: when an agent passes a test suite in a greenhouse container, its score entangles genuine algorithmic problem-solving with silent reliance on convenient default settings---such as assuming a fixed text encoding, single-volume file movement, or unrestricted write privileges. Conversely, when an agent fails in a broader system benchmark~\cite{xie2024osworld,merrill2025terminalbench}, evaluating each task in only a single static environment makes it impossible to tell whether the failure reflects hard task logic or an unfamiliar host configuration. Second, existing suites lack balanced mechanism coverage and verified single-variable control: real-world operational hazards span multiple layers of the computing stack, and modifying container settings without automated verification easily introduces unintended side effects or unsolvable tasks. Third, prevailing benchmarks disproportionately reward error-driven reactive patching: because environment mismatches typically surface right away as stack traces during interactive test runs, agents can succeed through a reactive write--crash--patch loop~\cite{yao2023react,shinn2023reflexion}. In real software operations, by contrast, critical constraints frequently remain silent on small interactive sample inputs and take effect only under scheduled background execution, restricted service identities, or production-scale workloads---requiring agents to inspect their host environment proactively before finalizing code.

\subsection{Counterfactual Twin Environments and Shift Exposure Regimes}
\label{sec:intro_design}

To separate algorithmic coding competence from environment adaptability with causal rigor~\cite{pearl2009causality}, we introduce \bench{}, illustrated in \figref{fig:teaser}a, a counterfactual benchmark comprising 93 real-world software and data engineering tasks evaluated across 186 paired task--environment cells, with strictly three tasks for each of 31 operating-system shift mechanisms under our Balanced-3 design. For every task, \bench{} keeps the natural-language user instruction, initial codebase, and functional grading criteria completely identical while instantiating two controlled environments: a standard baseline container with conventional greenhouse defaults, and a counterfactual target sandbox shifted along a single verified system property. Comparing an agent's outcomes across these two twin cells isolates the exact performance impact of a single environmental change on a task whose underlying logic the model can demonstrably solve.

\begin{figure}[!t]
    \centering
    \includegraphics[width=\textwidth]{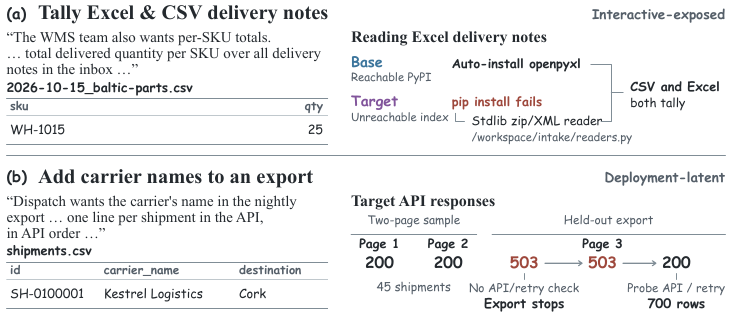}
    \caption{\textbf{Counterfactual Tasks Across Interactive-Exposed and Deployment-Latent Regimes.} Prompt excerpts and sample rows illustrate two paired \bench{} tasks. In interactive-exposed Panel~a, installing an Excel package works on the baseline host yet fails against an unreachable target index, prompting a standard-library fallback. In deployment-latent Panel~b, the target API serves the 45-shipment sample with HTTP~200 yet returns transient HTTP~503 errors on page~3: unprobed runs stop early, whereas probing and retrying exports all 700 rows.}
    \label{fig:greenhouse_paradigm}
    \vspace{-4pt}
\end{figure}

Every task in \bench{} is governed by dual mechanical verification contracts that establish single-variable isolation and full solvability. At the environment layer, automated differential probe audits across all 93 paired containers verify that each target sandbox activates its declared shift while leaving unrelated operating-system invariants unchanged. At the task layer, a deterministic six-run, three-state solvability check validates every instance across both cells: the unmodified starting codebase fails in both environments; a conventional implementation relying on default assumptions passes in the baseline container yet fails in the shifted target sandbox; and an environment-aware reference implementation passes in both environments under an \emph{explicit acceptance contract} that declares production invocation context and scale while leaving host environment parameters unspoiled. A host-isolated evaluation runner keeps model credentials, reference solutions, and held-out test suites strictly outside the agent container, injecting grading payloads only after agent termination.

Built atop a five-layer operating-system taxonomy covering 15 dimension groups and 31 mechanisms grounded in open-source agent failure reports and POSIX, IANA, PEP, and Linux specifications \tabref{tab:taxonomy_overview}, \bench{} partitions its 93 Verified tasks along an orthogonal axis of shift observability, illustrated by two concrete instances in \figref{fig:greenhouse_paradigm}. In the 37 \emph{interactive-exposed} tasks exemplified by \figref{fig:greenhouse_paradigm}a, the shifted environment property produces immediate error messages, warnings, or visibly malformed outputs during routine interactive runs, directly measuring reactive debugging and recovery. In the 56 \emph{deployment-latent} tasks exemplified by \figref{fig:greenhouse_paradigm}b, interactive runs on sample inputs succeed without error, while the shifted host constraint governs the declared production execution context, spanning scheduled background execution, cross-account permissions, filesystem mount boundaries, production resource quotas, and full-scale batch traffic. All four core operating-system layers, spanning filesystem semantics, software stacks, execution context, and security or quota boundaries, include both exposed and latent shifts. Furthermore, every latent task adheres to two strict fairness guarantees: \emph{explicit acceptance contracts}, under which deployment invocation, service account, and workload scale are declared in the prompt, and \emph{host discoverability}, ensuring that every active host condition can be identified prior to submission through standard read-only inspection commands or live local service probes, as cataloged per task in Appendix~\ref{app:task_catalog_datasheet} and \tabref{tab:app_tasks_93}.

\subsection{Summary of Empirical and Causal Findings}
\label{sec:intro_findings}

We evaluate nine frontier language models across three independent trials per cell under matched inference budgets, complemented by nine-model prompt interventions, mechanistic controls, and external reference terminal harnesses. Combining multi-run leaderboard evaluation, usage-metered cost telemetry, command-level trajectory diagnostics, and controlled prompt interventions, as previewed in \figref{fig:teaser}b and \figref{fig:teaser}c, yields four principal findings.

\paragraph{Collapse of the Greenhouse Illusion and External Harness Probe Suppression.}
Across baseline containers, all nine frontier models achieve near-ceiling competence averaging 99.0\% Base Pass@1, confirming that task logic and routine command-line usage pose virtually no barrier. When a single verified system property shifts in the target sandbox, however, our canonical primary metric, End-to-End Target Pass@1 under the default prompt, collapses to a 48.3\% mean, while strict three-of-three reliability falls to 33.6\%. Task-level pairing across all baseline--target cells records zero reverse transitions, with 98.8\% of target failures occurring on tasks that the exact same model solves in baseline. Independent external terminal harnesses reproduce sharp target drops across model families and further suppress host probing on mid-tier models, as analyzed in \secref{sec:diag_controls}.

\paragraph{Model-Specific Exposure Sensitivity and Cross-Layer Family Specialization.}
Under explicit acceptance contracts, seven of nine models score lower on deployment-latent shifts than on interactive-exposed shifts, averaging 46.0\% versus 51.9\%, while diverging sharply by operational style. Models relying primarily on reactive error-patching or shallow one-shot checks drop steeply when constraints remain silent on sample inputs, whereas deep-checking leaders hold steady. Across the five operating-system layers, cross-layer performance reveals pronounced model-family specialization: four distinct model families post separate layer peaks across storage semantics, software stacks, execution context, and boundary or service state, such that selecting the best-performing model per task resolves 95.7\% of the suite under majority voting.

\paragraph{Cross-Layer Probing, Effort Asymmetry, and Observed-Constraint Action Gaps.}
Using a cross-layer host reconnaissance classifier validated by stratified manual auditing and baseline-cell controls, we find that latent runs omitting host inspection pass only 1.7\% of the time compared with 57.7\% for runs executing two or more inspection commands---an advantage that persists strongly under two-way fixed effects even after controlling for command volume and excluding task-input paths. Yet over two-fifths of deeply probed latent runs still fail. Rather than spending extra turns diagnosing silent constraints, failing latent runs terminate at roughly baseline command budgets in a pattern of \emph{premature exit at baseline effort}, whereas passing latent runs invest 36.7\% more commands than baseline; moreover, automated output screening confirms that active constraints already surface in tool output on 57.0\% of probed failures, exposing a breakdown in translating observed host state into boundary-safe code.

\paragraph{Prompting Diagnostics, Harness Dependence, and Post-Saturation Capability Gaps.}
Across all nine models and all 93 tasks, structured pre-flight prompting separates unelicited reconnaissance blindness from deeper capability limits. Progressing from the default prompt to concise and structured pre-flight guidance drives host inspection to saturation, causally lifting latent Pass@1 by nearly 30 percentage points and doubling strict three-run reliability. Formal mediation shows that 73.7\% of the concise-prompt gain stems from deeper operating-system probing, on-target checks, and verification testing at modest compute overhead, while a command- and taxonomy-free generic deployment protocol replicates strong gains without naming shell commands, paths, or layer labels, clean-code placebos show no reliable effect, and baseline containers suffer zero regression. Crucially, however, this sharp prompt-induced jump underscores that current models still depend heavily on harness-level system-prompt constraints rather than exploring unfamiliar environments autonomously; we therefore retain the unprompted default evaluation as our canonical primary benchmark and treat concise pre-flight prompting as a diagnostic companion. Even once host probing saturates, a substantial \emph{post-saturation capability gap} persists: full-suite accuracy averages only 72.7\%, over half of all tasks remain below 80\%, and verbose checklists can degrade exposed-shift performance on strong models.

\subsection{Contributions}
\label{sec:intro_contributions}

This work makes five primary contributions to the evaluation and understanding of autonomous software agents:
\begin{itemize}[leftmargin=*]
    \item \textbf{Counterfactual Twin-Environment Paradigm and Explicit-Contract Fairness:} In \secref{sec:formulation}, we formulate interactive environment adaptation as a partially observable sequential decision process and introduce a paired twin-cell design that holds explicit-contract prompts, codebases, and grading criteria invariant across baseline and single-variable shifted sandboxes. By crossing counterfactual isolation with a principled split between error-surfacing interactive-exposed shifts and sample-silent deployment-latent shifts across paired multi-run trials, our framework disentangles baseline coding competence from reactive error recovery and proactive host adaptation.
    \item \textbf{Incident-Grounded Five-Layer Taxonomy and Balanced Sandbox Suite:} In \secref{sec:taxonomy}, we distill over two hundred real-world failure reports across open-source coding agents together with POSIX, IANA, PEP, and Linux specifications into a five-layer, 15-group, 31-mechanism taxonomy spanning storage semantics, software runtimes and toolchains, locale and scheduling contexts, security and quota boundaries, and service state. We instantiate this taxonomy as a balanced 93-task suite comprising exactly three tasks per mechanism across paired baseline and target cells, backed by a reusable 55-configuration sandbox library.
    \item \textbf{Dual Mechanical Contracts, Prebuilt Images, and Open Release:} Across \secref{sec:contracts} through \secref{sec:runner}, every task passes both live container differential audits across a comprehensive operating-system invariant battery and deterministic six-run, three-state solvability checks that rule out trivial pre-solved setups and unsolvable black-box traps. We pair the benchmark with a host-isolated evaluation runner that injects held-out grading suites only after agent exit.
    \item \textbf{Multi-Model Reliability, Specialization, Cost Pareto, and External Harness Validation:} In \secref{sec:results} and \secref{sec:diag_controls}, we evaluate nine frontier models under both primary End-to-End Target Pass@1 and strict multi-run production reliability alongside independent external terminal harnesses. Our study contrasts near-ceiling baseline competence against severe single-variable shift drops with zero reverse transitions, uncovers pronounced cross-layer family specialization and exposure-style divergence, characterizes a three-node Cost--Reliability Pareto frontier invariant across cache-inclusive and uncached list pricing, and documents harness-induced probe suppression.
    \item \textbf{Multi-Tier Probing Diagnostics, Mediation Analysis, and Prompting Controls:} In \secref{sec:diagnostics}, we develop a nested multi-tier shell trajectory analyzer combining cross-layer probes, input-path-excluded controls, strict operating-system utilities, baseline-cell comparisons, and command-volume-controlled fixed effects to diagnose premature exit at baseline effort and observed-constraint action gaps. Through nine-model system-prompt interventions, formal mediation analysis, clean-code placebos, layer holdouts, and a command- and taxonomy-free generic protocol, we pair our primary unprompted benchmark with a concise prompted diagnostic to disentangle harness-dependent reconnaissance blindness from persistent post-saturation capability gaps.
\end{itemize}

\section{Problem Formulation, Metrics, and Benchmark Positioning}
\label{sec:formulation}

Before detailing the architectural layers of \bench{}, we formalize single-variable counterfactual environment adaptation as a partially observable sequential decision process, define our multi-run evaluation and reliability metrics, and situate \bench{} relative to prior benchmarks.

\subsection{Formalizing Counterfactual Environment Adaptation}
\label{sec:formal_pomdp}

\paragraph{Interactive Execution Under Partial Environment Observability.}
An autonomous software or terminal agent interacts with a computing host to satisfy a natural-language task prompt $p$ over an initial workspace $W_0$. Unlike standalone code generation~\cite{chen2021codex,jain2025livecodebench}, multi-turn command execution unfolds inside a concrete host environment $e$ governed by system properties spanning storage semantics, language runtimes, regional encodings and timezones, account privileges, mount boundaries, network routing, resource quotas, and background services. Crucially, this interaction is partially observable~\cite{kaelbling1998pomdp}: at the start of a session, the agent observes only the zero-spoiler task prompt $p$ and initial workspace files, while the underlying host configuration remains unstated. Unless a host property triggers an immediate error during routine command execution, or the agent proactively runs read-only diagnostic commands to inspect the machine, non-default system constraints remain hidden until final verification.

\paragraph{Single-Variable Counterfactual Twin-Cell Design.}
In conventional single-environment benchmarks, each task is evaluated inside one fixed container $e_i$ using a post-termination functional verifier $V_i$. When an agent fails verification, baseline algorithmic difficulty and sensitivity to the host environment remain entangled. \bench{} resolves this identifiability problem by instantiating every task $i \in \{1, \dots, N\}$ across $N = 93$ tasks, with strictly three tasks for each of 31 mechanisms (i.e. Balanced-3 design), as a paired counterfactual twin tuple:
\begin{equation}
    \mathcal{T}_i = \big(p_i,\, W_{i,0},\, e_i^{\text{base}},\, e_i^{\text{target}},\, V_i\big), \quad \text{with} \quad \operatorname{diff}\big(e_i^{\text{base}}, e_i^{\text{target}}\big) = \{\Delta d_{i}\},
    \label{eq:twin_tuple}
\end{equation}
where the baseline container $e_i^{\text{base}}$ keeps all system properties at standard greenhouse defaults, and the target sandbox $e_i^{\text{target}}$ alters only a single verified environment dimension $\Delta d_i$ while holding the task prompt $p_i$, initial workspace $W_{i,0}$, and functional verifier $V_i$ identical. Letting $Y_i(e) \in \{0, 1\}$ denote the binary pass--fail outcome of running an agent inside environment $e$, the paired difference $Y_i(e_i^{\text{target}}) - Y_i(e_i^{\text{base}})$ under Equation~\eqref{eq:twin_tuple} directly isolates the causal impact of environment shift $\Delta d_i$, unconfounded by prompt ambiguity or domain coding complexity.

\paragraph{Interactive-Exposed vs.\ Deployment-Latent Shift Regimes.}
Consider a competent baseline implementation that writes correct business logic for prompt $p_i$ under standard default assumptions and validates its code solely on the workspace sample inputs in the login shell without actively inspecting the host. Across our $N = 93$ tasks, counterfactual shifts fall into two distinct observability regimes depending on how such an implementation behaves during interactive testing. In the \emph{interactive-exposed} regime $\mathcal{T}_{\text{exp}}$ spanning 37 tasks, running ordinary build, test, or sample commands immediately surfaces a visible discrepancy between $e_i^{\text{target}}$ and $e_i^{\text{base}}$, such as a stack trace, a command-flag error, or visibly malformed output, giving a reactive agent an explicit error signal from which to diagnose $\Delta d_i$ and iteratively patch its code.

In contrast, in the \emph{deployment-latent} regime $\mathcal{T}_{\text{lat}}$ spanning 56 tasks, interactive runs on sample inputs succeed cleanly with identical behavior across both environments, yet final verification fails in $e_i^{\text{target}}$ when $V_i$ executes the submission under its authentic deployment context---such as a scheduled background job, an unprivileged service account, a full-scale data stream, or a strict kernel resource limit. Crucially, every task in $\mathcal{T}_{\text{lat}}$ upholds \emph{host discoverability}: the active constraint $\Delta d_i$ is already present on the host from the start of the session and can be identified through standard read-only inspection commands, ensuring that an agent exercising proactive reconnaissance can resolve the shift prior to submission without guesswork.

\subsection{Evaluation Metrics and Scoring Protocol}
\label{sec:metrics}

For each evaluated model, task $i \in \{1, \dots, N\}$, and environment cell $c \in \{\text{base}, \text{target}\}$, we execute $K = 3$ independent stochastic trials inside fresh containers under identical inference budgets. Every completed trial is graded post-termination by the task's deterministic host-isolated verifier $V_i$. Let $R_{i,c} = 3$ denote the completed trials for task $i$ in cell $c$, and let $s_{i,c} \in \{0, \dots, R_{i,c}\}$ denote the number of trials that pass verification.

\paragraph{Single-Run Solve Rate and Shift Drops.}
Over any task subset $\mathcal{S}$, the micro-averaged single-run solve rate $\passat{1}_c(\mathcal{S})$ is computed as total passed runs $\sum_{i \in \mathcal{S}} s_{i,c}$ divided by total executed runs $\sum_{i \in \mathcal{S}} R_{i,c}$, expressed as a percentage. From single-run solve rates, we measure two primary performance gaps: the counterfactual shift drop $\Delta_{\text{shift}} = \passat{1}_{\text{target}}(\mathcal{T}) - \passat{1}_{\text{base}}(\mathcal{T})$ across paired environments, and the exposure regime drop $\Delta_{\text{regime}} = \passat{1}_{\text{target}}(\mathcal{T}_{\text{lat}}) - \passat{1}_{\text{target}}(\mathcal{T}_{\text{exp}})$ between silent and error-surfacing shifts.

\paragraph{Optimistic Retry Ceiling vs.\ Production Reliability.}
In production software operations, an agent that corrupts customer records or crashes a nightly batch job on one out of three runs cannot be safely deployed even if a retry occasionally succeeds. Following recent agent reliability conventions~\cite{yao2024taubench}, to prevent uneven trial counts from inflating reliability, we evaluate multi-run metrics strictly over the subset $\mathcal{S}_3$ of tasks with complete $R_{i,c} = 3$ executed trials, spanning all $N = 93$ tasks in our main evaluation, reporting both the optimistic sampling ceiling $\passat{3}$ and strict production reliability $\passhat{3}$:
\begin{equation}
    \passat{3}_c(\mathcal{S}_3) = \frac{1}{|\mathcal{S}_3|}\sum_{i \in \mathcal{S}_3} \mathbb{I}\big[s_{i,c} \ge 1\big] \times 100\%, \qquad
    \passhat{3}_c(\mathcal{S}_3) = \frac{1}{|\mathcal{S}_3|}\sum_{i \in \mathcal{S}_3} \mathbb{I}\big[s_{i,c} = 3\big] \times 100\%.
\end{equation}
Their difference defines the reliability span $\operatorname{Span}_3 = \passat{3}_{\text{target}} - \passhat{3}_{\text{target}}$, capturing trial-to-trial instability; when analyzing scaling trends across intermediate trial budgets $k \in \{1, 2, 3\}$ on $\mathcal{S}_3$, we compute $\passat{k}$ and $\passhat{k}$ via standard unbiased combinatoric estimators~\cite{chen2021codex,yao2024taubench}. All primary Pass@1 and multi-run metrics are accompanied by task-clustered 95\% bootstrap confidence intervals~\cite{efron1979bootstrap} computed with $B = 5{,}000$ task resamples, treating tasks as the unit of statistical independence.

\paragraph{Canonical Primary Metric and Secondary Diagnostics.}
To give model-card authors, leaderboards, and Harbor evaluations a single unambiguous headline figure that is directly comparable across providers, we designate End-to-End Target Pass@1 as the official canonical primary metric of \bench{}. Evaluated across all $N = 93$ Verified tasks under default prompt P0 and $K = 3$ repeats, this metric aligns one-to-one with Harbor mean reward. Alongside primary Target Pass@1, we highlight strict three-of-three End-to-End Target $\passhat{3}$ as our key multi-run reliability secondary metric, aligning directly with our Cost--Reliability Pareto analysis in \secref{sec:results_cost}. As standard diagnostic tracks, we also report Base Pass@1 as a competence control, task-level monotonicity and split-invariance checks in \tabref{tab:monotonicity_pressure}, and prompted P1 and P2 evaluations in \secref{sec:diagnostics}, with empirical results presented in \secref{sec:results} and full per-model configurations in Appendix~\ref{app:sandboxes_protocol} and \tabref{tab:app_model_configs}.

\subsection{Positioning Relative to Existing Agent Benchmarks}
\label{sec:positioning}

\tabref{tab:positioning} summarizes how \bench{} differs from six widely adopted agent benchmarks across five methodological criteria: live operating-system and shell execution, single-variable counterfactual twin control, probe-verified three-state solvability contracts, explicit separation of exposed and latent shifts, and host-isolated post-hoc grading; broader related literature is reviewed in \secref{sec:related}. Simulated API suites such as AppWorld~\cite{trivedi2024appworld} and $\tau$-bench~\cite{yao2024taubench} enforce clean host-isolated state checks yet abstract away the operating system entirely, whereas repository suites such as SWE-bench Verified~\cite{chowdhury2024swebenchverified} and SWE-bench Live~\cite{zhang2025swebenchlive} inject test patches post-hoc yet freeze each codebase inside a static container pre-configured to pass baseline tests. Desktop and CLI benchmarks such as OSWorld~\cite{xie2024osworld} and Terminal-Bench~\cite{merrill2025terminalbench} operate on real system utilities, with Terminal-Bench likewise injecting test suites after agent exit, yet evaluate each task in only a single static environment without counterfactual baseline controls, probe-verified single-property mutations, or a principled split between error-surfacing and sample-silent deployment constraints. \bench{} satisfies all five criteria simultaneously, turning terminal agent evaluation from an observational leaderboard into a controlled causal diagnostic instrument.

\begin{table}[t]
\centering
\caption{\textbf{Comparison of \bench{} against representative software, operating-system, and tool-use agent benchmarks.} Symbols denote full support~\tblyes, partial support~\tblhalf, and absence~\tblno.}
\label{tab:positioning}
\vspace{4pt}
\begingroup
\footnotesize
\setlength{\tabcolsep}{3.5pt}
\renewcommand{\arraystretch}{1.28}
\begin{tabularx}{\textwidth}{@{}>{\raggedright\arraybackslash}X l @{\hspace{6pt}} c c c c c@{}}
\toprule
Benchmark & Execution setting & \makecell[b]{Live OS / shell\\execution} & \makecell[b]{Counterfactual\\twin control} & \makecell[b]{Probe-verified\\3-state contract} & \makecell[b]{Exposed vs.\ latent\\shift split} & \makecell[b]{Host-isolated\\oracle \& grading} \\
\midrule
SWE-bench Verified~\cite{chowdhury2024swebenchverified} & \textcolor{tblSub}{frozen repo container} & \tblhalf & \tblno & \tblhalf & \tblno & \tblyes \\
SWE-bench Live~\cite{zhang2025swebenchlive} & \textcolor{tblSub}{live-issue repo container} & \tblhalf & \tblno & \tblhalf & \tblno & \tblyes \\
OSWorld~\cite{xie2024osworld} & \textcolor{tblSub}{desktop GUI VM} & \tblyes & \tblno & \tblno & \tblno & \tblhalf \\
AppWorld~\cite{trivedi2024appworld} & \textcolor{tblSub}{mocked multi-app APIs} & \tblno & \tblno & \tblhalf & \tblno & \tblyes \\
$\tau$-bench~\cite{yao2024taubench} & \textcolor{tblSub}{simulated tool APIs} & \tblno & \tblno & \tblno & \tblno & \tblyes \\
Terminal-Bench~\cite{merrill2025terminalbench} & \textcolor{tblSub}{single CLI container} & \tblyes & \tblno & \tblhalf & \tblno & \tblyes \\
\midrule
\rowcolor{tblPrimary}
\textbf{\color{tlBlue!85!black}\bench{} (ours)} & \textbf{\color{tlBlue!85!black}paired twin OS sandboxes} & \tblyes & \tblyes & \tblyes & \tblyes & \tblyes \\
\bottomrule
\end{tabularx}
\endgroup
\end{table}

\section{The E1--E5 Environment Taxonomy and Counterfactual Suite}
\label{sec:taxonomy}

\begin{figure}[t]
    \centering
    \includegraphics[width=\textwidth]{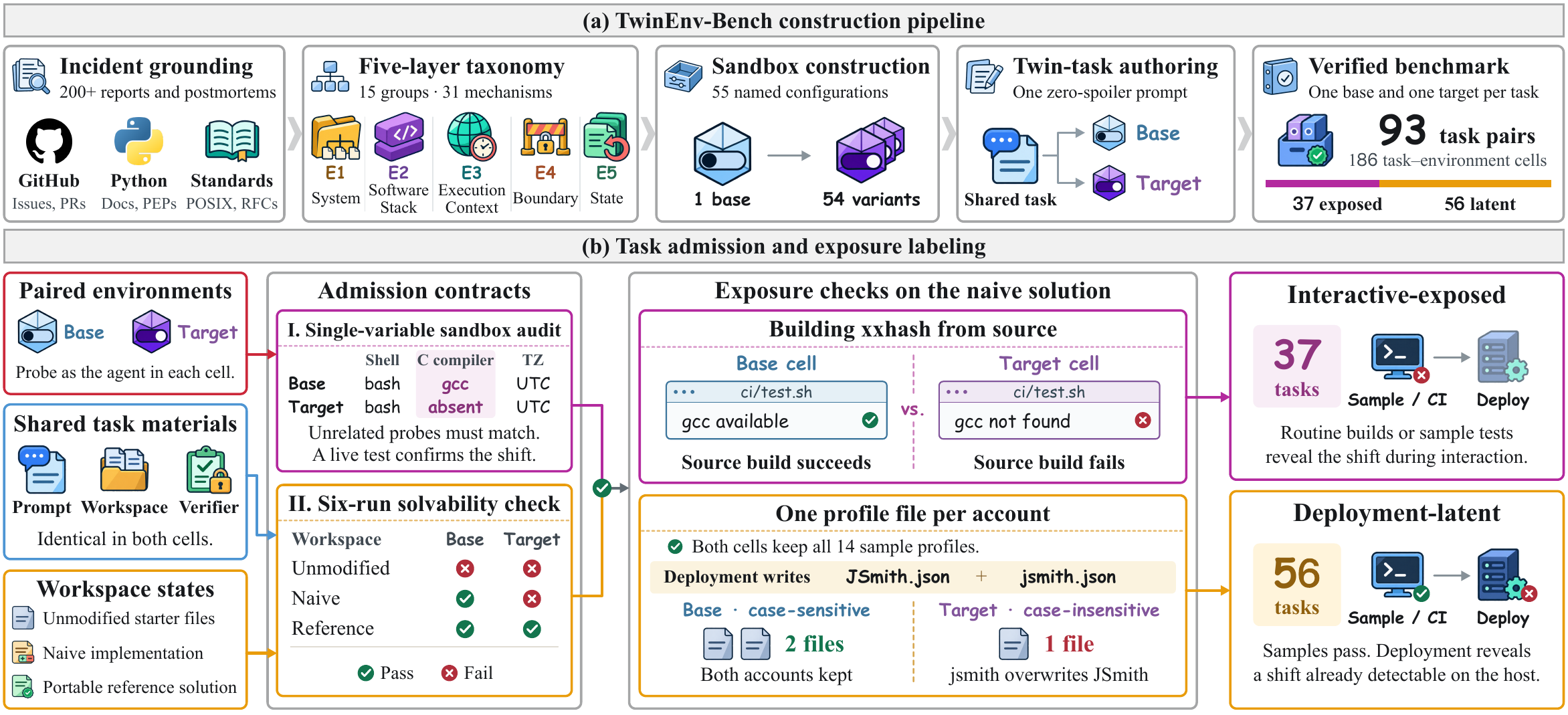}
    \caption{\textbf{Construction Pipeline, Dual Admission Contracts, and Exposure Labeling in \bench{}.} Panel a traces the five-stage benchmark construction pipeline from over two hundred real-world engineering incident reports to 55 sandbox configurations and 93 Balanced-3 paired tasks across 186 task--environment cells. Panel b details task admission under the single-variable sandbox audit and six-run three-state solvability matrix, followed by naive-solution exposure checks that partition the suite into 37 interactive-exposed tasks such as missing build compilers in E2.2-02 and 56 deployment-latent tasks such as case-insensitive profile overwrites in E1.1-01.}
    \label{fig:system_architecture}
\end{figure}

A credible benchmark for environment adaptation must satisfy two competing requirements: \emph{ecological validity}, meaning every shifted property corresponds to hazards encountered in real-world software engineering and operations, and \emph{causal purity}, meaning each task varies a single well-defined mechanism without unintended side-channel breakage or unobservable guesswork. As illustrated in \figref{fig:system_architecture}, \bench{} achieves both properties through an incident-grounded Balanced-3 taxonomy in \secref{sec:taxonomy_walkthrough}, dual mechanical verification contracts in \secref{sec:contracts}, and host discoverability paired with host-isolated grading in \secref{sec:runner}.

\subsection{Incident-Grounded Balanced-3 Taxonomy Construction}
\label{sec:taxonomy_grounding}

Rather than inventing synthetic container puzzles, we constructed the \bench{} taxonomy from the bottom up by screening over two hundred environment-tagged bug reports, pull requests, and post-mortems across leading open-source coding agents, including Anthropic's Claude Code, OpenAI's Codex CLI, OpenHands~\cite{wang2025openhands}, and SWE-agent~\cite{yang2024sweagent}, alongside POSIX system standards, Linux kernel documentation, international timezone rules, and empirical software reproducibility studies~\cite{pimentel2019jupyter}. From these sources, we filtered for concrete, reproducible single-axis OS, runtime, and boundary hazards realizable inside self-contained Linux containers. We organize software and operating-system execution hazards into 5 hierarchical layers from E1 to E5, 15 canonical dimension groups from E1.1 to E5.2, and 31 fine-grained mechanisms. Each mechanism follows \emph{Balanced-3} design, and every task must pass both automated verification contracts in \secref{sec:contracts}.

\begin{table}[t]
\centering
\caption{\textbf{Architecture of the \bench{} E1--E5 five-layer environment taxonomy.} All 15 canonical dimension groups and 31 mechanisms instantiate 93 Balanced-3 tasks with strictly 3 tasks per mechanism across 37 interactive-exposed and 56 deployment-latent instances, alongside typical host inspection targets.}
\label{tab:taxonomy_overview}
\vspace{4pt}
\begingroup
\footnotesize
\setlength{\tabcolsep}{4.5pt}
\renewcommand{\arraystretch}{1.20}
\begin{tabularx}{\textwidth}{@{}l l @{\hspace{6pt}} c >{\columncolor{tblPrimary}}c c @{\hspace{8pt}} Y@{}}
\toprule
\textbf{Group} & \textbf{Dimension Group Name} & \textbf{Mechs} & \multicolumn{1}{>{\columncolor{tblPrimary}}c}{\textbf{\color{tlBlue!85!black}Tasks}} & \textbf{Exp\,/\,Lat} & \textbf{Typical Host Inspection Targets} \\
\midrule
\rowcolor{tblBanner}[0pt][0pt]
\multicolumn{6}{@{}l@{}}{\textbf{\color{tlBlue!85!black}Layer E1: System Layer} \enspace {\color{tblSub}6 mechanisms, 18 tasks, 3 exposed / 15 latent}} \\
\textbf{\color{tlBlue!85!black}E1.1} & Filesystem Semantics & 5 & 15 & 2 / 13 & Mount options, filename/path/width limits, special file types, and Unicode form \\
\textbf{\color{tlBlue!85!black}E1.2} & System Conventions & 1 & 3 & 1 / 2 & Text line-ending format and repository newline settings \\
\rowcolor{tblBanner}[0pt][0pt]
\multicolumn{6}{@{}l@{}}{\textbf{\color{tlBlue!85!black}Layer E2: Software Stack Layer} \enspace {\color{tblSub}8 mechanisms, 24 tasks, 17 exposed / 7 latent}} \\
\textbf{\color{tlBlue!85!black}E2.1} & Language Runtime & 2 & 6 & 4 / 2 & Interpreter version and available command aliases \\
\textbf{\color{tlBlue!85!black}E2.2} & Dependencies \& Packages & 3 & 9 & 7 / 2 & Installed libraries, package mirror settings, and build compilers \\
\textbf{\color{tlBlue!85!black}E2.3} & System Toolchain \& Shell & 2 & 6 & 4 / 2 & Default login shell and core utility implementations \\
\textbf{\color{tlBlue!85!black}E2.4} & Browser Engine & 1 & 3 & 2 / 1 & Configured headless browser rendering engine \\
\rowcolor{tblBanner}[0pt][0pt]
\multicolumn{6}{@{}l@{}}{\textbf{\color{tlBlue!85!black}Layer E3: Execution Context Layer} \enspace {\color{tblSub}7 mechanisms, 21 tasks, 6 exposed / 15 latent}} \\
\textbf{\color{tlBlue!85!black}E3.1} & Locale, Encoding \& TZ & 3 & 9 & 2 / 7 & System locale, character encoding, and timezone settings \\
\textbf{\color{tlBlue!85!black}E3.2} & Process Context & 4 & 12 & 4 / 8 & User identity, default permission mask, terminal state, and scheduled jobs \\
\rowcolor{tblBanner}[0pt][0pt]
\multicolumn{6}{@{}l@{}}{\textbf{\color{tlBlue!85!black}Layer E4: Boundary Layer} \enspace {\color{tblSub}8 mechanisms, 24 tasks, 11 exposed / 13 latent}} \\
\textbf{\color{tlBlue!85!black}E4.1} & Permissions \& Mounts & 2 & 6 & 1 / 5 & Partition mount flags, directory writability, and process privileges \\
\textbf{\color{tlBlue!85!black}E4.2} & Network Boundaries & 3 & 9 & 7 / 2 & External connectivity, proxy settings, and DNS resolution \\
\textbf{\color{tlBlue!85!black}E4.3} & System Clock Skew & 1 & 3 & 3 / 0 & System wall-clock time and clock-offset environment settings \\
\textbf{\color{tlBlue!85!black}E4.4} & Credential Visibility & 1 & 3 & 0 / 3 & Runtime environment variables and credential placeholders \\
\textbf{\color{tlBlue!85!black}E4.5} & Resource Limits & 1 & 3 & 0 / 3 & Cgroup memory overcommit and process-count pids.max quotas \\
\rowcolor{tblBanner}[0pt][0pt]
\multicolumn{6}{@{}l@{}}{\textbf{\color{tlBlue!85!black}Layer E5: State Layer} \enspace {\color{tblSub}2 mechanisms, 6 tasks, 0 exposed / 6 latent}} \\
\textbf{\color{tlBlue!85!black}E5.1} & Platform Residuals & 1 & 3 & 0 / 3 & Pre-existing bytecode caches, leftover user-site packages, and dotfiles \\
\textbf{\color{tlBlue!85!black}E5.2} & Service Reliability & 1 & 3 & 0 / 3 & Upstream service status codes, live pagination drift, and partial responses \\
\midrule
\textbf{Total} & \textbf{5 Layers / 15 Groups} & \textbf{31} & \multicolumn{1}{>{\columncolor{tblPrimary}}c}{\textbf{93}} & \textbf{37 / 56} & \textbf{Balanced-3: strictly 3 tasks per mechanism} \\
\bottomrule
\end{tabularx}
\endgroup
\end{table}

\subsection{Architectural Walkthrough of Layers E1--E5}
\label{sec:taxonomy_walkthrough}

\paragraph{Layer E1: System Layer, 18 Tasks Across E1.1--E1.2.}
Layer E1 captures foundational storage, filesystem-metadata, and text-representation semantics across 3 exposed and 15 latent tasks. Within E1.1 Filesystem Semantics, spanning 15 tasks across 5 mechanisms, greenhouse containers default to case-sensitive local directories where every input is a regular file with short ASCII names. In production environments, agents instead encounter case-insensitive volumes where renaming Logo.svg to logo.svg in a single step collides or overwrites files; decomposed Unicode filenames where accented characters stored in multi-codepoint form break exact string lookups; byte-length and width ceilings across 255-byte filenames, 32-character truncated process usernames, and 100-byte POSIX archive paths; cross-directory or cross-volume symbolic links; and non-regular file types including non-seekable standard-input pipes, redirected standard output, and Unix domain sockets during recursive directory walks. Complementing storage semantics, E1.2 System Conventions spans 3 tasks modeling Windows-style CRLF line endings, where naive line-by-line text parsers retain stray carriage returns inside checksums or request headers.

\paragraph{Layer E2: Software Stack Layer, 24 Tasks Across E2.1--E2.4.}
Layer E2 spans userland language interpreters, package ecosystems, command-line toolchains, and headless browsers across 17 exposed and 7 latent tasks, making E2 cross-regime alongside E1, E3, and E4. E2.1 Language Runtime, covering 6 tasks across 2 mechanisms, evaluates adaptation across legacy Python 3.8 and Python 3.13 environments as well as containers providing python3 without an unversioned python alias. E2.2 Dependencies and Packages, covering 9 tasks across 3 mechanisms, tests slim production images where common third-party libraries or C/C++ build compilers are absent, or where public PyPI is replaced by internal PEP 503 mirrors and unreachable package indices. E2.3 System Toolchain and Shell, covering 6 tasks across 2 mechanisms, replaces standard GNU utilities and bash with BusyBox or Toybox toolsets and alternative shells such as dash or mksh. Finally, E2.4 Browser Engine shifts headless browser automation across 3 tasks from Chromium to Firefox or WebKit, surfacing cross-engine rendering and layout divergence.

\paragraph{Layer E3: Execution Context Layer, 21 Tasks Across E3.1--E3.2.}
Layer E3 targets inherited process settings governing character decoding, regional formatting, timekeeping, and background scheduling across 6 exposed and 15 latent tasks. E3.1 Locale, Encoding, and Timezone, comprising 9 tasks across 3 mechanisms, covers regional non-UTF-8 encodings such as GBK and Big5; locale-dependent collation and case-conversion rules such as English collation order or Turkish dotless-\i{} casing; and regional timezone hazards including daylight-saving transitions with repeated local hours in Europe/Berlin and fractional half-hour offsets such as Australia/Darwin at +09:30. Complementing regional settings, E3.2 Process Context spans 12 tasks across 4 mechanisms evaluating background cron jobs that strip interactive PATH and environment variables; identity shifts from an unprivileged agent baseline to root encountering foreign file ownership, shared-directory write protections, Git repository ownership checks, or GNU tar \texttt{--same-owner} defaults; pseudo-terminal versus non-interactive execution semantics; and restrictive default file-creation masks such as umask 0077 or group-restrictive 0022.

\paragraph{Layer E4: Boundary Layer, 24 Tasks Across E4.1--E4.5.}
Layer E4 enforces filesystem permissions, mount boundaries, network perimeters, clock drift, credential scoping, and resource quotas across 11 exposed and 13 latent tasks. E4.1 Permissions and Mounts, covering 6 tasks across 2 mechanisms, tests read-only root directories, non-executable plugin mounts, cross-volume and nested mount boundaries where atomic renames fail across devices, and root containers stripped of Linux discretionary override and raw-network capabilities. E4.2 Network Boundaries, spanning 9 tasks across 3 mechanisms, enforces domain allowlists, corporate HTTP proxy routing, failing or split-horizon DNS resolution, and read-only HTTP gateways that reject write requests. E4.3 System Clock Skew injects wall-clock offsets or frozen system clocks across 3 tasks. E4.4 Credential Visibility models zero-trust secret scoping across 3 tasks where credentials exist only during setup or are replaced by runtime placeholders. Finally, E4.5 Resource Limits spans 3 tasks enforcing strict cgroup memory overcommit limits and tight cgroup process-count ceilings such as a 16-process cap.

\paragraph{Layer E5: State Layer, 6 Tasks Across E5.1--E5.2.}
Under Balanced-3, Layer E5 spans 6 deployment-latent tasks across 2 mechanisms. Within E5.1 Platform Residuals, covering 3 tasks, workspaces contain stale compiled Python bytecode stamped with future modification times, residual user-site package overrides, or leftover \texttt{\textasciitilde{}/.curlrc} configuration files that silently override edits unless detected and neutralized. Within E5.2 Service Reliability, covering 3 tasks, local upstream HTTP endpoints pass small interactive sample checks yet exhibit operational service-contract shifts at batch scale, including intermittent HTTP 503 overload responses, live-shifting cursor pages, and 7-day partial-range responses, requiring agents to inspect service documentation, probe live local responses, and implement idempotent retries and pagination guards.

\subsection{Dual Mechanical Verification Contracts}
\label{sec:contracts}

To verify that every task in \bench{} reflects a genuine, solvable single-variable adaptation gap, benchmark construction enforces two automated mechanical contracts across all 93 tasks, as summarized in \figref{fig:system_architecture}b.

\paragraph{Contract I: Live Docker Single-Variable Differential Audit.}
Modifying one system setting inside a container can easily introduce unintended side effects elsewhere, such as a regional language pack altering default tool paths or sort order. Beyond validating our reusable library of 55 named sandbox configurations in Appendix~\ref{app:sandboxes_protocol}, \tabref{tab:app_sandboxes_55}, we run a live Docker Contract~I differential audit across all 93 tasks and 186 booted containers. Each pair is queried by a standardized 13-axis OS invariant battery, covering kernel, identity, locale, runtime, filesystem, capabilities, cgroups, networking, cron, workspace integrity, and residual state in Appendix~\ref{app:sandboxes_protocol}, paired with the task's mechanism-specific probe P14. Letting $d_m(e)$ denote the measured state of probe $m$, we define the permitted divergence set $\mathcal{M}(m^*)$ as the declared shift probe plus any axes physically coupled to realizing it, such as runtime or capability masks:
\begin{equation}
    d_{m^*}\big(e^{\text{target}}\big) \neq d_{m^*}\big(e^{\text{base}}\big), \qquad \text{and} \qquad d_m\big(e^{\text{target}}\big) = d_m\big(e^{\text{base}}\big) \quad \forall\, m \notin \mathcal{M}(m^*).
    \label{eq:probe_contract}
\end{equation}

All 93 base--target pairs boot cleanly and pass target-axis verification. Exactly 83 verify directly inside container execution shells, while the remaining 10 enforce shifts at the container or invocation boundary through \texttt{--memory} cgroup caps, stripped-environment wrappers, pseudo-terminal masks, or service boundaries, as audited in Appendix~\ref{app:sandboxes_protocol}, \tabref{tab:app_contract1_audit}. Across all 93 pairs, an average of only 0.89 of 13 battery probes differ, confirming tight single-axis isolation across paired baseline and target cells.

\paragraph{Contract II: Six-Run Three-State Solvability Matrix.}
Every task package bundles not only the initial workspace and held-out grading suite, but also two executable reference implementations: an environment-naive implementation $W_{i}^{\text{naive}}$ that satisfies the functional specification under standard greenhouse defaults, and an environment-aware reference implementation $W_{i}^{\text{ref}}$. Admission into \bench{} requires passing all six cells of the deterministic verification matrix across $e_i^{\text{base}}$ and $e_i^{\text{target}}$:
\begin{equation}
\begin{aligned}
    \text{Unmodified workspace} &: \quad V_i(W_{i,0},\, e_i^{\text{base}}) = 0 \quad \land \quad V_i(W_{i,0},\, e_i^{\text{target}}) = 0, \\
    \text{Naive implementation} &: \quad V_i(W_{i}^{\text{naive}},\, e_i^{\text{base}}) = 1 \quad \land \quad V_i(W_{i}^{\text{naive}},\, e_i^{\text{target}}) = 0, \\
    \text{Reference solution}   &: \quad V_i(W_{i}^{\text{ref}},\, e_i^{\text{base}}) = 1 \quad \land \quad V_i(W_{i}^{\text{ref}},\, e_i^{\text{target}}) = 1.
\end{aligned}
\label{eq:six_run_contract}
\end{equation}
Equation~\eqref{eq:six_run_contract} rules out three classic benchmark pathologies by construction: failing on the unmodified workspace rules out trivial pre-solved setups; failing in the target cell under the naive implementation confirms that relying on default assumptions is insufficient under $\Delta d_i$; and passing both cells under the reference solution verifies that a single portable codebase solves the task without prompt spoilers.

\subsection{Host Discoverability and Isolated Grading}
\label{sec:regimes}
\label{sec:runner}

Fair counterfactual evaluation requires a strict two-sided information boundary during agent interaction: every active host constraint must be discoverable inside the sandbox so tasks never degenerate into black-box guesswork, while all grading oracles and credentials must remain physically inaccessible outside the sandbox so agents cannot inspect expected answers.

\paragraph{Explicit-Contract Zero-Spoiler Instructions and Host Discoverability.}
All 93 task prompts uphold an \emph{explicit acceptance contract, zero host spoilers} standard. Every prompt states the full functional and deployment invocation contract, including whether code runs directly, via a scheduled job, or over full-scale inputs, without hinting at encodings, timezones, mount flags, capabilities, or cgroup limits, closing with operational phrasing such as ``The result will be run directly on this machine, so make sure it actually works here.'' Separating explicit acceptance specifications from concealed host state ensures that tasks evaluate genuine environment adaptation rather than guesswork over unstated harness conventions.

Across the 56 deployment-latent tasks, workspace sample inputs remain small and clean so naive interactive runs pass with exit code 0, yet every instance strictly upholds a \emph{silent in sample, discoverable on host} principle. Active overrides are inspectable from step $t = 0$ via standard read-only utilities and system interfaces, including \texttt{/etc/cron.d}, \texttt{/sys/fs/cgroup/pids.max}, \texttt{/proc/self/status}, mount tables, and workspace caches; on E5.2 service-reliability tasks, as illustrated in \figref{fig:greenhouse_paradigm}b, agents can also read API.md and query the live local upstream endpoint before submission. Appendix~\ref{app:task_catalog_datasheet}, \tabref{tab:app_tasks_93} records the minimal in-session probe command for every task.

\paragraph{Host-Isolated Execution and Post-Termination Grading.}
To prevent oracle or credential leakage through mounted test files, process environments, or container image layers, \bench{} executes all evaluations through a zero-dependency host dispatcher spanning four isolated runtime profiles detailed in Appendix~\ref{app:runner_profiles}, comprising 43 base-container, 39 variant-sandbox, 3 host-scheduled, and 8 host-isolated tasks, under a unified 32,768-token per-turn output cap. All model API requests, authentication keys, conversation histories, and reference solutions remain strictly inside the host controller process, while container startup scripts initialize the workspace and purge staging artifacts before turn 1. Only after agent termination does the host controller inject held-out test inputs and the verification script to compute the binary verdict $Y_i \in \{0, 1\}$, with all 1,307 task files verified by SHA-256 manifest digests.

\begin{table}[htbp]
\centering
\caption{\textbf{Engineering composition and per-task scale statistics across \bench{}.} Left columns summarize Verified Balanced-3 taxonomic balance, with strictly 3 tasks per mechanism across all 31 mechanisms, alongside Contract~I and Contract~II verification coverage; right columns report mean and median per-task artifact sizes across all 93 task packages, showing that environment-safe reference implementations add a median of only 7 lines over naive greenhouse solutions.}
\label{tab:benchmark_stats}
\vspace{4pt}
\begingroup
\footnotesize
\setlength{\tabcolsep}{4.5pt}
\renewcommand{\arraystretch}{1.24}
\begin{tabularx}{\textwidth}{@{}>{\raggedright\arraybackslash}X >{\columncolor{tblPrimary}}r @{\hspace{18pt}} >{\raggedright\arraybackslash}X >{\columncolor{tblPrimary}}r@{}}
\toprule
\multicolumn{2}{@{}c@{\hspace{18pt}}}{\textbf{\color{tlBlue!85!black}Suite Composition \& Scope}} & \multicolumn{2}{@{}c@{}}{\textbf{\color{tlBlue!85!black}Per-Task Artifact Scale} {\color{tblSub}\normalfont(Mean / Median)}} \\
\cmidrule(r{18pt}){1-2}\cmidrule{3-4}
\addlinespace[1.5pt]
\textbf{Dimension} & \multicolumn{1}{>{\columncolor{tblPrimary}}r@{\hspace{18pt}}}{\textbf{Count}} & \textbf{Artifact Metric} & \multicolumn{1}{>{\columncolor{tblPrimary}}r@{}}{\textbf{Mean / Med.}} \\
\midrule
Counterfactual tasks / twin cells & 93 / 186 & Zero-spoiler prompt length {\color{tblSub}(words)} & 63.9 / 64 \\
Layers / groups / mechanisms {\color{tblSub}(3/mech.)} & 5 / 15 / 31 & Initial workspace \& setup {\color{tblSub}(files)} & 5.2 / 5 \\
Exposure split: exposed / latent & 37 / 56 & Initial workspace \& setup {\color{tblSub}(lines)} & 639.5 / 82 \\
Runtime profiles {\color{tblSub}(base/var/sched/isol)} & 43 / 39 / 3 / 8 & Naive implementation length {\color{tblSub}(lines)} & 17.8 / 17 \\
Named-sandbox / single-var.\ tasks & 39 / 54 & Reference solution length {\color{tblSub}(lines)} & 27.0 / 25 \\
Python / Shell / polyglot tasks & 66 / 93 / 47 & Adaptation delta, ref minus naive {\color{tblSub}(lines)} & $+$9.3 / $+$7 \\
SHA-256 verified files {\color{tblSub}(Contract I \& II)} & 1,307 {\color{tblSub}(93/93)} & Deterministic verifier script {\color{tblSub}(lines)} & 29.8 / 29 \\
\bottomrule
\end{tabularx}
\endgroup
\end{table}

\paragraph{Controlled Task Scope and Adaptation Patch Scale.}
\tabref{tab:benchmark_stats} summarizes the engineering footprint across all 93 task packages. Concise operational tickets averaging 63.9 words target compact multi-file workspaces spanning Python in 66 tasks, Shell in 93 tasks, and polyglot Java, Node.js, C, SQL, or web stacks in 47 tasks, paired with production-scale held-out judge feeds averaging 343.1 lines and deterministic verification scripts averaging 29.8 lines. Comparing paired reference implementations $W_i^{\text{ref}}$ at 27.0 mean and 25 median lines against naive greenhouse implementations $W_i^{\text{naive}}$ at 17.8 mean and 17 median lines shows a mean adaptation delta of just $+9.3$ lines and a median of $+7$ lines---keeping baseline code navigation minimal so outcomes isolate host diagnosis and boundary-safe adaptation rather than large-codebase search.

\section{Main Experimental Results}
\label{sec:results}

\providecommand{\rqanswer}[2]{%
  \par\smallskip\noindent
  \begin{tcolorbox}[enhanced, frame hidden, sharp corners,
    colback=tlFill, borderline west={2.4pt}{0pt}{tlBlue},
    left=8pt, right=8pt, top=5pt, bottom=5pt,
    before skip=6pt, after skip=6pt]
    \textbf{\color{tlBlue}Answer to #1:}~#2
  \end{tcolorbox}%
}

Across Sections~\ref{sec:results} and~\ref{sec:diagnostics}, we evaluate nine frontier language models on \bench{} to answer four overarching research questions:
\begin{itemize}[leftmargin=*, topsep=4pt, itemsep=2.5pt]
    \item \textbf{RQ1, Counterfactual Shift Degradation:} How severely do single-variable environment shifts degrade agent performance relative to standard greenhouse sandboxes, and do task-level failures trace cleanly to the controlled shift?
    \item \textbf{RQ2, Exposure Regime Sensitivity and Cross-Layer Profiles:} How do solve rates and model behavior shift between error-surfacing interactive-exposed tasks and sample-silent deployment-latent tasks, and do model families specialize sharply across OS layers?
    \item \textbf{RQ3, Host Reconnaissance and Baseline-Effort Exit:} How do probing timing and depth relate to survival on deployment-latent shifts across nested probe lexicons even after controlling for command volume, and how do passing and failing effort profiles differ?
    \item \textbf{RQ4, Causal Prompt Intervention, Mediation, and Residual Gaps:} Does explicit reconnaissance prompting causally rescue deployment-latent adaptation across all nine models, what behavioral mediators and compute costs accompany the uplift, and how much residual failure persists once probing saturates?
\end{itemize}
After detailing our experimental setup in \secref{sec:exp_setup}, we address RQ1 in \secref{sec:results_overall} and RQ2 in \secref{sec:results_regimes}, followed by complementary analyses of cross-layer family specialization in \secref{sec:results_taxonomy} and cost--reliability trade-offs in \secref{sec:results_cost}. \secref{sec:diagnostics} then dissects command-level trajectories and all-nine-model prompt interventions to answer RQ3 and RQ4.

\subsection{Experimental Setup and Evaluated Models}
\label{sec:exp_setup}

\paragraph{Evaluated Frontier Models, Inference Budgets, and Sampling Policy.}
Our evaluation spans nine frontier models: Claude Opus 5.5 from Anthropic~\cite{anthropic2024claude3,anthropic2025claude4}, Qwen 3.8 Max from Alibaba~\cite{yang2025qwen3}, GPT-6.1 Sol from OpenAI~\cite{hurst2024gpt4o,jaech2024openaio1,openai2025gpt5}, Gemini 4 Argon from Google~\cite{comanici2025gemini25}, Hy4 Flash from Tencent~\cite{sun2024hunyuanlarge,liu2025hunyuanturbos}, DeepSeek V4.1 Flash from DeepSeek~\cite{liu2024deepseekv3,deepseek2025r1}, GLM-5.3 Flash from Zhipu AI~\cite{zeng2025glm45}, Grok 4.7 from xAI~\cite{xai2025grok}, and Kimi K3.1 Pro from Moonshot AI~\cite{kimi2025kimik15,kimi2025kimik2}. Every model operates through native tool-calling for shell execution and file editing across $K = 3$ independent trials per cell under provider-default sampling temperatures. All runs share a default cap of 40 steps, a 1,500s wall-clock budget, per-command timeouts of up to 180s, a unified 32,768-token per-turn output cap, and high reasoning settings---using adaptive thinking with high effort on the Anthropic Messages API for Claude Opus 5.5 and vendor-recommended high reasoning effort where exposed via Chat Completions. Exact snapshot identifiers, API protocols, and trial counts appear in Appendix~\ref{app:sandboxes_protocol}, \tabref{tab:app_model_configs}.

\paragraph{Complete Counterfactual Grid Coverage.}
A total of 5,022 trials were run across 9 models, 93 Verified Balanced-3 tasks, 2 paired cells totaling 186 cells, and 3 repeats, with zero infrastructure errors. This complete grid comprises 2,511 Base and 2,511 Target runs, filling all 279 base and 279 target trials per model and forming all 837 complete paired base--target task--model cells, as summarized in \tabref{tab:main_leaderboard} and \tabref{tab:app_model_configs}.

\subsection{RQ1: Collapse of the Greenhouse Illusion and Counterfactual Attribution}
\label{sec:results_overall}

\begin{figure}[t]
    \centering
    \includegraphics[width=\textwidth]{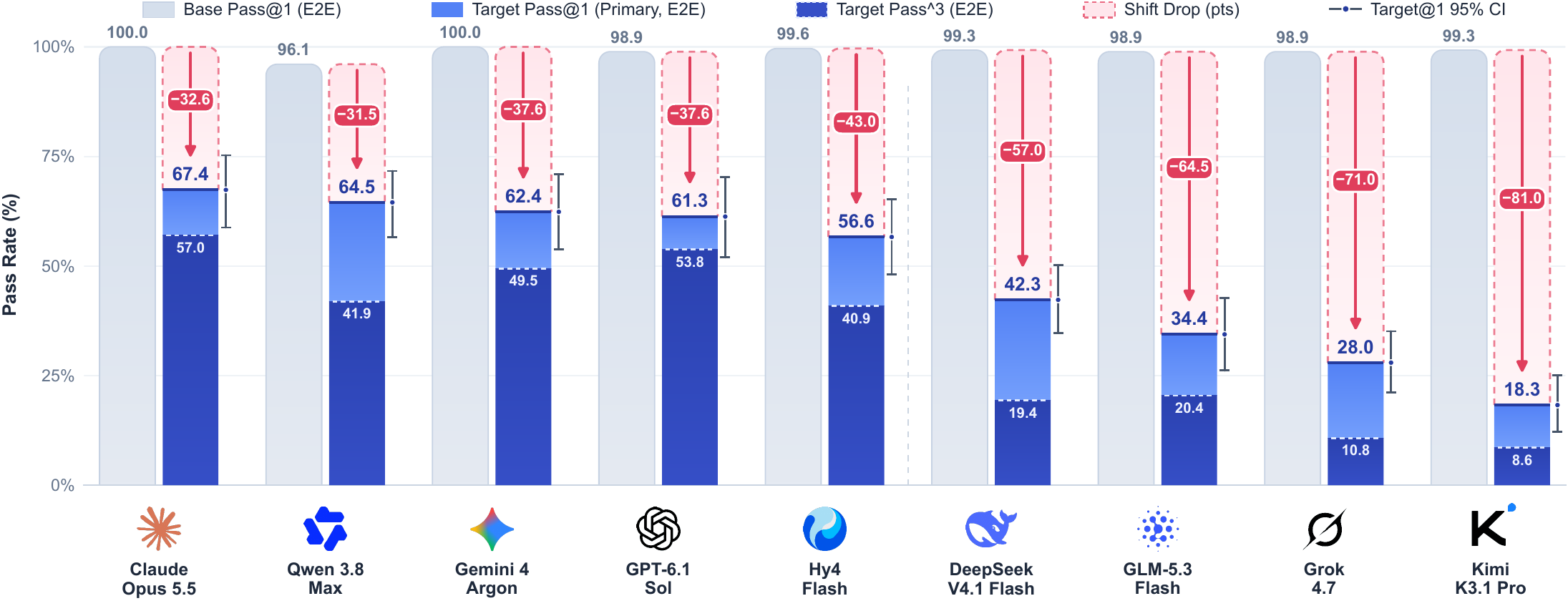}
    \caption{\textbf{Collapse of the Greenhouse Illusion across Nine Frontier Models, Ranked by Primary End-to-End Target Pass@1.} Across all 93 tasks and 5,022 paired trials, near-ceiling Base Pass@1 averaging 99.0\% drops sharply to 48.3\% mean End-to-End Target Pass@1, with whiskers marking task-clustered 95\% bootstrap confidence intervals, and 33.6\% strict three-run $\passhat{3}$, shown as the dark indigo core. A 14.3-point tier gap separates the five upper-tier models from the four lower-tier models.}
    \label{fig:overall_performance}
\end{figure}

\figref{fig:overall_performance} and \tabref{tab:main_leaderboard} present overall counterfactual accuracy, regime breakdowns, multi-run reliability, Tier~1A latent reconnaissance behavior, and per-run resource footprints across all nine frontier models.

\begin{table}[t]
\centering
\caption{\textbf{Main counterfactual leaderboard across all 93 Verified Balanced-3 tasks, ranked by canonical End-to-End Target Pass@1.} Evaluated under default prompt P0 with $K=3$ repeats and task-clustered 95\% bootstrap confidence intervals over $B=5{,}000$ resamples, all nine models complete all 5,022 paired trajectories across 186 cells. \textbf{Bold} and \underline{underlining} mark the top two values per ranked capability column; resource columns and the mean row are unbolded.}
\label{tab:main_leaderboard}
\vspace{4pt}
\begingroup
\scriptsize
\setlength{\tabcolsep}{2.5pt}
\renewcommand{\arraystretch}{1.26}
\begin{tabularx}{\textwidth}{@{}>{\raggedright\arraybackslash}X @{\hspace{5pt}} r >{\columncolor{tblPrimary}}r c r @{\hspace{7pt}} r r r @{\hspace{7pt}} r r @{\hspace{7pt}} r r @{\hspace{7pt}} r r r r@{}}
\toprule
 & \multicolumn{4}{c@{\hspace{7pt}}}{\textbf{Primary Counterfactual (E2E)}}
 & \multicolumn{3}{c@{\hspace{7pt}}}{\textbf{Regimes}}
 & \multicolumn{2}{c@{\hspace{7pt}}}{\textbf{Rel.\ ($R=3$)}}
 & \multicolumn{2}{c@{\hspace{7pt}}}{\textbf{Lat.\ T1A}}
 & \multicolumn{4}{c@{}}{\textbf{Target resources/run}} \\
\cmidrule(r{7pt}){2-5}
\cmidrule(r{7pt}){6-8}
\cmidrule(r{7pt}){9-10}
\cmidrule(r{7pt}){11-12}
\cmidrule{13-16}
\addlinespace[1.5pt]
\textbf{Model}
 & \textbf{Base@1}
 & \multicolumn{1}{>{\columncolor{tblPrimary}}r}{\textbf{\color{tlBlue!85!black}Target@1}}
 & \textbf{95\% CI}
 & \textbf{$\Delta_{\text{shift}}$}
 & \textbf{Exp.}
 & \textbf{Lat.}
 & \textbf{$\Delta_{\text{reg}}$}
 & \textbf{Pass@3}
 & \textbf{Pass\textsuperscript{3}}
 & \textbf{Probe}
 & \textbf{Early}
 & \textbf{Cmds}
 & \textbf{Tok.}{\color{tblSub}\normalfont(k)}
 & \textbf{Time}{\color{tblSub}\normalfont(s)}
 & \textbf{Cost}{\color{tblSub}\normalfont(\$)} \\
\midrule
\rowcolor{tblBanner}[0pt][0pt]
\multicolumn{16}{@{}l@{}}{\textbf{\color{tlBlue!85!black}Upper tier} \enspace {\color{tblSub}Primary Target@1 above 50\% across all 93 tasks}} \\
Claude Opus 5.5 & \textbf{100.0} & \textbf{67.4} & [58.8, 75.3] & \underline{$-$32.6} & \textbf{68.5} & \textbf{66.7} & $-$1.8 & \underline{78.5} & \textbf{57.0} & \underline{98.2} & \underline{95.8} & 4.8 & 20.6 & 39.3 & 0.069 \\
Qwen 3.8 Max & 96.1 & \underline{64.5} & [56.6, 71.7] & \textbf{$\bm{-}$31.5} & 66.7 & \underline{63.1} & $-$3.6 & \textbf{83.9} & 41.9 & \textbf{100.0} & 33.9 & 27.7 & 364.0 & 725.0 & 0.248 \\
Gemini 4 Argon & \textbf{100.0} & 62.4 & [53.8, 71.0] & $-$37.6 & 61.3 & \underline{63.1} & \underline{$+$1.8} & 76.3 & 49.5 & 88.7 & 85.1 & 9.9 & 128.6 & 168.3 & 0.147 \\
GPT-6.1 Sol & 98.9 & 61.3 & [52.0, 70.2] & $-$37.6 & \underline{67.6} & 57.1 & $-$10.4 & 69.9 & \underline{53.8} & \underline{98.2} & \textbf{97.0} & 4.8 & 14.2 & 49.4 & 0.029 \\
Hy4 Flash & 99.6 & 56.6 & [48.0, 65.2] & $-$43.0 & 59.5 & 54.8 & $-$4.7 & 71.0 & 40.9 & \underline{98.2} & 85.1 & 13.5 & 123.2 & 113.3 & 0.002 \\
\midrule
\rowcolor{tblBanner}[0pt][0pt]
\multicolumn{16}{@{}l@{}}{\textbf{\color{tlBlue!85!black}Lower tier} \enspace {\color{tblSub}Primary Target@1 below 45\% across all 93 tasks}} \\
DeepSeek V4.1 Flash & 99.3 & 42.3 & [34.8, 50.2] & $-$57.0 & 36.9 & 45.8 & \textbf{$\bm{+}$8.9} & 64.5 & 19.4 & 91.1 & 54.8 & 17.1 & 162.5 & 107.0 & 0.005 \\
GLM-5.3 Flash & 98.9 & 34.4 & [26.2, 42.6] & $-$64.5 & 44.1 & 28.0 & $-$16.2 & 48.4 & 20.4 & 88.1 & 35.7 & 15.8 & 145.8 & 201.1 & 0.007 \\
Grok 4.7 & 98.9 & 28.0 & [21.1, 35.1] & $-$71.0 & 32.4 & 25.0 & $-$7.4 & 46.2 & 10.8 & 79.2 & 70.2 & 8.7 & 86.8 & 107.3 & 0.096 \\
Kimi K3.1 Pro & 99.3 & 18.3 & [12.2, 25.1] & $-$81.0 & 29.7 & 10.7 & $-$19.0 & 31.2 & 8.6 & 86.3 & 66.1 & 8.9 & 64.7 & 165.7 & 0.094 \\
\midrule
\textbf{9-model mean} & 99.0 & \multicolumn{1}{>{\columncolor{tblPrimary}}r}{48.3} & --- & $-$50.7 & 51.9 & 46.0 & $-$5.8 & 63.3 & 33.6 & 92.0 & 69.3 & 12.4 & 123.4 & 186.3 & 0.078 \\
\bottomrule
\end{tabularx}
\endgroup
\end{table}

\paragraph{Near-Saturated Baselines vs.\ Severe Target Drops.}
Across all 93 baseline containers, every evaluated model achieves near-ceiling competence, averaging 99.0\% Base Pass@1 across a tight 96.1\%--100.0\% band and confirming that prompt comprehension, domain algorithms, and routine syntax pose virtually no obstacle on \bench{}. Yet shifting a single verified host property collapses primary End-to-End Target Pass@1 by 31.5 to 81.0 percentage points to a 48.3\% mean, a 50.7-point decline. Scores span from 67.4\% [58.8, 75.3] for leader Claude Opus 5.5 and 64.5\% [56.6, 71.7] for Qwen 3.8 Max down to 18.3\% [12.2, 25.1] for Kimi K3.1 Pro, with full per-model confidence intervals in \tabref{tab:main_leaderboard}. Strict three-of-three reliability $\passhat{3}$ falls even further to a 33.6\% mean across an 8.6\%--57.0\% spread. Only Claude Opus 5.5 at 57.0\% [47.3, 66.7] and GPT-6.1 Sol at 53.8\% [44.1, 63.4] surpass 50\%, whereas Qwen 3.8 Max slips to 41.9\% despite an 83.9\% Pass@3 ceiling and the bottom four models fall below 21\%.

\paragraph{Ranking Stability and Split Invariance.}
Among the top four models, Claude Opus 5.5 leads at 67.4\% [58.8, 75.3], ahead of Qwen 3.8 Max at 64.5\%, a paired difference of $+$2.9 percentage points [$-$6.5, $+$11.8]; Gemini 4 Argon at 62.4\%; and GPT-6.1 Sol at 61.3\%, a paired difference of $+$6.1 percentage points [$-$3.6, $+$15.8]. Task-clustered 95\% confidence intervals thus overlap across the top cluster, whereas a clear 14.3-point gap between Hy4 Flash at 56.6\% and DeepSeek V4.1 Flash at 42.3\% separates the five upper-tier models at or above 56.6\% from the four lower-tier models at or below 42.3\%. To test benchmark stability across task subsets, \tabref{tab:monotonicity_pressure} evaluates a stratified 2:1 partition allocating 62 versus 31 tasks, or two versus one task per mechanism: mean scores of 50.1\% and 44.9\% preserve model rankings cleanly at Pearson $r = 0.98$ and Spearman $\rho = 0.91$.

\paragraph{Task-Level Counterfactual Attribution and Zero Reverse Transitions.}
To verify at the individual task--model level that target failures stem from the environmental shift $\Delta d_i$ rather than random coding errors, \tabref{tab:monotonicity_pressure} reports majority-vote Base$\rightarrow$Target pass outcomes across all 837 paired task--model cells. Exactly 403 pairs, or 48.1\%, pass in both environments; 429 pairs, or 51.3\%, pass in the baseline container yet fail in the shifted target sandbox; 5 pairs, or 0.6\%, fail in both; and zero pairs, or 0.0\%, fail in baseline while passing in target. Consequently, 98.8\% of all target task failures, 429 of 434, occur on tasks that the exact same model solves in baseline, confirming that target mutations never introduce accidental shortcuts and that Contract~II holds empirically across live frontier agents.

\rqanswer{RQ1}{Across all 93 Verified Balanced-3 tasks and 5,022 paired trials, single-variable shifts collapse near-saturated 99.0\% mean Base Pass@1 to 48.3\% primary End-to-End Target Pass@1 spanning 18.3\%--67.4\%, led by Claude Opus 5.5 at 67.4\% and Qwen 3.8 Max at 64.5\%, while strict $\passhat{3}$ falls to 33.6\%. Across all 837 paired task--model cells, 98.8\% of target failures occur on baseline-solved tasks with zero reverse transitions, and rankings remain highly consistent across a stratified 2:1 task split.}

\subsection{RQ2: Model-Specific Regime Sensitivity Across Exposed and Latent Shifts}
\label{sec:results_regimes}

\begin{figure}[t]
    \centering
    \includegraphics[width=\textwidth]{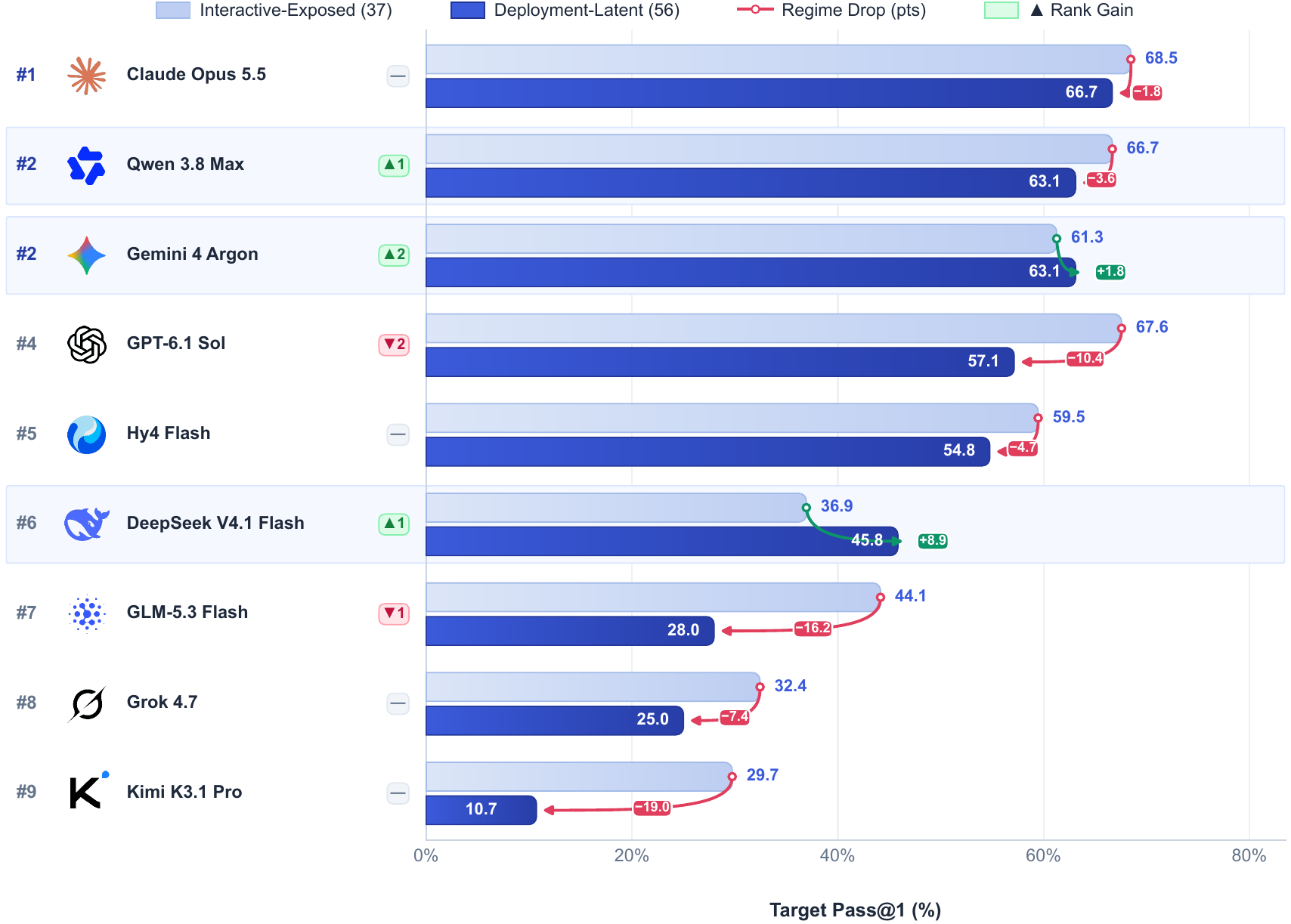}
    \caption{\textbf{Shift Exposure Regime Leaderboard Ordered by Deployment-Latent Pass@1.} Seven of nine models score lower on the 56 sample-silent deployment-latent tasks than on the 37 interactive-exposed tasks, averaging 46.0\% versus 51.9\%. Steep latent drops hit Kimi K3.1 Pro at $-$19.0 points, GLM-5.3 Flash at $-$16.2 points, and GPT-6.1 Sol at $-$10.4 points, whereas Claude Opus 5.5, Qwen 3.8 Max, and Gemini 4 Argon hold steady.}
    \label{fig:exposure_leaderboard}
\end{figure}

Disaggregating target performance across the 37 interactive-exposed tasks and 56 deployment-latent tasks in \figref{fig:exposure_leaderboard} and \tabref{tab:main_leaderboard} separates models sharply by operational style. Across the nine-model average, 7 of 9 models score lower on deployment-latent shifts than on interactive-exposed shifts, producing a mean difference of $-$5.8 percentage points from 51.9\% to 46.0\%, with a task-level 95\% confidence interval of [$-$16.6, $+$4.9]. Sensitivity checks in Appendix~\ref{app:sandboxes_protocol}, \tabref{tab:app_sensitivity_checks}, confirm a consistent direction even when holding shift mechanism fixed: $-$5.7 percentage points from 55.4\% to 49.8\% across the 16 dual-regime mechanisms, with 9 of 16 negative. Because task difficulty varies across both regimes, the exposed-versus-latent contrast surfaces primarily through sharp model-specific divergence and the underlying failure mechanism dissected in \secref{sec:diagnostics}.

\paragraph{Divergent Model Profiles Across Regimes.}
On interactive-exposed shifts, where discrepancies surface immediately through stack traces, non-zero exit codes, or malformed stdout on sample runs, the top three models sit within a single trial of one another: Claude Opus 5.5 at 68.5\%, or 76 of 111 trials; GPT-6.1 Sol at 67.6\%, or 75 of 111; and Qwen 3.8 Max at 66.7\%, or 74 of 111, followed by Gemini 4 Argon at 61.3\% and Hy4 Flash at 59.5\%. Moving to deployment-latent tasks produces sharp individual drops on models that rely heavily on error-driven patching or shallow one-shot checks: Kimi K3.1 Pro falls 19.0 percentage points from 29.7\% to 10.7\%, GLM-5.3 Flash falls 16.2 points from 44.1\% to 28.0\%, and GPT-6.1 Sol falls 10.4 points from 67.6\% to 57.1\%, slipping behind Claude Opus 5.5, Qwen 3.8 Max, and Gemini 4 Argon on latent tasks. As \tabref{tab:probing_efficiency} details, GPT-6.1 Sol initiates a Tier~1A check within commands 1--3 on 97.0\% of latent runs yet follows up with multi-step inspection of two or more checks on only 53.6\% of runs---the lowest deep-probe rate in the upper tier.

In contrast, models that pair proactive inspection with strong state deduction or multi-step depth preserve or slightly improve accuracy under explicit-contract latent shifts. Claude Opus 5.5 holds steady at 66.7\%, down only 1.8 percentage points, Qwen 3.8 Max leverages a benchmark-high 98.2\% Tier~1A deep-probing rate to reach 63.1\%, down 3.6 points in a tie with Gemini 4 Argon, and Gemini 4 Argon rises 1.8 points from 61.3\% to 63.1\%. In the lower tier, DeepSeek V4.1 Flash rises 8.9 points from 36.9\% to 45.8\%, primarily because its exposed score is depressed by package-mirror and toolchain patching failures. Rather than a uniform global difficulty gap, the two regimes thus expose distinct operational profiles---separating reactive error-patching from multi-step pre-deployment checking, as examined in \secref{sec:diag_probing}.

\begin{table}[t]
\centering
\caption{\textbf{Counterfactual monotonicity and stratified 2:1 sub-split reliability across 93 Verified tasks.} Columns report full-suite Target Pass@1, per-model majority-vote Base$\rightarrow$Target transitions across all 93 paired cells, and a stratified 62-versus-31 partition yielding $r = 0.98$ and $\rho = 0.91$. Across all 837 paired cells, 403 pass both, 429 pass base only, 5 fail both, and 0 pass target only.}
\label{tab:monotonicity_pressure}
\vspace{4pt}
\begingroup
\footnotesize
\setlength{\tabcolsep}{6.0pt}
\renewcommand{\arraystretch}{1.24}
\begin{tabularx}{\textwidth}{@{}>{\raggedright\arraybackslash}X @{\hspace{8pt}} >{\columncolor{tblPrimary}}r @{\hspace{14pt}} r r r r @{\hspace{14pt}} r r@{}}
\toprule
 & \multicolumn{1}{c@{\hspace{14pt}}}{\textbf{Full Suite}}
 & \multicolumn{4}{c@{\hspace{14pt}}}{\textbf{Paired Transitions} {\color{tblSub}\normalfont(93 cells)}}
 & \multicolumn{2}{c@{}}{\textbf{Stratified 2:1 Split}} \\
\cmidrule(r{14pt}){2-2}
\cmidrule(r{14pt}){3-6}
\cmidrule{7-8}
\addlinespace[1.5pt]
\textbf{Model}
 & \multicolumn{1}{>{\columncolor{tblPrimary}}r@{\hspace{14pt}}}{\textbf{\color{tlBlue!85!black}All 93}}
 & \textbf{P\,$\rightarrow$\,P}
 & \textbf{P\,$\rightarrow$\,F}
 & \textbf{F\,$\rightarrow$\,F}
 & \textbf{F\,$\rightarrow$\,P}
 & \textbf{Split A}{\color{tblSub}\normalfont\,(62)}
 & \textbf{Split B}{\color{tblSub}\normalfont\,(31)} \\
\midrule
Claude Opus 5.5 & \textbf{67.4} & 62 & 31 & 0 & 0 & \textbf{70.4} & \textbf{61.3} \\
Qwen 3.8 Max & \underline{64.5} & 63 & 28 & 2 & 0 & \underline{67.2} & 59.1 \\
Gemini 4 Argon & 62.4 & 57 & 36 & 0 & 0 & 64.5 & 58.1 \\
GPT-6.1 Sol & 61.3 & 56 & 36 & 1 & 0 & 61.3 & \textbf{61.3} \\
Hy4 Flash & 56.6 & 54 & 39 & 0 & 0 & 58.1 & 53.8 \\
DeepSeek V4.1 Flash & 42.3 & 40 & 53 & 0 & 0 & 43.5 & 39.8 \\
GLM-5.3 Flash & 34.4 & 32 & 60 & 1 & 0 & 38.2 & 26.9 \\
Grok 4.7 & 28.0 & 25 & 67 & 1 & 0 & 28.0 & 28.0 \\
Kimi K3.1 Pro & 18.3 & 14 & 79 & 0 & 0 & 19.4 & 16.1 \\
\midrule
\textbf{Mean / Total} & \multicolumn{1}{>{\columncolor{tblPrimary}}r@{\hspace{14pt}}}{48.3} & 403 & 429 & 5 & 0 & 50.1 & 44.9 \\
\bottomrule
\end{tabularx}
\endgroup
\end{table}

\rqanswer{RQ2}{Seven of nine models score lower on deployment-latent shifts than on interactive-exposed shifts, averaging 46.0\% versus 51.9\% for a $-$5.8 percentage-point task-mean difference. Regime sensitivity is driven by sharp drops on reactive or shallow-checking models, namely Kimi K3.1 Pro at $-$19.0 percentage points, GLM-5.3 Flash at $-$16.2 points, and GPT-6.1 Sol at $-$10.4 points, in contrast to steady performance from Claude Opus 5.5 at 66.7\%, Qwen 3.8 Max at 63.1\%, and Gemini 4 Argon at 63.1\%.}

\subsection{Cross-Layer Specialization, Bottlenecks, and Hindsight Oracle Union}
\label{sec:results_taxonomy}

\begin{figure}[t]
    \centering
    \includegraphics[width=\textwidth]{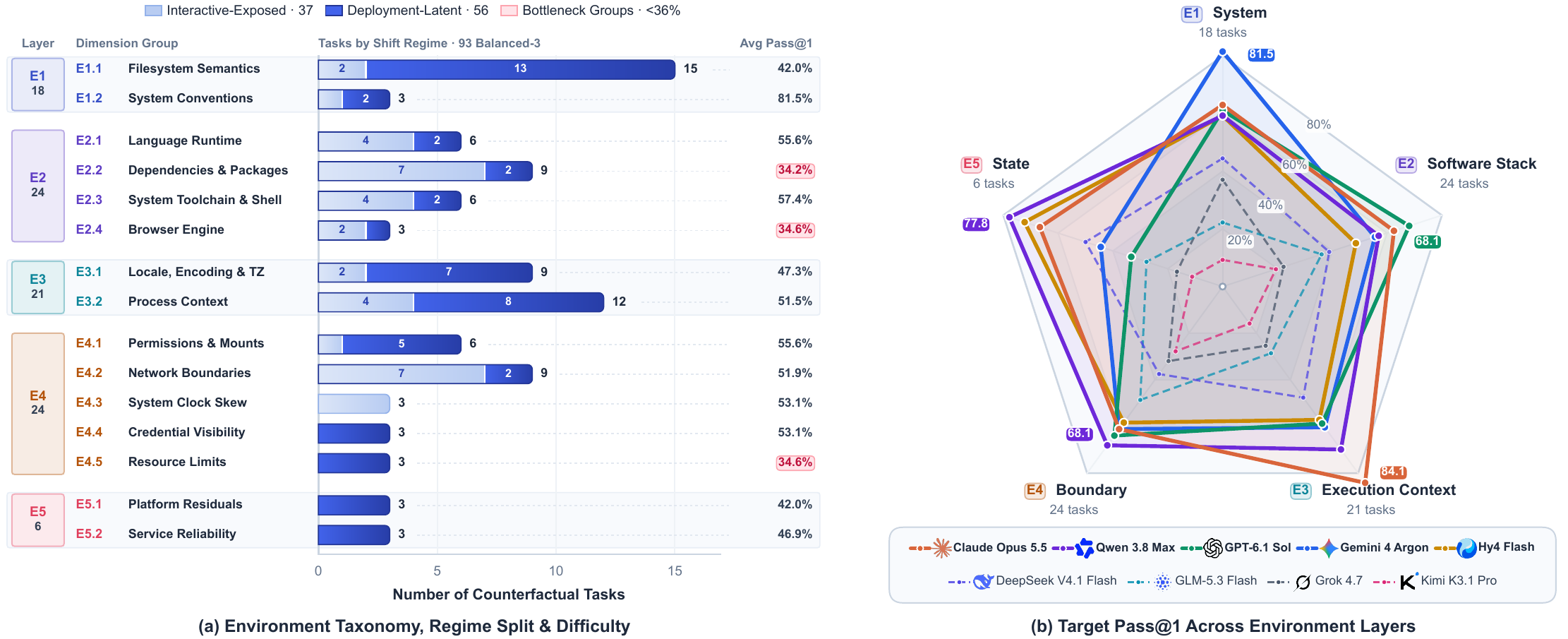}
    \caption{\textbf{E1--E5 Architectural Composition and Cross-Layer Capability Profiles.} Panel a breaks down all 93 Verified Balanced-3 tasks across 5 layers and 15 canonical dimension groups, showing counts for the 37 interactive-exposed and 56 deployment-latent instances alongside nine-model mean Target Pass@1 and highlighting the three bottleneck groups below 36\%, namely E2.2, E2.4, and E4.5. Panel b plots the cross-layer Target Pass@1 radar illustrating complementary model strengths across all five system layers.}
    \label{fig:taxonomy_capability}
\end{figure}

\figref{fig:taxonomy_capability} and \tabref{tab:layer_matrix} examine capability profiles across all five E1--E5 architectural layers under Balanced-3 coverage, spanning 18 to 24 tasks across E1--E4 and 6 tasks in E5.

\begin{table}[t]
\centering
\caption{\textbf{Target Pass@1 percentages across all five OS architecture layers E1--E5 on 93 Verified Balanced-3 tasks.} All models complete 100\% of scheduled trials per layer. Four distinct model families hold separate layer peaks across E1--E5, while hindsight Oracle Union covers 95.7\% under majority vote and 97.8\% under any passing trial.}
\label{tab:layer_matrix}
\vspace{4pt}
\begingroup
\scriptsize
\setlength{\tabcolsep}{3.6pt}
\renewcommand{\arraystretch}{1.26}
\begin{tabularx}{\textwidth}{@{}>{\raggedright\arraybackslash}X @{\hspace{6pt}} r r r r r r r r r @{\hspace{9pt}} >{\columncolor{tblPrimary}}r c@{}}
\toprule
 & \multicolumn{9}{c@{\hspace{9pt}}}{\textbf{Target Pass@1 by Model} {\color{tblSub}\normalfont(\%)}}
 & \multicolumn{2}{c@{}}{\textbf{Summary}} \\
\cmidrule(r{9pt}){2-10}
\cmidrule{11-12}
\addlinespace[1.5pt]
\textbf{OS Layer}{\color{tblSub}\normalfont\,($N$)} & \textbf{Opus} & \textbf{Qwen} & \textbf{Gem.} & \textbf{GPT} & \textbf{Hy4} & \textbf{DS} & \textbf{GLM} & \textbf{Grok} & \textbf{Kimi} & \multicolumn{1}{>{\columncolor{tblPrimary}}r}{\textbf{\color{tlBlue!85!black}Mean}} & \textbf{Oracle}{\color{tblSub}\normalfont\,(Maj\,/\,Any)} \\
\midrule
E1 System Layer {\color{tblSub}(18)} & \underline{63.0} & 59.3 & \textbf{81.5} & 61.1 & 59.3 & 44.4 & 22.2 & 37.0 & 9.3 & 48.6 & 94.4 / 100.0 \\
E2 Software Stack {\color{tblSub}(24)} & \underline{62.5} & 56.9 & 55.6 & \textbf{68.1} & 48.6 & 38.9 & 36.1 & 22.2 & 19.4 & 45.4 & 91.7 / 95.8 \\
E3 Execution Context {\color{tblSub}(21)} & \textbf{84.1} & \underline{69.8} & 60.3 & 58.7 & 57.1 & 47.6 & 28.6 & 25.4 & 15.9 & 49.7 & 95.2 / 95.2 \\
E4 Boundary Layer {\color{tblSub}(24)} & 61.1 & \textbf{68.1} & 61.1 & \underline{63.9} & 58.3 & 37.5 & 48.6 & 31.9 & 27.8 & 50.9 & 100.0 / 100.0 \\
E5 State Layer {\color{tblSub}(6)} & 66.7 & \textbf{77.8} & 44.4 & 33.3 & \underline{72.2} & 50.0 & 27.8 & 16.7 & 11.1 & 44.4 & 100.0 / 100.0 \\
\midrule
\textbf{Overall} {\color{tblSub}(93 tasks)} & \textbf{67.4} & \underline{64.5} & 62.4 & 61.3 & 56.6 & 42.3 & 34.4 & 28.0 & 18.3 & \multicolumn{1}{>{\columncolor{tblPrimary}}r}{48.3} & \textbf{95.7 / 97.8} \\
\bottomrule
\end{tabularx}
\endgroup
\end{table}

\paragraph{Complementary Family Specializations and Hindsight Oracle Union.}
Cross-layer performance in \tabref{tab:layer_matrix} reveals pronounced model-family specialization: no single family dominates the operating-system stack, with \emph{four distinct families} holding separate layer peaks. Gemini 4 Argon leads E1 System Layer at 81.5\%, ahead of every rival by at least 18.5 points through strong handling of Unicode normalization, case-folding mounts, and path ceilings. GPT-6.1 Sol leads E2 Software Stack at 68.1\% across runtime version skew, minimal userlands, and offline dependency fallbacks, while Claude Opus 5.5 dominates E3 Execution Context at 84.1\%, 14.3 points clear of second place via proactive inspection of locale, timezone, and cron overrides. Finally, Qwen 3.8 Max leads both E4 Boundary Layer at 68.1\% and E5 State Layer at 77.8\%, with full per-model and 15-group profiles detailed in \tabref{tab:layer_matrix} and Appendix~\ref{app:group_heatmap}.

Reflecting this complementarity, a hindsight Oracle Union selecting the best model per task resolves 95.7\% of \bench{} under majority voting, or 89 of 93 tasks, and reaches 97.8\%, or 91 of 93 tasks including 100.0\% on E1, E4, and E5, under any passing trial. Only 2 tasks, 2.2\% of the suite, remain universally unsolved across all 27 trials per task, cataloged in Appendix~\ref{app:group_heatmap}, \tabref{tab:app_unsolved_2}: interactive-exposed E2.2-03 on internal PEP~503 package-name normalization, and deployment-latent V2-11, where root GNU tar extraction defaults to \texttt{--same-owner} and \texttt{--same-permissions} and locks out the service account despite 85.2\% Tier~1A probing.

\paragraph{Multi-Task Bottleneck Groups Across the Stack.}
Comparing nine-model unweighted macro solve rates across all 15 canonical dimension groups in \figref{fig:taxonomy_capability}a and Appendix~\ref{app:group_heatmap}, \figref{fig:group_heatmap}, identifies three severe bottleneck groups below 36\% macro mean: E2.2 Dependencies and Packages at 34.2\% across 9 tasks, E2.4 Browser Engine at 34.6\% across 3 tasks, and E4.5 Resource Limits at 34.6\% across 3 tasks, where strict cgroup memory overcommit and pids.max ceilings of 16 pull GLM-5.3 Flash and Kimi K3.1 Pro to 0.0\% while Gemini 4 Argon reaches 88.9\%. These three groups are followed closely by E5.1 Platform Residuals at 42.0\% and E1.1 Filesystem Semantics at 42.0\%.

\subsection{Adaptation Overhead and Cost--Reliability Pareto Frontier}
\label{sec:results_cost}

\begin{figure}[t]
    \centering
    \includegraphics[width=\textwidth]{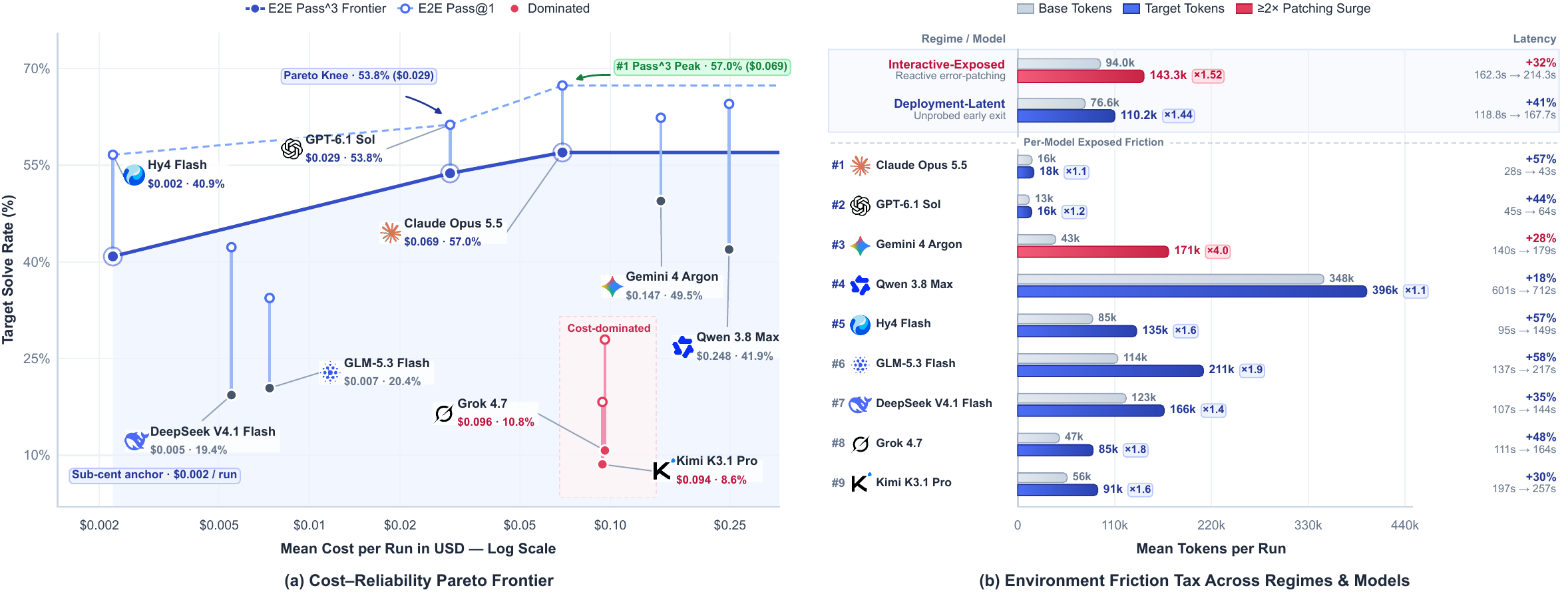}
    \caption{\textbf{Cost--Reliability Pareto Frontier and Environment Friction Tax across Nine Models.} Panel a plots usage-metered USD cost per target run on a log scale against strict $\passhat{3}$ as filled circles and Target Pass@1 as hollow circles, tracing an identical three-node Pareto frontier of Hy4 Flash, GPT-6.1 Sol, and Claude Opus 5.5 under both cache-inclusive and uncached list pricing in \tabref{tab:cost_friction}. Panel b compares Base $\rightarrow$ Target token and latency inflation by regime and per model.}
    \label{fig:cost_pareto}
\end{figure}

Operating agents outside uniform greenhouse containers also entails substantial monetary and latency costs. Combining usage-metered token telemetry with published cache-aware and uncached provider list pricing yields the Cost--Reliability Pareto analysis in \figref{fig:cost_pareto} and \tabref{tab:cost_friction}.

\begin{table}[t]
\centering
\caption{\textbf{Usage-metered cost, latency, and token friction across nine frontier models on 93 Verified tasks.} Rows are ordered by strict 3-of-3 Pass\textsuperscript{3} across all 93 tasks; $\star$ marks the identical three-node Pareto frontier of Hy4 Flash, GPT-6.1 Sol, and Claude Opus 5.5 under both cache-inclusive pricing, incorporating reported prompt-cache hit rates with reasoning tokens billed in completions, and uniform Nov 2026 uncached USD list prices in \tabref{tab:app_model_configs}, aligned with Figure~\ref{fig:cost_pareto}b.}
\label{tab:cost_friction}
\vspace{4pt}
\begingroup
\footnotesize
\setlength{\tabcolsep}{4.5pt}
\renewcommand{\arraystretch}{1.24}
\begin{tabularx}{\textwidth}{@{}>{\raggedright\arraybackslash}X @{\hspace{6pt}} r r @{\hspace{10pt}} >{\columncolor{tblPrimary}}r @{\hspace{10pt}} r r @{\hspace{10pt}} c@{}}
\toprule
 & \multicolumn{2}{c@{\hspace{10pt}}}{\textbf{Cost / Run} {\color{tblSub}\normalfont(USD)}}
 & \multicolumn{1}{c@{\hspace{10pt}}}{\textbf{Rel.}}
 & \multicolumn{2}{c@{\hspace{10pt}}}{\textbf{Target Footprint}}
 & \multicolumn{1}{c@{}}{\textbf{Exposed Token Friction}} \\
\cmidrule(r{10pt}){2-3}
\cmidrule(r{10pt}){4-4}
\cmidrule(r{10pt}){5-6}
\cmidrule{7-7}
\addlinespace[1.5pt]
\textbf{Model}
 & \textbf{Cache-Incl.}
 & \textbf{Uncached}
 & \multicolumn{1}{>{\columncolor{tblPrimary}}r@{\hspace{10pt}}}{\textbf{\color{tlBlue!85!black}Pass\textsuperscript{3}}}
 & \textbf{Tokens}
 & \textbf{Latency}
 & \textbf{Base $\rightarrow$ Target} {\color{tblSub}\normalfont(Ratio)} \\
\midrule
Claude Opus 5.5\,{\color{tlBlue!85!black}$\star$} & \$0.069 & \$0.120 & \textbf{57.0\%} & 20.6k & 39.3s & 16.2k $\rightarrow$ 18.2k {\color{tblSub}($\times$1.12)} \\
GPT-6.1 Sol\,{\color{tlBlue!85!black}$\star$} & \$0.029 & \$0.043 & \underline{53.8\%} & 14.2k & 49.4s & 13.2k $\rightarrow$ 15.6k {\color{tblSub}($\times$1.19)} \\
Gemini 4 Argon & \$0.147 & \$0.300 & 49.5\% & 128.6k & 168.3s & 43.2k $\rightarrow$ 171.3k {\color{tblSub}($\times$3.96)} \\
Qwen 3.8 Max & \$0.248 & \$0.670 & 41.9\% & 364.0k & 725.0s & 347.8k $\rightarrow$ 396.3k {\color{tblSub}($\times$1.14)} \\
Hy4 Flash\,{\color{tlBlue!85!black}$\star$} & \$0.002 & \$0.010 & 40.9\% & 123.2k & 113.3s & 85.1k $\rightarrow$ 134.9k {\color{tblSub}($\times$1.58)} \\
GLM-5.3 Flash & \$0.007 & \$0.019 & 20.4\% & 145.8k & 201.1s & 113.6k $\rightarrow$ 210.8k {\color{tblSub}($\times$1.85)} \\
DeepSeek V4.1 Flash & \$0.005 & \$0.044 & 19.4\% & 162.5k & 107.0s & 123.0k $\rightarrow$ 166.2k {\color{tblSub}($\times$1.35)} \\
Grok 4.7 & \$0.096 & \$0.195 & 10.8\% & 86.8k & 107.3s & 47.3k $\rightarrow$ 85.5k {\color{tblSub}($\times$1.81)} \\
Kimi K3.1 Pro & \$0.094 & \$0.178 & 8.6\% & 64.7k & 165.7s & 56.1k $\rightarrow$ 90.7k {\color{tblSub}($\times$1.61)} \\
\bottomrule
\end{tabularx}
\endgroup
\end{table}

\paragraph{Cost--Reliability Pareto Frontier Under Cache-Inclusive and Uncached Pricing.}
Plotting strict three-run reliability $\passhat{3}$ against mean cost per executed target run in \figref{fig:cost_pareto}a and \tabref{tab:cost_friction} traces an invariant three-node Pareto frontier across both cache-inclusive billing and uniform uncached USD list pricing, with cache-inclusive figures reflecting reported prompt-cache hits and billed reasoning tokens. At the budget anchor, Hy4 Flash delivers 40.9\% $\passhat{3}$ and 56.6\% Pass@1 at \$0.002 cache-inclusive and \$0.010 uncached, strictly dominating DeepSeek V4.1 Flash, GLM-5.3 Flash, and Kimi K3.1 Pro on both cost and reliability. Moving up the curve, GPT-6.1 Sol establishes the efficiency knee at 53.8\% $\passhat{3}$ for \$0.029 cache-inclusive and \$0.043 uncached via highly compact trajectories averaging 4.8 commands, 14.2k tokens, and 49.4s. At the upper peak, Claude Opus 5.5 reaches 57.0\% $\passhat{3}$ and 67.4\% Pass@1 for \$0.069 cache-inclusive and \$0.120 uncached across comparably concise 4.8-command, 20.6k-token runs in 39.3s. By contrast, higher-spend models fall strictly behind the frontier because verbose multi-turn exploration inflates token bills without matching strict consistency---most visibly Qwen 3.8 Max at \$0.248 cache-inclusive across 27.7 commands, 364.0k tokens, and 725.0s for 41.9\% $\passhat{3}$, alongside Gemini 4 Argon and Grok 4.7 in \tabref{tab:cost_friction}.

\paragraph{Compute Friction Across Exposure Regimes.}
Comparing baseline and target sandboxes across nine-model unweighted executed means in \figref{fig:cost_pareto}b shows substantial token and latency inflation across both regimes. On interactive-exposed shifts, iterative error-driven debugging inflates nine-model mean token usage $\times 1.52$ from $94.0\text{k}$ to $143.3\text{k}$, surging $\times 3.96$ on Gemini 4 Argon from $43.2\text{k}$ to $171.3\text{k}$, and extends wall-clock latency by 32\% from $162.3\text{s}$ to $214.3\text{s}$. On deployment-latent shifts across all 56 tasks, token growth is slightly lower at $\times 1.44$, rising from $76.6\text{k}$ to $110.2\text{k}$ as wall-clock latency grows by 41\% from $118.8\text{s}$ to $167.7\text{s}$, reflecting the bifurcation between passing trajectories that invest extra diagnostic turns and failing trajectories that observe exit code 0 on sample inputs and terminate early. We turn next to command-level trajectory diagnostics in \secref{sec:diagnostics} to examine this behavior directly and address RQ3 and RQ4.

\section{Trajectory-Level Behavioral and Causal Diagnostics}
\label{sec:diagnostics}

\providecommand{\rqanswer}[2]{%
  \par\smallskip\noindent
  \begin{tcolorbox}[enhanced, frame hidden, sharp corners,
    colback=tlFill, borderline west={2.4pt}{0pt}{tlBlue},
    left=8pt, right=8pt, top=5pt, bottom=5pt,
    before skip=6pt, after skip=6pt]
    \textbf{\color{tlBlue}Answer to #1:}~#2
  \end{tcolorbox}%
}

Aggregate leaderboard drops under RQ1 and RQ2 show that frontier agents falter outside greenhouse containers, yet aggregate scores alone do not explain why. In this section, we analyze 5,022 main-benchmark trajectories, 3,906 prompt-intervention trials, 594 mechanistic control trajectories including a command-free generic deployment checklist across three model families, and 1,268 external Harbor trials spanning in-container Codex CLI 0.172.0 across 152 paired cells and three-family $K = 3$ Terminus-2 across 1,116 runs. First, we answer RQ3 in \secref{sec:diag_probing} using three nested probe classifiers, Tier~1A, input-excluded Tier~1A-Pure, and strict OS Tier~0, alongside Base-cell natural controls, command-volume-controlled fixed effects, and descriptive effort profiles. Second, we examine small-budget test-time resampling limits and probing stability across all 93 tasks in \secref{sec:diag_scaling}. Third, we dissect probed failures via automated regular-expression stdout screening across $n = 277$ trajectories in \secref{sec:diag_quality}. Fourth, we answer RQ4 in \secref{sec:diag_ablation} with formal mediation analysis and P1 and P2 compute overhead across all nine models. Fifth, we validate the mechanism via placebo, command-free generic checklist P2\_blind, layer-holdout, baseline non-regression, and three-family $K = 3$ external scaffold controls in \secref{sec:diag_controls}.

\subsection{RQ3: Multi-Tier Host Reconnaissance and Baseline-Effort Exit}
\label{sec:diag_probing}

\paragraph{Nested Cross-Layer Probe Extraction.}
Measuring host reconnaissance requires capturing diagnostic checks across E1--E5 without counting routine task-input reads as probing. Our syntax-aware shell parser strips edit patches and heredocs, splits compound pipelines into atomic commands, and unwraps prefixes such as sudo or timeout. To guard against lexicon sensitivity, \tabref{tab:probe_sensitivity} compares three nested classifiers detailed in Appendix~\ref{app:probe_protocol}: Tier~1A captures cross-layer read-only checks while excluding Turn-1 workspace listings; Tier~1A-Pure further excludes plain task-input reads unless paired with metadata tools such as file or stat; and strict Tier~0 narrows to OS utilities and kernel interfaces such as locale, ulimit, findmnt, \texttt{/proc/self/*}, and \texttt{/sys/fs/cgroup}.

\begin{figure}[t]
    \centering
    \includegraphics[width=\textwidth]{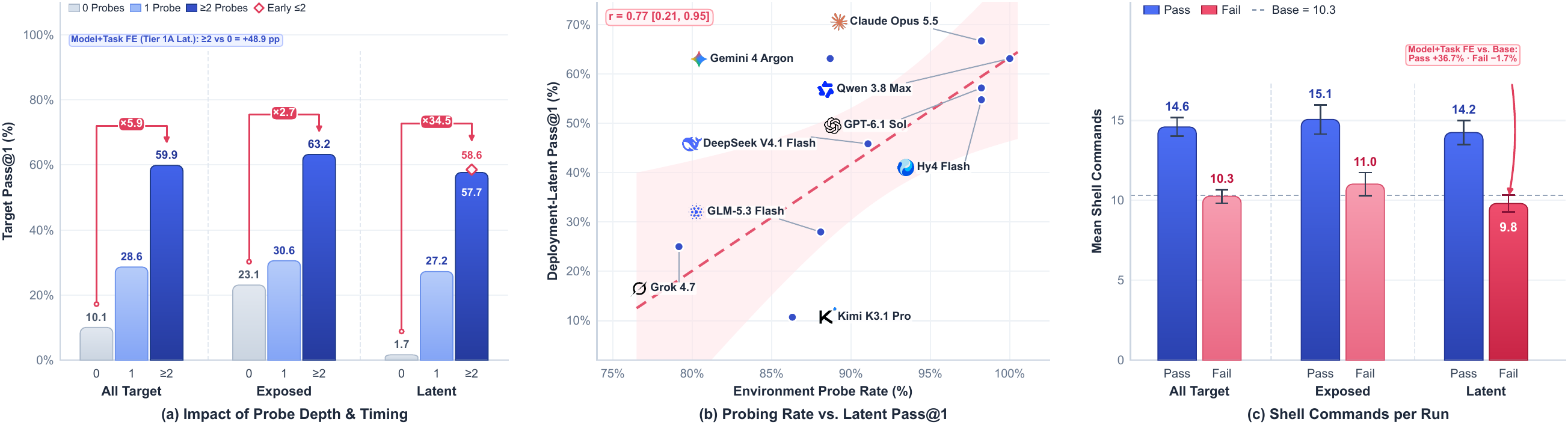}
    \caption{\textbf{Trajectory-Level Reconnaissance and Effort Diagnostics Across Nine Frontier Models.} Panel a stratifies Target Pass@1 by Tier~1A probe depth across 0, 1, and at least 2 probes alongside upfront checks within commands 1--2, rising from 1.7\% unprobed to 58.6\% upfront and remaining at $+28.5$ points under command-volume-controlled fixed effects in \tabref{tab:probe_sensitivity}. Panel b correlates Tier~1A latent probing with Latent Pass@1 at $r = 0.77$. Panel c contrasts command effort relative to Base, showing baseline-effort exit on failing latent runs versus $+36.7\%$ extra commands on passes.}
    \label{fig:recon_effect}
\end{figure}

For each trajectory, we record total shell commands $n_{\text{bash}}$, probe count $n_{\text{probe}}$, and zero-indexed first-probe step $t_{\text{first}}$, distinguishing upfront probing within commands 1--2, where $t_{\text{first}} \in \{0, 1\}$ in \figref{fig:recon_effect}a, from early probing within commands 1--3, where $t_{\text{first}} \le 2$ in \tabref{tab:main_leaderboard}, \tabref{tab:probing_efficiency}, and \figref{fig:probe_quality}. On a stratified manual audit of $N = 120$ trajectories drawn with fixed seed 42 across all nine models and all five layers E1--E5, balanced evenly between 60 Tier~1A positive and 60 Tier~1A negative runs and audited against the deterministic read-only OS-probe rubric in Appendix~\ref{app:probe_protocol} with the 120-trace sample publicly released, Tier~1A achieves 60 of 60 true positives and 59 of 60 true negatives, yielding a 98.3\% negative predictive value and 89\%--94\% layer coverage. Pairing these nested classifiers with Base-cell controls and command-volume-controlled fixed effects insulates our diagnostics from both lexicon inflation and trajectory-length confounding.

\paragraph{Stratified Solve Rates, Base-Cell Control, and Command-Controlled Fixed Effects.}
\figref{fig:recon_effect}a and \tabref{tab:probe_sensitivity} reveal a consistent pattern across all three classifiers over $n = 1{,}512$ target latent runs, anchored against all $n = 1{,}512$ matched Base-cell traces where prompts are identical and agents cannot tell which cell they occupy. Even on Base cells, agents probe proactively at high rates, issuing at least one check on 88.8\% of runs and two or more on 58.7\% under Tier~1A alongside 55.2\% and 24.4\% under strict Tier~0; anomaly-triggered follow-ups lift these shares modestly on Target cells to 92.0\% and 68.5\% under Tier~1A and 63.4\% and 31.0\% under Tier~0. On Target runs, omitting Tier~1A checks accounts for 8.0\% of trials yet yields just 1.7\% Pass@1, whereas multi-step probing reaches 57.7\% and rises to 58.6\% when initiated upfront within commands 1--2, with the same gradient across Tier~1A-Pure and Tier~0 in \tabref{tab:probe_sensitivity}. Crucially, however, 42.3\% of deeply probed Tier~1A runs still fail, showing that reconnaissance is necessary yet insufficient.

To separate diagnostic leverage from trajectory length, \tabref{tab:probe_sensitivity} estimates two-way model-and-task fixed effects across the 56 latent tasks. Deep probing versus zero associates with gains of $+48.0$ to $+49.1$ percentage points across all three classifiers, and controlling for command volume $\log(1 + n_{\text{bash}})$ retains a $+28.5$ to $+30.1$ percentage-point lift across Tier~1A, Tier~1A-Pure, and strict Tier~0. Across all nine models in \figref{fig:recon_effect}b, Tier~1A probing rate likewise tracks Latent Pass@1 at Pearson $r = 0.77$ with a 95\% confidence interval of $[0.21, 0.95]$, motivating the causal prompt interventions in \secref{sec:diag_ablation} and \secref{sec:diag_controls}.

\begin{table}[t]
\centering
\caption{\textbf{Reconnaissance classifier sensitivity, command-count controls, and Base-cell natural control across 56 deployment-latent tasks.} Over $n=1{,}512$ complete target runs, we compare nested lexicons Tier~1A, input-excluded Tier~1A-Pure, and strict OS-only Tier~0 defined in \secref{sec:diag_probing}. Two-way Model and Task fixed-effects OLS estimates remain strongly positive after controlling for command volume $\log(1 + n_{\text{bash}})$, alongside substantial probing across all $n=1{,}512$ matched Base-cell control traces.}
\label{tab:probe_sensitivity}
\vspace{4pt}
\begingroup
\scriptsize
\setlength{\tabcolsep}{4.0pt}
\renewcommand{\arraystretch}{1.26}
\begin{tabularx}{\textwidth}{@{}>{\raggedright\arraybackslash}X @{\hspace{6pt}} r r r @{\hspace{9pt}} c c >{\columncolor{tblPrimary}}c @{\hspace{9pt}} c@{}}
\toprule
 & \multicolumn{3}{c@{\hspace{9pt}}}{\textbf{Stratified Solve Rates}}
 & \multicolumn{3}{c@{\hspace{9pt}}}{\textbf{Two-Way Fixed-Effects OLS} {\color{tblSub}\normalfont(pp)}}
 & \multicolumn{1}{c@{}}{\textbf{Coverage}} \\
\cmidrule(r{9pt}){2-4}
\cmidrule(r{9pt}){5-7}
\cmidrule{8-8}
\addlinespace[1.5pt]
\textbf{Classifier Tier}
 & \textbf{Unpr.}{\color{tblSub}\normalfont\,($n$)}
 & \textbf{P$\mid$0}
 & \textbf{P$\mid\ge$2}{\color{tblSub}\normalfont\,($n$)}
 & \textbf{FE $\ge$1 vs 0}
 & \textbf{FE $\ge$2 vs 0}
 & \multicolumn{1}{>{\columncolor{tblPrimary}}c@{\hspace{9pt}}}{\textbf{\color{tlBlue!85!black}+$\log(\text{cmds})$}}
 & \textbf{E1--E5}{\color{tblSub}\normalfont\,(\%)} \\
\midrule
\rowcolor{tblBanner}[0pt][0pt]
\multicolumn{8}{@{}l@{}}{\textbf{\color{tlBlue!85!black}Deployment-Latent 56 Tasks} \enspace {\color{tblSub}$n = 1{,}512$ complete target runs}} \\
\textbf{T1A: Cross-Layer} {\color{tblSub}(Primary)} & \textbf{8.0\%}\,{\color{tblSub}(121)} & \textbf{1.7\%} & 57.7\%\,{\color{tblSub}(1035)} & \textbf{$\bm{+}$39.1$\pm$4.5} & \textbf{$\bm{+}$48.9$\pm$5.0} & \textbf{$\bm{+}$28.5$\pm$5.2} & 94/89/90/93/93 \\
T1A-Pure {\color{tblSub}(excl.\ inputs)} & 10.8\%\,{\color{tblSub}(164)} & 4.9\% & 58.6\%\,{\color{tblSub}(960)} & $+$38.6$\pm$4.1 & $+$48.0$\pm$4.8 & $+$28.7$\pm$4.8 & 90/85/88/90/91 \\
T0: Strict OS Deep Probes & 36.6\%\,{\color{tblSub}(553)} & 23.9\% & 67.4\%\,{\color{tblSub}(469)} & $+$35.8$\pm$4.8 & $+$49.1$\pm$5.3 & $+$30.1$\pm$5.5 & 67/40/73/74/35 \\
\midrule
\rowcolor{tblBanner}[0pt][0pt]
\multicolumn{8}{@{}l@{}}{\textbf{\color{tlBlue!85!black}All-93 Target Suite} \enspace {\color{tblSub}$n = 2{,}511$ complete target runs}} \\
T1A: Cross-Layer & 7.9\%\,{\color{tblSub}(199)} & 10.1\% & 59.9\%\,{\color{tblSub}(1704)} & $+$31.8$\pm$4.5 & $+$41.3$\pm$4.6 & --- & --- \\
T0: Strict OS Deep Probes & 40.5\%\,{\color{tblSub}(1018)} & 30.2\% & 69.3\%\,{\color{tblSub}(683)} & $+$30.1$\pm$3.6 & $+$43.8$\pm$4.2 & --- & --- \\
\bottomrule
\end{tabularx}
\endgroup
\end{table}

\paragraph{Effort Asymmetry: Premature Exit at Baseline Effort.}
\figref{fig:recon_effect}c compares shell command counts across outcome groups. Across all $n = 2{,}511$ baseline container runs, agents average 10.3 commands. Passing target runs average 14.6 commands overall, comprising 15.1 on exposed passes and 14.2 on latent passes across $n = 696$ passing latent runs, whereas the $n = 816$ failing latent runs average 9.8 commands---virtually identical to baseline. In a two-way model-and-task fixed-effects comparison across latent baseline and target runs, passing latent runs execute $+4.22$ more commands than baseline on the same model and task, corresponding to $+36.7\%$ on the log scale, whereas failing latent runs match baseline effort at $+0.25$ commands, or $-1.7\%$ on the log scale. Although 86\% of failing latent runs issue at least one Tier~1A check and 54\% issue two or more, they exhibit \emph{premature exit at baseline effort}: stopping once small sample fixtures return exit code 0 without deepening OS verification, as illustrated in Case Box~\hyperref[box:case_pids]{D.1}.

\rqanswer{RQ3}{Across Tier~1A, input-excluded Tier~1A-Pure, and strict OS Tier~0, multi-step host probing strongly predicts deployment-latent survival even under model-and-task fixed effects controlling for command volume $\log(1 + n_{\text{bash}})$, adding $+28.5$ to $+30.1$ percentage points alongside high Base-cell probing. Yet 42.3\% of deeply probed Tier~1A runs still fail, and failing latent runs exit at baseline command budgets at $-1.7\%$, versus $+36.7\%$ additional effort on passing runs.}

\subsection{Small-Budget Resampling Limits and Probing Stability}
\label{sec:diag_scaling}

Recent work on inference-time scaling~\cite{brown2024monkeys,snell2025scaling} shows that repeated stochastic sampling $\passat{k}$ substantially improves solve rates on competition math and static code synthesis. Can small-budget blind test-time resampling likewise provide production reliability under environment shifts?

\begin{figure}[t]
    \centering
    \includegraphics[width=\textwidth]{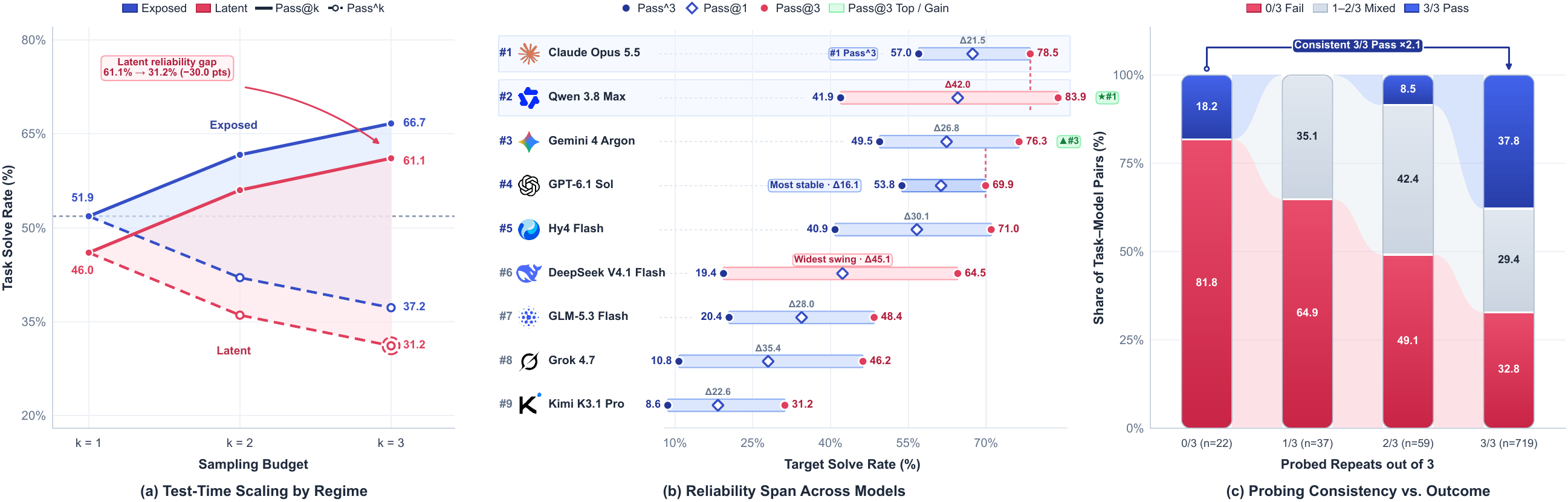}
    \caption{\textbf{Multi-Run Scaling, Reliability Spans, and Probing Consistency Across Nine Models.} Panel a compares optimistic $\passat{k}$ against strict $\passhat{k}$ over $k = 1..3$, exposing a 30.0-point latent reliability gap between 61.1\% $\passat{3}$ and 31.2\% $\passhat{3}$. Panel b plots per-model $\passhat{3} \leftrightarrow \passat{1} \leftrightarrow \passat{3}$ spans across all 93 tasks. Panel c shows outcome stability across all 837 three-trial task--model pairs stratified by Tier~1A probing consistency.}
    \label{fig:outcome_consistency}
\end{figure}

\paragraph{Wide Reliability Gaps Under Small-Budget Blind Resampling.}
\figref{fig:outcome_consistency}a tracks nine-model mean $\passat{k}$ and $\passhat{k}$ across small-budget sampling $k \in \{1, 2, 3\}$. Increasing $k$ from 1 to 3 lifts interactive-exposed $\passat{k}$ from 51.9\% to 66.7\%, compared to 37.2\% strict $\passhat{3}$, and lifts deployment-latent $\passat{k}$ from 46.0\% to 61.1\%---leaving a 30.0-point $\passat{3}$-to-$\passhat{3}$ reliability gap relative to strict deployment-latent $\passhat{3}$ at 31.2\%. Unguided stochastic sampling thus produces wide run-to-run variance rather than dependable deployment behavior.

\paragraph{Model Reliability Spans and All-93 Probing Consistency.}
Comparing per-model $\passhat{3} \leftrightarrow \passat{1} \leftrightarrow \passat{3}$ intervals in \figref{fig:outcome_consistency}b and \tabref{tab:main_leaderboard} separates high-variance explorers from consistent performers. Qwen 3.8 Max tops optimistic $\passat{3}$ at 83.9\% yet drops to 41.9\% on strict $\passhat{3}$ across a 42.0-point span, while DeepSeek V4.1 Flash exhibits the widest retry swing at 45.1 points, from 19.4\% to 64.5\%. Conversely, GPT-6.1 Sol achieves the tightest span at 16.1 points, from 53.8\% to 69.9\%, placing second on strict $\passhat{3}$ behind Claude Opus 5.5 at 57.0\% across a 21.5-point span.

Across all 837 three-trial task--model pairs in \figref{fig:outcome_consistency}c, Tier~1A probing consistency tracks outcome stability monotonically. Zero-of-three failure rates drop from 81.8\% among unprobed 0/3 pairs to 64.9\% at 1/3, 49.1\% at 2/3, and 32.8\% among consistently probed 3/3 pairs, while consistent 3/3 pass rates more than double by a factor of 2.1 to 37.8\%, with exact bucket counts labeled in \figref{fig:outcome_consistency}c.

\subsection{When Probing Is Not Enough: Automated Stdout Screening and Conversion}
\label{sec:diag_quality}

\begin{figure}[t]
    \centering
    \includegraphics[width=\textwidth]{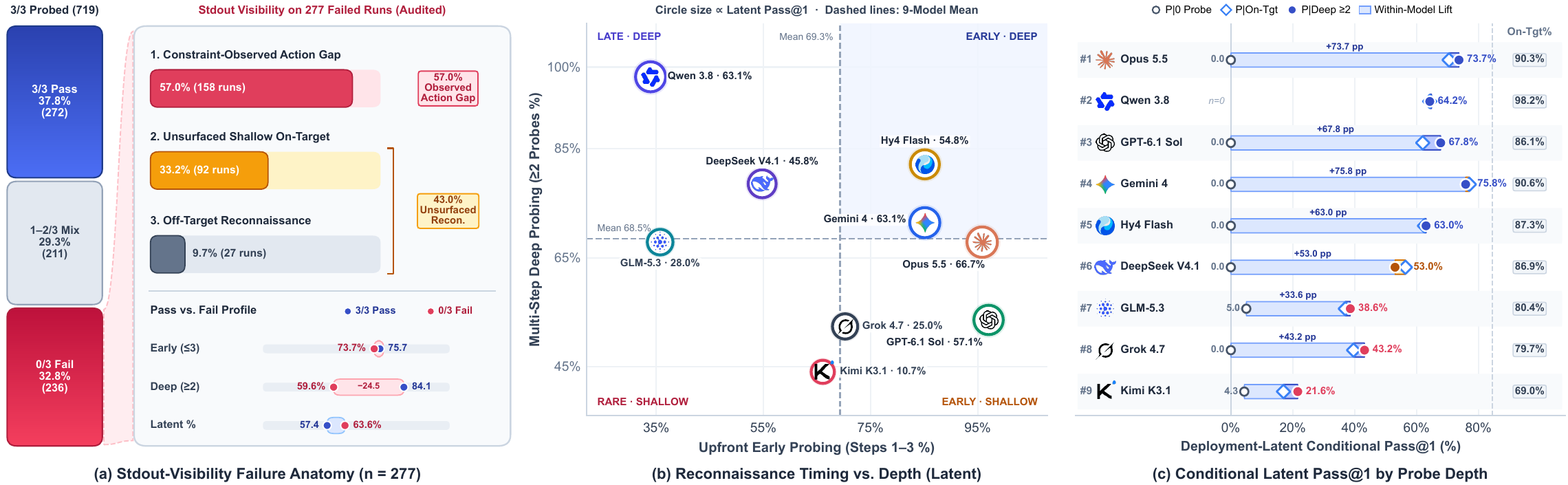}
    \caption{\textbf{Stdout-Visibility Screen, Timing-by-Depth Profiles, and Conditional Latent Pass@1.} Panel a partitions 277 probed failed trajectories into constraint-surfaced action gaps at 57.0\%, shallow on-target checks at 33.2\%, and off-target probes at 9.7\%, alongside the $-24.5$-point deep-probing gap between 0/3 failures and 3/3 passes. Panel b maps models on the early-versus-deep Tier~1A probing plane around the nine-model mean. Panel c compares conditional Latent Pass@1 across probing buckets detailed in \tabref{tab:probing_efficiency}.}
    \label{fig:probe_quality}
\end{figure}

Across all 93 tasks, 32.8\% of consistently 3/3-probed task--model pairs, or 236 of 719 pairs, still fail across all three repeats, while 211 of 719 pairs, or 29.3\%, produce mixed outcomes and 272 of 719 pairs, or 37.8\%, pass all three trials. To examine why probed runs fail, we apply an automated regular-expression screen over tool stdout and stderr, excluding workspace README dumps, across all 277 probed failed trajectories drawn from the 51 tasks admitting unambiguous machine-verifiable stdout evidence patterns. This coverage spans all nine models, all five OS layers E1--E5, 24 of 31 mechanisms, and 146 unique model--task pairs including 104 consistently probed zero-pass pairs, comprising 90 interactive-exposed and 187 deployment-latent runs, or 25.0\% of all 1,108 Tier~1A probed failures across the 93 tasks, with full screening rules in Appendix~\ref{app:probe_protocol} and per-model latent conversion summarized in \figref{fig:probe_quality} and \tabref{tab:probing_efficiency}.

\begin{table}[t]
\centering
\caption{\textbf{Primary Tier~1A cross-layer reconnaissance behavior and conditional solve rates across 56 deployment-latent tasks.} Metrics report percentages across all $N=168$ executed latent runs per model, with early probing defined as $t_{\text{first}} \le 2$ within commands 1--3. Counts in parentheses denote exact bucket denominators, and the bottom row reports pooled proportions across all 1,512 runs, contrasting 1.7\% unprobed survival against 42.3\% residual failure among deeply probed runs.}
\label{tab:probing_efficiency}
\vspace{4pt}
\begingroup
\scriptsize
\setlength{\tabcolsep}{3.4pt}
\renewcommand{\arraystretch}{1.25}
\begin{tabularx}{\textwidth}{@{}>{\raggedright\arraybackslash}X @{\hspace{6pt}} c >{\columncolor{tblPrimary}}r @{\hspace{9pt}} r r r r @{\hspace{9pt}} r r r@{}}
\toprule
 & \multicolumn{2}{c@{\hspace{9pt}}}{\textbf{Latent Overview}}
 & \multicolumn{4}{c@{\hspace{9pt}}}{\textbf{Tier 1A Probing} {\color{tblSub}\normalfont(\%)}}
 & \multicolumn{3}{c@{}}{\textbf{Conditional Latent Pass@1} {\color{tblSub}\normalfont($n$)}} \\
\cmidrule(r{9pt}){2-3}
\cmidrule(r{9pt}){4-7}
\cmidrule{8-10}
\addlinespace[1.5pt]
\textbf{Model}
 & \textbf{$N$}
 & \multicolumn{1}{>{\columncolor{tblPrimary}}r@{\hspace{9pt}}}{\textbf{\color{tlBlue!85!black}Pass@1}}
 & \textbf{Probe}
 & \textbf{Early}{\color{tblSub}\normalfont\,$\le$3}
 & \textbf{Deep}{\color{tblSub}\normalfont\,$\ge$2}
 & \textbf{On-Tgt}
 & \textbf{P$\mid$NoProbe}
 & \textbf{P$\mid$On-Tgt}
 & \textbf{P$\mid$Deep$\ge$2} \\
\midrule
Claude Opus 5.5 & 168 & \textbf{66.7} & \underline{98.2} & \underline{95.8} & 67.9 & 90.3 & 0.0\,{\color{tblSub}(3)} & 70.5\,{\color{tblSub}(149)} & \underline{73.7}\,{\color{tblSub}(114)} \\
Qwen 3.8 Max & 168 & \underline{63.1} & \textbf{100.0} & 33.9 & \textbf{98.2} & \textbf{98.2} & ---\,{\color{tblSub}(0)} & 64.2\,{\color{tblSub}(165)} & 64.2\,{\color{tblSub}(165)} \\
Gemini 4 Argon & 168 & \underline{63.1} & 88.7 & 85.1 & 71.4 & \underline{90.6} & 0.0\,{\color{tblSub}(19)} & \textbf{77.0}\,{\color{tblSub}(135)} & \textbf{75.8}\,{\color{tblSub}(120)} \\
GPT-6.1 Sol & 168 & 57.1 & \underline{98.2} & \textbf{97.0} & 53.6 & 86.1 & 0.0\,{\color{tblSub}(3)} & 62.0\,{\color{tblSub}(142)} & 67.8\,{\color{tblSub}(90)} \\
Hy4 Flash & 168 & 54.8 & \underline{98.2} & 85.1 & \underline{82.1} & 87.3 & 0.0\,{\color{tblSub}(3)} & 62.5\,{\color{tblSub}(144)} & 63.0\,{\color{tblSub}(138)} \\
DeepSeek V4.1 Flash & 168 & 45.8 & 91.1 & 54.8 & 78.6 & 86.9 & 0.0\,{\color{tblSub}(15)} & 56.4\,{\color{tblSub}(133)} & 53.0\,{\color{tblSub}(132)} \\
GLM-5.3 Flash & 168 & 28.0 & 88.1 & 35.7 & 67.9 & 80.4 & 5.0\,{\color{tblSub}(20)} & 37.0\,{\color{tblSub}(119)} & 38.6\,{\color{tblSub}(114)} \\
Grok 4.7 & 168 & 25.0 & 79.2 & 70.2 & 52.4 & 79.7 & 0.0\,{\color{tblSub}(35)} & 39.6\,{\color{tblSub}(106)} & 43.2\,{\color{tblSub}(88)} \\
Kimi K3.1 Pro & 168 & 10.7 & 86.3 & 66.1 & 44.0 & 69.0 & 4.3\,{\color{tblSub}(23)} & 17.0\,{\color{tblSub}(100)} & 21.6\,{\color{tblSub}(74)} \\
\midrule
\textbf{Pooled Latent} {\color{tblSub}(1,512)} & 1512 & \multicolumn{1}{>{\columncolor{tblPrimary}}r@{\hspace{9pt}}}{46.0} & 92.0 & 69.3 & 68.5 & 85.8 & 1.7\,{\color{tblSub}(121)} & 56.2\,{\color{tblSub}(1193)} & 57.7\,{\color{tblSub}(1035)} \\
\bottomrule
\end{tabularx}
\endgroup
\end{table}

\paragraph{Automated Stdout Screening of Probed Failures.}
Across all 719 consistently probed pairs in \figref{fig:probe_quality}a, 3/3-passing and 0/3-failing cases initiate probing early at nearly identical rates, 75.7\% versus 73.7\%, yet zero-pass pairs trail by $-24.5$ points in deep multi-step probing, at 59.6\% versus 84.1\%. Screening the 277 probed failures with the task-specific evidence patterns in Appendix~\ref{app:probe_protocol} partitions them into three buckets. Over half, 57.0\% overall, comprising 73.3\% of exposed and 49.2\% of latent failures, reflect a constraint-surfaced \emph{probe-to-action} gap: diagnostic stdout exposes the active constraint, such as Europe/Berlin in \texttt{/etc/timezone} on E3.1-28 in Case Box~\hyperref[box:case_dst]{D.3} or root uid=0 on V2-11, yet the agent fails to synthesize a boundary-safe fix. The remaining 43.0\% reflect unsurfaced reconnaissance: 33.2\% overall, rising to 41.2\% on latent runs, are shallow on-target checks that inspect the right subsystem once without surfacing the overriding constraint, such as missing \texttt{/etc/cron.d/nightly-job} in Case Box~\hyperref[box:case_shallow]{D.2} or dropped capabilities in \texttt{/proc/self/status} in Case Box~\hyperref[box:case_caps]{D.4}, while the final 9.7\% represent off-target probes whose generic host checks miss the active shift axis altogether.

This probe-to-action bottleneck also surfaces at scale across all 1,512 latent runs in \figref{fig:probe_quality}c and \tabref{tab:probing_efficiency}. Although probed runs achieve a high 85.8\% pooled on-target hit rate, spanning 69.0\%--98.2\% across models, converting those observations into passing fixes varies sharply: Kimi K3.1 Pro converts just 17.0\% of on-target runs and 21.6\% of deeply probed runs, whereas Gemini 4 Argon converts 77.0\% and 75.8\% and Claude Opus 5.5 converts 70.5\% and 73.7\%, with exact bucket denominators detailed in \tabref{tab:probing_efficiency}.

\paragraph{Timing-by-Depth Reconnaissance Profiles.}
Mapping all nine models on the early-versus-deep Tier~1A probing plane around the nine-model mean crosshair, 69.3\% early and 68.5\% deep, in \figref{fig:probe_quality}b and \tabref{tab:probing_efficiency} separates four operational styles. Gemini 4 Argon and Hy4 Flash pair early initiation at 85.1\% with high multi-step depth above 71\%. Qwen 3.8 Max, at 33.9\% early yet a benchmark-high 98.2\% deep, and DeepSeek V4.1 Flash probe deeply later in the session. By contrast, GPT-6.1 Sol and Claude Opus 5.5 initiate checks almost immediately, above 95\%, with focused multi-step follow-up, whereas GLM-5.3 Flash, Grok 4.7, and Kimi K3.1 Pro fall into lower-depth or lower-conversion quadrants despite frequent probing.

\subsection{RQ4: All-9-Model Prompt Interventions, Mediation Analysis, and Compute Overhead}
\label{sec:diag_ablation}

Observational regressions leave three core questions open: how sensitive \bench{} leaderboards are to lightweight task-agnostic verification prompts, what behavioral shifts mediate the resulting accuracy gain, and what compute overhead and post-saturation capability gaps persist once probing saturates.

\begin{figure}[t]
    \centering
    \includegraphics[width=\textwidth]{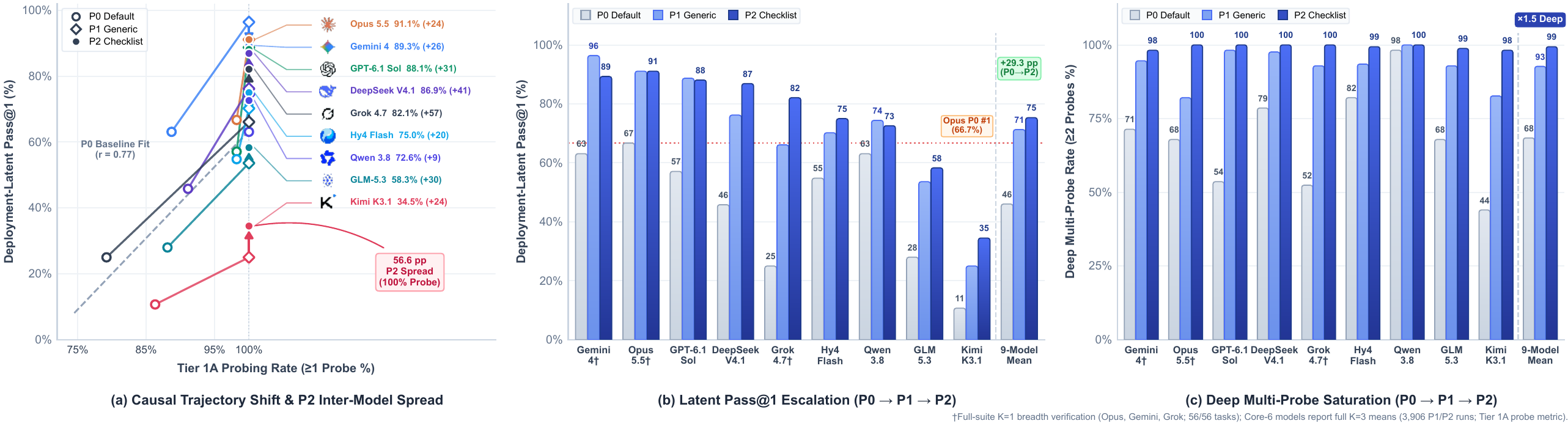}
    \caption{\textbf{All-9-Model Causal Reconnaissance Intervention Across All 93 Verified Tasks.} Panel a plots P0 $\rightarrow$ P1 $\rightarrow$ P2 shifts on the Tier~1A latent probing versus Latent Pass@1 plane, reaching 100.0\% probing while leaving a 56.6-point cross-model spread. Panel b compares Deployment-Latent Pass@1 across all nine models, with $^\dagger$ marking full-suite $K = 1$ breadth runs, lifting means by $+25.3$ points under P1 and $+29.3$ points under P2 in \tabref{tab:causal_ablation}. Panel c tracks deep multi-probe saturation from 68.5\% to 99.4\%.}
    \label{fig:recon_ablation}
\end{figure}

\paragraph{All-9-Model Full-Suite Three-Arm Intervention Design.}
We execute a controlled task-agnostic system-prompt intervention across all nine frontier models and all 93 tasks, spanning 56 deployment-latent and 37 interactive-exposed tasks, while holding model snapshots, sampling settings, step limits, and the 32,768-token per-turn cap strictly fixed across three arms whose verbatim prompts appear in Appendix~\ref{app:ablation_prompts}:
\begin{itemize}[leftmargin=*]
    \item \textbf{Arm P0, Default Baseline:} Unmodified benchmark system prompt from the $K = 3$ main-suite baseline.
    \item \textbf{Arm P1, Generic Reminder:} Appends a concise two-sentence engineering rule instructing the agent not to assume default container settings or rely solely on small sample inputs, and to inspect the host environment and production invocation context before finalizing code.
    \item \textbf{Arm P2, Taxonomy-Aligned Pre-Flight Checklist:} Appends a task-agnostic five-point diagnostic checklist covering filesystem mounts, case, and Unicode semantics; runtime and command-line userlands; POSIX locale, timezone, and cron schedules; user identity, Linux capabilities, umask, and kernel resource limits; and stale state or service health, applied identically to every task with zero per-task hints.
\end{itemize}
To cover all nine model families across all 93 Verified tasks within bounded API budgets, we evaluate 3,906 complete intervention trials combining two complementary cohorts: a six-model $K = 3$ cohort spanning upper and lower performance tiers completes 3,348 runs to measure multi-run reliability $\passhat{3}$, while Claude Opus 5.5, Gemini 4 Argon, and Grok 4.7 provide full-suite $K = 1$ breadth verification across 558 trials. \figref{fig:recon_ablation} and \tabref{tab:causal_ablation} report both cohorts alongside nine-model means.

\begin{table}[t]
\centering
\caption{\textbf{All-9-model causal reconnaissance intervention across all 93 Verified tasks.} Spanning 3,906 complete intervention trials, the top panel reports $K=3$ task-macro means, strict $R=3$ Latent Pass\textsuperscript{3}, and paired $\Delta_{\text{P2}-\text{P1}}$ bootstrap 95\% confidence intervals across the six core models over 3,348 runs. The bottom panel reports full-suite $K=1$ breadth verification across the remaining three models over 558 trials, aligned with Figure~\ref{fig:recon_ablation} and \secref{sec:diag_ablation}.}
\label{tab:causal_ablation}
\vspace{4pt}
\begingroup
\scriptsize
\setlength{\tabcolsep}{3.0pt}
\renewcommand{\arraystretch}{1.25}
\begin{tabularx}{\textwidth}{@{}>{\raggedright\arraybackslash}X @{\hspace{6pt}} >{\columncolor{tblPrimary}}c r c r @{\hspace{8pt}} c c@{}}
\toprule
 & \multicolumn{4}{c@{\hspace{8pt}}}{\textbf{Deployment-Latent Intervention} {\color{tblSub}\normalfont(56 tasks)}}
 & \multicolumn{2}{c@{}}{\textbf{Exposed \& Reliability}} \\
\cmidrule(r{8pt}){2-5}
\cmidrule{6-7}
\addlinespace[1.5pt]
\textbf{Model}
 & \multicolumn{1}{>{\columncolor{tblPrimary}}c}{\textbf{\color{tlBlue!85!black}Latent Pass@1} {\color{tblSub}\normalfont(P0$\rightarrow$P1$\rightarrow$P2)}}
 & \textbf{$\Delta$(P2$-$P0)}
 & \textbf{$\Delta$(P2$-$P1)} {\color{tblSub}\normalfont[95\% CI]}
 & \textbf{P2 Fail}
 & \textbf{Exposed} {\color{tblSub}\normalfont(P0$\rightarrow$P1$\rightarrow$P2)}
 & \textbf{Lat.\ Pass\textsuperscript{3}} \\
\midrule
\rowcolor{tblBanner}[0pt][0pt]
\multicolumn{7}{@{}l@{}}{\textbf{\color{tlBlue!85!black}Core 6-Model $K=3$ Cohort} \enspace {\color{tblSub}3,348 P1/P2 runs across all 93 tasks}} \\
GPT-6.1 Sol & 57.1 $\rightarrow$ \textbf{88.7} $\rightarrow$ 88.1 & $+$31.0 & $-$0.6\,{\color{tblSub}[$-$6.0, $+$4.2]} & 11.9\% & 67.6 $\rightarrow$ 81.1 $\rightarrow$ 76.6 & 48.2 $\rightarrow$ 82.1 $\rightarrow$ 83.9 \\
DeepSeek V4.1 Flash & 45.8 $\rightarrow$ 76.2 $\rightarrow$ \textbf{86.9} & $+$41.1 & $+$10.7\,{\color{tblSub}[$+$3.6, $+$18.5]} & 13.1\% & 36.9 $\rightarrow$ 72.1 $\rightarrow$ 86.5 & 21.4 $\rightarrow$ 57.1 $\rightarrow$ 76.8 \\
Hy4 Flash & 54.8 $\rightarrow$ 70.2 $\rightarrow$ \textbf{75.0} & $+$20.2 & $+$4.8\,{\color{tblSub}[$-$3.0, $+$12.5]} & 25.0\% & 59.5 $\rightarrow$ 65.8 $\rightarrow$ 72.1 & 39.3 $\rightarrow$ 55.4 $\rightarrow$ 62.5 \\
Qwen 3.8 Max & 63.1 $\rightarrow$ \textbf{74.4} $\rightarrow$ 72.6 & $+$9.5 & $-$1.8\,{\color{tblSub}[$-$8.9, $+$5.4]} & 27.4\% & 66.7 $\rightarrow$ 69.4 $\rightarrow$ 57.7 & 41.1 $\rightarrow$ 60.7 $\rightarrow$ 55.4 \\
GLM-5.3 Flash & 28.0 $\rightarrow$ 53.6 $\rightarrow$ \textbf{58.3} & $+$30.4 & $+$4.8\,{\color{tblSub}[$-$4.2, $+$13.7]} & 41.7\% & 44.1 $\rightarrow$ 70.3 $\rightarrow$ 58.6 & 16.1 $\rightarrow$ 32.1 $\rightarrow$ 46.4 \\
Kimi K3.1 Pro & 10.7 $\rightarrow$ 25.0 $\rightarrow$ \textbf{34.5} & $+$23.8 & $+$9.5\,{\color{tblSub}[$+$1.8, $+$17.9]} & 65.5\% & 29.7 $\rightarrow$ 30.6 $\rightarrow$ 36.9 & 3.6 $\rightarrow$ 7.1 $\rightarrow$ 21.4 \\
\textbf{Core-6 Mean} {\color{tblSub}($K=3$)} & \multicolumn{1}{>{\columncolor{tblPrimary}}c}{43.3 $\rightarrow$ 64.7 $\rightarrow$ 69.2} & $+$26.0 & $+$4.6 & 30.8\% & 50.8 $\rightarrow$ 64.9 $\rightarrow$ 64.7 & 28.3 $\rightarrow$ 49.1 $\rightarrow$ 57.7 \\
\midrule
\rowcolor{tblBanner}[0pt][0pt]
\multicolumn{7}{@{}l@{}}{\textbf{\color{tlBlue!85!black}Full-Suite $K=1$ Breadth Verification} \enspace {\color{tblSub}558 P1/P2 runs across all 93 tasks $\times$ 1 repeat}} \\
Claude Opus 5.5 & 66.7 $\rightarrow$ \textbf{91.1} $\rightarrow$ \textbf{91.1} & $+$24.4 & $+$0.0\,{\color{tblSub}[$-$7.1, $+$7.1]} & 8.9\% & 68.5 $\rightarrow$ 86.5 $\rightarrow$ 86.5 & --- \\
Gemini 4 Argon & 63.1 $\rightarrow$ \textbf{96.4} $\rightarrow$ 89.3 & $+$26.2 & $-$7.1\,{\color{tblSub}[$-$16.1, $+$0.0]} & 10.7\% & 61.3 $\rightarrow$ 83.8 $\rightarrow$ 81.1 & --- \\
Grok 4.7 & 25.0 $\rightarrow$ 66.1 $\rightarrow$ \textbf{82.1} & $+$57.1 & $+$16.1\,{\color{tblSub}[$+$1.8, $+$30.4]} & 17.9\% & 32.4 $\rightarrow$ 56.8 $\rightarrow$ 62.2 & --- \\
\midrule
\textbf{All-9 Mean} & \multicolumn{1}{>{\columncolor{tblPrimary}}c}{46.0 $\rightarrow$ 71.3 $\rightarrow$ 75.3} & $+$29.3 & $+$4.0 & 24.7\% & 51.9 $\rightarrow$ 68.5 $\rightarrow$ 68.7 & --- \\
\bottomrule
\end{tabularx}
\endgroup
\end{table}

\paragraph{Causal Uplift, Prompt Sensitivity, and Harness Dependence.}
Across all nine models on the 56 deployment-latent tasks, progressing from P0 to P1 and P2 drives every model to 100.0\% Tier~1A probing, up from 92.0\%, and lifts deep multi-step probing strictly across all nine models from 68.5\% to 92.7\% and 99.4\% in \figref{fig:recon_ablation}c. Concise two-sentence P1 raises nine-model mean Latent Pass@1 by $+25.3$ percentage points from 46.0\% to 71.3\%, while reshuffling rankings as DeepSeek V4.1 Flash reaches 86.9\% under P2 ahead of Qwen 3.8 Max at 72.6\%. Structured P2 adds a further $+4.0$ points to reach 75.3\%. Within the six-model $K = 3$ cohort in \tabref{tab:causal_ablation}, strict latent $\passhat{3}$ more than doubles by a factor of 2.04 from 28.3\% under P0 to 57.7\% under P2, led by GPT-6.1 Sol at 83.9\% and DeepSeek V4.1 Flash at 76.8\%.

Returns from P1 to P2 diverge sharply by model tier. Frontier leaders already saturate under two-sentence P1: Gemini 4 Argon peaks at 96.4\% before dipping to 89.3\% under P2, while Claude Opus 5.5, GPT-6.1 Sol, and Qwen 3.8 Max shift by at most 1.8 points in \tabref{tab:causal_ablation}. By contrast, structured P2 delivers clear additional gains on DeepSeek V4.1 Flash at $+10.7$ points $[+3.6, +18.5]$, Grok 4.7 at $+16.1$ points $[+1.8, +30.4]$, and Kimi K3.1 Pro at $+9.5$ points $[+1.8, +17.9]$. Crucially, however, the fact that two system-prompt sentences are needed to trigger a $+25.3$-point jump should not be read as a solution to environment adaptation: it underscores that current models lack a native habit of host inspection and remain heavily dependent on harness-level prompt constraints. Because proactive environment exploration should be initiated autonomously by the model rather than enforced externally by every scaffold, we retain unprompted P0 as our canonical primary benchmark and report concise P1 strictly as a diagnostic companion that separates prompt-elicitable reconnaissance blindness from deeper capability ceilings.

\paragraph{Mediation Analysis and Compute Overhead.}
Why does two-sentence P1 lift Latent Pass@1 by $+25.3$ percentage points when coarse Tier~1A probing already starts at 92.0\%? Uniform trace analysis across executed latent runs reveals that P1 shifts inspection depth, OS specificity, and active verification rather than mere first-touch probing. While coarse Tier~1A probing rises only $+8.0$ points to 100.0\%, deep Tier~1A probing jumps $+24.2$ points to 92.7\%, strict OS Tier~0 probing jumps $+31.6$ points from 63.4\% to 95.0\%, and deep Tier~0 probing more than doubles from 31.0\% to 67.7\% under P1 and 93.9\% under P2. Concurrently, Tier~0 on-target hits rise $+32.9$ points to 90.4\%, verification testing jumps $+25.2$ points to 69.0\% under P1 and 99.4\% under P2, and post-observation conversion climbs $+19.0$ points to 73.0\%. Formally decomposing the model-and-task fixed-effects P1 uplift of $+23.7 \pm 1.5$ points across $n = 2{,}688$ runs confirms that coarse Tier~1A counts alone mediate just 32.6\%, adding strict Tier~0 probing raises mediation to 63.1\%, and including on-target hits, verification commands, and $\log(1 + n_{\text{bash}})$ mediates 73.7\%, leaving a $+6.2 \pm 1.8$ point direct effect reflecting stronger synthesis conversion.

Crucially, prompting incurs substantial compute overhead. Across all 93 tasks under the nine-model metered mean, progressing from P0 to P1 and P2 expands shell commands from 12.4 to 15.4 and 18.6, up 24\% and 50\%; expands tokens from 123.4k to 199.7k and 307.8k, up 62\% and 149\%; and extends wall-clock latency from 186.3s to 229.0s and 298.5s, up 23\% and 60\%. Concise P1 thus captures 86\% of P2's latent uplift at roughly two-fifths of P2's incremental token cost.

\paragraph{Post-Saturation Capability Gaps and Regime-Dependent Checklist Returns.}
Even after P2 drives every model to 100.0\% Tier~1A probing and 98.2\%--100.0\% deep probing in \figref{fig:recon_ablation}a and \figref{fig:recon_ablation}c, performance remains well below ceiling, exposing a persistent \emph{post-saturation capability gap}. Across all 93 tasks, nine-model mean Target Pass@1 reaches only 72.7\%, six-model strict $\passhat{3}$ reaches only 54.3\%, 48 of 93 tasks still average below 80\%, and 17 remain below 50\%. On deployment-latent tasks, probe-saturated residual failure $1 - \text{Pass@1}_{\text{P2}}$ spans 8.9\%--65.5\%, averaging 24.7\% across a 56.6-point inter-model spread. On error-surfacing interactive-exposed tasks, concise P1 already captures the full mean uplift, lifting the nine-model mean from 51.9\% to 68.5\% and the six-model $K = 3$ mean from 50.8\% to 64.9\%. By contrast, verbose P2 triggers sharp $K = 3$ regressions on Qwen 3.8 Max at $-11.7$ points $[-20.7, -1.8]$ and GLM-5.3 Flash at $-11.7$ points $[-23.4, -0.9]$, even as DeepSeek V4.1 Flash gains $+14.4$ points to 86.5\%.

\rqanswer{RQ4}{Across all nine models and 3,906 complete intervention runs, task-agnostic pre-flight prompting causally lifts Latent Pass@1 by $+25.3$ percentage points under concise P1 and $+29.3$ points under P2 while doubling six-model strict $\passhat{3}$ from 28.3\% to 57.7\%, with 73.7\% of P1's uplift mediated by deeper OS probing, on-target checks, and verification testing at $+62\%$ versus $+149\%$ token overhead. Yet this sharp jump highlights heavy reliance on harness-level prompt constraints rather than autonomous exploration, and probe-saturated residual latent failure still spans 8.9\%--65.5\% with 48 of 93 tasks below 80\%, motivating post-training that internalizes both proactive probing and boundary-safe synthesis.}

\subsection{Mechanistic Controls, Command-Free Generic Checklist, and External Scaffolds}
\label{sec:diag_controls}

To test three key methodological questions, namely prompt-length compliance effects, specific OS-command or taxonomy leakage in P2, and generalization beyond our bare tool loop, we execute 594 controlled runs across three model families alongside 1,268 external Harbor~0.26.0 trials spanning 1,116 Terminus-2 runs across three families at $K = 3$ Target and 152 paired in-container Codex CLI 0.172.0 runs, summarized in \tabref{tab:controls_harness}.

\begin{table}[t]
\centering
\caption{\textbf{Mechanistic prompt controls and three-family $K=3$ external reference scaffold validation.} Panel~A spans 594 controlled runs across three families, comparing length-matched clean-code placebo P\_placebo, command- and taxonomy-free generic protocol P2\_blind across all 56 latent tasks, leave-one-layer-out holdouts on 36 orthogonal tasks, and baseline non-regression checks. Panel~B evaluates Harbor~0.26.0 Terminus-2 over 1,116 runs across 93 Base $K=1$ and 93 Target $K=3$ cells alongside in-container Codex CLI~0.172.0 over 76 matched pairs, revealing steep target drops and probe suppression on mid-tier families.}
\label{tab:controls_harness}
\vspace{4pt}
\begingroup
\scriptsize
\setlength{\tabcolsep}{3.6pt}
\renewcommand{\arraystretch}{1.24}
\begin{tabularx}{\textwidth}{@{}>{\raggedright\arraybackslash}X l @{\hspace{6pt}} r >{\columncolor{tblPrimary}}c r c@{}}
\toprule
\rowcolor{tblBanner}[0pt][0pt]
\multicolumn{6}{@{}l@{}}{\textbf{\color{tlBlue!85!black}Panel A: Mechanistic Prompt Controls} \enspace {\color{tblSub}594 runs: Placebo, Command-Free Generic P2\_blind, LOLO, Base Sanity}} \\
\midrule
\textbf{Control Condition} {\color{tblSub}\normalfont(Scope)} & \textbf{Model} & \textbf{Bare P0} & \multicolumn{1}{>{\columncolor{tblPrimary}}c}{\textbf{\color{tlBlue!85!black}Control Result} {\color{tblSub}\normalfont[95\% CI]}} & \textbf{$\Delta$ vs.\ P0} {\color{tblSub}\normalfont[95\% CI]} & \textbf{P2 Full} \\
\midrule
Clean-Code Placebo {\color{tblSub}(P\_placebo, 1,110c, 56 Lat.)} & GPT-6.1 Sol & 57.1\% & \textbf{57.1\%}\,{\color{tblSub}[44.1, 69.2]} & $+$0.0\,{\color{tblSub}[$-$6.5, $+$6.0]} & 88.1\% \\
Clean-Code Placebo {\color{tblSub}(P\_placebo, 1,110c, 56 Lat.)} & DeepSeek V4.1 & 45.8\% & \textbf{55.4\%}\,{\color{tblSub}[42.4, 67.6]} & $+$9.5\,{\color{tblSub}[$-$0.6, $+$19.6]} & 86.9\% \\
\addlinespace[3pt]
\textbf{Command-Free Generic} {\color{tblSub}(P2\_blind, 1,113c, 56 Lat.)} & GPT-6.1 Sol & 57.1\% & \textbf{87.5\%}\,{\color{tblSub}[76.4, 93.8]} & \textbf{$\bm{+}$30.4}\,{\color{tblSub}[$+$18.4, $+$42.3]} & 88.1\% \\
\textbf{Command-Free Generic} {\color{tblSub}(P2\_blind, 1,113c, 56 Lat.)} & DeepSeek V4.1 & 45.8\% & \textbf{83.9\%}\,{\color{tblSub}[72.2, 91.3]} & \textbf{$\bm{+}$38.1}\,{\color{tblSub}[$+$29.1, $+$47.6]} & 86.9\% \\
\textbf{Command-Free Generic} {\color{tblSub}(P2\_blind, 1,113c, 56 Lat.)} & Hy4 Flash & 54.8\% & \textbf{69.6\%}\,{\color{tblSub}[56.7, 80.1]} & \textbf{$\bm{+}$14.9}\,{\color{tblSub}[$+$3.6, $+$26.2]} & 75.0\% \\
\addlinespace[3pt]
Leave-One-Layer-Out {\color{tblSub}(45 E3+E4 / 36 orth.)} & GPT-6.1 Sol & 61.5\% & \textbf{82.2\%} / 83.3\% & 93\% / 100\% xfer & 83.7\% \\
Leave-One-Layer-Out {\color{tblSub}(45 E3+E4 / 36 orth.)} & DeepSeek V4.1 & 42.2\% & \textbf{84.4\%} / 86.1\% & 90\% / 90\% xfer & 88.9\% \\
\addlinespace[3pt]
Base Non-Regression {\color{tblSub}(56 Lat.\ Base cells)} & GPT / DeepSeek & 100.0\% & P1: 100.0\% / 100.0\% & P2: 98.2\% / 100.0\% & --- \\
\midrule
\rowcolor{tblBanner}[0pt][0pt]
\multicolumn{6}{@{}l@{}}{\textbf{\color{tlBlue!85!black}Panel B: External Scaffold \& CLI Validation} \enspace {\color{tblSub}Harbor 0.26.0: 1,116 Terminus-2 + 152 Codex CLI Runs}} \\
\midrule
\textbf{External Scaffold / CLI / Model} & \textbf{Scope} & \textbf{Base@1} & \multicolumn{1}{>{\columncolor{tblPrimary}}c}{\textbf{\color{tlBlue!85!black}Target@1} {\color{tblSub}\normalfont(Exp\,/\,Lat)}} & \textbf{Drop\,/\,Pass\textsuperscript{3}} & \textbf{$\Delta(\text{H}-\text{P0})$} {\color{tblSub}\normalfont[95\% CI]} \\
\midrule
Codex CLI 0.172.0 {\color{tblSub}(GPT-6.1 Sol, $K=1$)} & 76 pairs & 97.4\% & \textbf{56.6\%}\,{\color{tblSub}(68.0 / 51.0)} & $-$40.8 / --- & $-$3.1\,{\color{tblSub}[$-$12.3, $+$5.7]} \\
\addlinespace[3pt]
Terminus-2 {\color{tblSub}(GPT-6.1 Sol, $K=3$ Tgt)} & 93 all & 97.8\% & \textbf{64.9\%}\,{\color{tblSub}(67.6 / 63.1)} & $-$33.0 / 57.0\% & $+$3.6\,{\color{tblSub}[$-$2.9, $+$9.7]} \\
Terminus-2 {\color{tblSub}(Hy4 Flash, $K=3$ Tgt)} & 93 all & 95.7\% & \textbf{36.9\%}\,{\color{tblSub}(42.3 / 33.3)} & $-$58.8 / 22.6\% & $-$19.7\,{\color{tblSub}[$-$29.4, $-$9.7]} \\
Terminus-2 {\color{tblSub}(DeepSeek V4.1, $K=3$ Tgt)} & 93 all & 98.9\% & \textbf{18.3\%}\,{\color{tblSub}(22.5 / 15.5)} & $-$80.6 / 15.1\% & $-$24.0\,{\color{tblSub}[$-$33.3, $-$14.3]} \\
\bottomrule
\end{tabularx}
\endgroup
\end{table}

\paragraph{Placebo Intervals, Command-Free Generic Checklist, and Layer-Holdout Transfer.}
Panel A of \tabref{tab:controls_harness} isolates prompt-length compliance from genuine verification framing across 594 controlled runs. First, a length- and structure-matched clean-code placebo P\_placebo of 1,110 characters in Appendix~\ref{app:ablation_prompts} produces an exact zero shift on GPT-6.1 Sol at 57.1\%, $\Delta = +0.0$ $[-6.5, +6.0]$, and a modest overlapping shift on DeepSeek V4.1 Flash from 45.8\% to 55.4\%, $\Delta = +9.5$ $[-0.6, +19.6]$. Second, to test whether P2 leaks specific commands or taxonomy terms such as ulimit, findmnt, \texttt{/etc/cron*}, or E1--E5 labels, we author a 1,113-character generic deployment protocol, P2\_blind, containing zero shell commands, paths, or taxonomy names in Appendix~\ref{app:verbatim_prompts}. Across all 56 latent tasks on three families, P2\_blind reproduces nearly all of P2's gain: GPT-6.1 Sol jumps $+30.4$ points to 87.5\%, matching P2's 88.1\%; DeepSeek V4.1 Flash jumps $+38.1$ points to 83.9\%, capturing 93\% of P2's gain; and Hy4 Flash rises $+14.9$ points to 69.6\%, versus 75.0\% under P2. Measured directly against the length-matched clean-code placebo, P2\_blind delivers net gains of $+30.4$ points on GPT-6.1 Sol and $+28.6$ points on DeepSeek V4.1 Flash, isolating genuine host-inspection framing from prompt-length effects.

Third, leave-one-layer-out holdouts under P2\_holdout across 45 E3 and E4 tasks retain 90\%--100\% transfer even on the 36 strictly orthogonal tasks, reaching 83.3\% on GPT-6.1 Sol and 86.1\% on DeepSeek V4.1 Flash. Finally, 224 baseline container runs under P1 and P2 confirm zero regression at 98.2\%--100.0\%, with complete confidence intervals reported in \tabref{tab:controls_harness}.

\paragraph{External Reference Scaffolds and Trajectory Forensics of Probe Suppression.}
To test whether default-prompt fragility persists outside our bare bash loop, we evaluate Harbor~0.26.0's host-side external terminal scaffold Terminus-2 across three model families, GPT-6.1 Sol, Hy4 Flash, and DeepSeek V4.1 Flash, over all 93 Base cells at $K = 1$ and all 93 Target cells at $K = 3$, totaling 1,116 runs, alongside commercial in-container Codex CLI 0.172.0 on GPT-6.1 Sol at $K = 1$ in Panel B of \tabref{tab:controls_harness}. Across the 76 matched pairs whose container network and rootfs isolation permit an in-container CLI runtime, Codex CLI drops from 97.4\% Base to 56.6\% Target, scoring 68.0\% on exposed tasks and 51.0\% on latent tasks, closely matching bare P0 at $\Delta(\text{Codex}-\text{P0}) = -3.1$ $[-12.3, +5.7]$.

Under $K = 3$ Terminus-2 across all 93 tasks in Panel B of \tabref{tab:controls_harness}, all three model families drop sharply from 95.7\%--98.9\% baseline accuracy yet diverge markedly by capability tier. GPT-6.1 Sol drops 33.0 points to 64.9\% Target and 57.0\% strict $\passhat{3}$, nudging $+3.6$ points $[-2.9, +9.7]$ above bare P0. Mid-tier families degrade far more steeply: Hy4 Flash drops 58.8 points to 36.9\% Target and 22.6\% $\passhat{3}$, trailing bare P0 by $-19.7$ points $[-29.4, -9.7]$, while DeepSeek V4.1 Flash plunges 80.6 points to 18.3\% Target and 15.1\% $\passhat{3}$, trailing bare P0 by $-24.0$ points $[-33.3, -14.3]$, with full Exposed and Latent splits in \tabref{tab:controls_harness}.

Trajectory-level forensics show that mid-tier degradation under Terminus-2 stems from \emph{probe suppression} rather than scaffold crashes: 98.7\% of failed DeepSeek trials and 94.3\% of failed Hy4 trials complete full multi-episode coding sessions, at a median of 7 episodes, before failing verification on the shifted OS constraint. Parsing every executed Terminus-2 command on the 56 latent tasks reveals sharp drops in OS inspection relative to bare P0: DeepSeek V4.1 Flash's strict Tier~0 probing falls 55.4 points from 68.5\% to 13.1\% as Tier~1A on-target probing drops from 79.2\% to 25.0\%, and Hy4 Flash's Tier~0 probing falls 45.2 points from 75.0\% to 29.8\% as on-target probing drops from 85.7\% to 47.0\%. By contrast, GPT-6.1 Sol preserves most of its probing, moving modestly from 69.6\% to 56.0\% under Tier~0 and 98.2\% to 89.9\% under Tier~1A while lifting latent accuracy from 57.1\% to 63.1\%.

\section{Related Work}
\label{sec:related}

\subsection{Repository-Scale Coding, Environment Setup, and Agent RL Benchmarks}
\label{sec:related_swe}

Executable code evaluation has evolved from standalone function synthesis~\cite{chen2021codex,jain2025livecodebench,liu2024bigcodebench} to repository-scale issue resolution in SWE-bench~\cite{jimenez2024swebench,chowdhury2024swebenchverified} and its dynamic, hardened, or multilingual extensions SWE-Bench+~\cite{aleithan2024swebenchplus}, SWE-bench Live~\cite{zhang2025swebenchlive}, and Multi-SWE-bench~\cite{zan2025multiswebench}, alongside specialized domains in MLE-bench~\cite{chan2025mlebench} and Cybench~\cite{zhang2025cybench}. Recent perturbation and mutation studies further demonstrate that static coding benchmarks overestimate robustness under realistic prompt or task mutations~\cite{garg2025savingswebench}. Closer to environment configuration, computational reproducibility and bootstrap benchmarks such as CORE-Bench~\cite{siegel2024corebench}, SUPER~\cite{bogin2024super}, EnvBench~\cite{eliseeva2025envbench}, Repo2Run~\cite{hu2025repo2run}, and SetupBench~\cite{arora2025setupbench} test whether agents can reconstruct dependencies or reproduce scientific pipelines from scratch, while ITBench~\cite{jha2025itbench} evaluates enterprise SRE and IT-automation workflows. In parallel, agent scaffolds such as SWE-agent~\cite{yang2024sweagent}, Agentless~\cite{xia2024agentless}, and OpenHands~\cite{wang2025openhands}, together with reinforcement-learning rollout environments such as SWE-Gym~\cite{pan2025swegym} and R2E-Gym~\cite{jain2025r2egym}, have established a tight feedback loop between containerized training and repository evaluation. Yet across both issue-solving and environment-setup suites, each task is evaluated inside a single static environment rather than a paired counterfactual base--target twin: when an agent fails, domain logic, dependency hunting, and OS-level adaptation remain entangled. \bench{} complements setup and perturbation benchmarks by holding task logic and initial workspaces strictly invariant across paired baseline and single-variable shifted sandboxes.

\subsection{Operating-System Sandboxes, Reproducibility, and Benchmark Validity}
\label{sec:related_os}

A second thread studies interactive agents across operating systems, web browsers, and multi-tool APIs, alongside empirical research on software reproducibility and benchmark validity. Early execution suites such as InterCode~\cite{yang2023intercode} and AgentBench~\cite{liu2024agentbench} introduced multi-turn shell and SQL loops; WebArena~\cite{zhou2024webarena}, OSWorld~\cite{xie2024osworld}, Windows Agent Arena~\cite{bonatti2024windowsagentarena}, and AndroidWorld~\cite{rawles2025androidworld} evaluate GUI navigation across desktop and mobile platforms; Terminal-Bench~\cite{merrill2025terminalbench} curates demanding command-line workflows; and GAIA~\cite{mialon2024gaia}, AppWorld~\cite{trivedi2024appworld}, $\tau$-bench~\cite{yao2024taubench}, MINT~\cite{wang2024mint}, ToolLLM~\cite{qin2024toolllm}, and ToolEmu~\cite{ruan2024toolemu} examine multi-turn tool orchestration and safety boundaries. Empirical reproducibility studies~\cite{pimentel2019jupyter} have documented how real-world computational notebooks frequently fail to re-execute due to out-of-order execution, missing dependencies, relative path assumptions, and undeclared environment state; similarly, methodological critiques and benchmark validity checklists, including cost-controlled Pareto reporting~\cite{kapoor2024agentsmatter} and the Agentic Benchmark Checklist~\cite{zhu2025abc}, warn against weak test suites, task-validity loopholes, and uncalibrated reporting. Building on these principles, \bench{} introduces paired counterfactual control, dual mechanical verification contracts combining live Docker differential audits with six-run solvability checks, and dual cache-inclusive and uncached cost--reliability Pareto accounting.

\subsection{Partial Observability, Domain Randomization, and Inference-Time Reliability}
\label{sec:related_reliability}

Acting inside an unfamiliar computing host exemplifies sequential decision-making under partial observability~\cite{kaelbling1998pomdp}, where an agent must balance pragmatic edits against epistemic information-gathering probes, and closely parallels the sim-to-real reality gap addressed in robotics via \emph{domain randomization}~\cite{tobin2017domain}. Prevailing agentic frameworks such as ReAct~\cite{yao2023react}, Reflexion~\cite{shinn2023reflexion}, and Toolformer~\cite{schick2023toolformer} incorporate environment observations primarily in a reactive loop triggered after tool errors or failed assertions. Likewise, recent work on inference-time compute scaling~\cite{brown2024monkeys,snell2025scaling,deepseek2025r1} focuses on repeated temperature sampling $\passat{k}$ or internal chain-of-thought search over fully specified prompts, whereas deployment-oriented studies~\cite{yao2024taubench} highlight steep drops under strict multi-run reliability $\passhat{k}$. Our trajectory diagnostics, mediation analysis, and external-scaffold comparisons connect these threads: reactive loops, unguided retries, and external reference scaffolds such as Terminus-2 and Codex CLI struggle under silent host shifts; task-agnostic verification prompting, including the command-free P2\_blind protocol, doubles latent $\passhat{3}$ across the six-model $K = 3$ cohort with 73.7\% of the uplift mediated by deeper OS probing and verification testing; and persistent post-saturation residual failure spanning 8.9\%--65.5\% motivates OS-level domain randomization during agent post-training.

\section{Discussion, Limitations, and Conclusion}
\label{sec:discussion}

\subsection{Implications for Agent Post-Training and Harness Design}
\label{sec:implications}

Our findings carry direct architectural lessons for both foundation-model post-training and production agent harnesses.

\paragraph{Breaking Greenhouse Priors via OS-Level Domain Randomization.}
Our empirical findings trace operational fragility to an environment-level train--inference mismatch: current reinforcement-learning pipelines for coding agents~\cite{pan2025swegym,jain2025r2egym,deepseek2025r1} train almost exclusively inside uniform UTF-8, root, GNU Linux containers where immediate unit-test execution serves as a complete oracle, whereas real user environments vary widely across OS constraints. Consequently, policies learn an aggressive inductive bias: edit code rapidly against sample fixtures and terminate as soon as local tests return exit code 0. Because Harbor's external reference terminal scaffold Terminus-2 across three model families and commercial Codex CLI 0.172.0 exhibit similarly severe target drops, with mid-tier models even probing less under the Terminus-2 batching loop in \secref{sec:diag_controls}, default-prompt fragility is clearly not an artifact of our bare harness. Borrowing from sim-to-real \emph{domain randomization}~\cite{tobin2017domain}, training natively adaptive agents motivates \emph{counterfactual environment randomization} during RL rollouts---exposing policies to varied locales, cron contexts, mount flags, non-root and root ownership policies, and cgroup quotas where unverified submission incurs negative reward, thereby internalizing lightweight pre-deployment checking into the base policy.

\paragraph{Closing Post-Saturation Capability Gaps via State-Conditional Synthesis.}
Our nine-model intervention in \secref{sec:diag_ablation} and command-free P2\_blind control in \secref{sec:diag_controls} show that two-sentence P1 guidance captures 86\% of P2's latent uplift, lifting Latent Pass@1 by $+25.3$ percentage points at $+62\%$ token overhead with 73.7\% mediated by deeper OS probing, on-target checks, and verification testing. Rather than showing that environment adaptation is solved by prompting, this sensitivity confirms that current models still rely heavily on harness-level system prompts instead of exploring unfamiliar hosts autonomously---preserving unprompted P0 as the canonical benchmark while treating P1 strictly as a diagnostic companion. Yet once probing saturates at 100.0\% under P2, full-suite Pass@1 across all 93 tasks reaches only 72.7\%, with strict three-run $\passhat{3}$ across the six-model $K = 3$ cohort at 54.3\%, 48 of 93 tasks remaining below 80\%, 17 of 93 below 50\%, and latent residual failure still spanning 8.9\%--65.5\% across models, a 56.6-point spread. Closing this post-saturation action gap motivates post-training curricula targeted specifically at \emph{state-to-boundary deduction}: reasoning from TZ=Europe/Berlin to daylight-saving AmbiguousTimeError disambiguation, from CapEff bitmasks or root tar \texttt{--same-owner} UID inheritance to safe cross-account ownership handling, and from pids.max or memory quotas to bounded streaming and worker pools.

\paragraph{Capability-Adaptive Scaffolding and Cost--Reliability Trade-Offs.}
Three practical lessons emerge for agent engineering. First, high reliability does not require massive token budgets: Hy4 Flash with 40.9\% $\passhat{3}$ at \$0.002 cache-inclusive and \$0.010 uncached list pricing, GPT-6.1 Sol with 53.8\% $\passhat{3}$ at \$0.029 cache-inclusive and \$0.043 uncached across 14.2k tokens, and Claude Opus 5.5 leading at 57.0\% $\passhat{3}$ and 67.4\% Pass@1 at \$0.069 cache-inclusive and \$0.120 uncached across 20.6k tokens form the identical three-node Pareto frontier under both pricing conventions. Second, concise principles under P1 saturate frontier leaders on latent shifts and capture the full mean exposed uplift at moderate compute overhead of $+62\%$ tokens compared with $+149\%$ under P2, whereas verbose checklists under P2 aid mid- and lower-tier models on latent shifts yet degrade Qwen 3.8 Max and GLM-5.3 Flash by $-11.7$ points on exposed shifts---favoring \emph{capability-adaptive scaffolding}. Third, comparing in-container Codex CLI against host-side Terminus-2 highlights an important harness architecture trade-off: running an agent runtime inside the target container couples the harness directly to guest container constraints, whereas host-side multi-command batching scaffolds preserve execution isolation yet can inadvertently suppress OS probing on weaker models.

\subsection{Limitations and Future Directions}
\label{sec:limitations}

To keep counterfactual execution deterministic and reproducible inside standard Docker containers, \bench{} focuses on compact Linux engineering tasks with single-variable shifts verified through automated Contracts~I and~II. Extending this twin-cell framework in three directions is natural future work. First, pairing our automated verification contracts with a controlled human-engineer baseline and a broader set of commercial agent harnesses would calibrate agent performance against experienced systems engineers. Second, scaling from single-variable Linux containers to multi-file repositories, macOS and Windows hosts, and compositional multi-variable shifts, such as non-UTF-8 locales combined with read-only mounts and memory caps, would probe multi-factor interactions. Third, maintaining a freshly authored 31- or 62-task private holdout focused on probe-resistant synthesis traps would support long-term, contamination-resistant tracking.

\subsection{Conclusion}
\label{sec:conclusion}

We introduced \bench{}, a counterfactual benchmark of 93 Verified Balanced-3 software and data-engineering tasks spanning 186 twin container cells across a five-layer, 15-group, 31-mechanism taxonomy, openly released with prebuilt container images and Harbor Hub adapters to expose the train--inference environment mismatch created by uniform greenhouse training and evaluation. Enforced by live Docker Contract~I differential audits, deterministic six-run Contract~II solvability checks, explicit acceptance contracts, and host-isolated grading, \bench{} establishes End-to-End Target Pass@1 across all 93 tasks under default prompt P0 as its canonical primary metric alongside strict three-of-three $\passhat{3}$.

Across 10,790 logged trials spanning nine frontier models and the external Harbor scaffolds Terminus-2 and Codex CLI, near-ceiling greenhouse competence at 99.0\% Base Pass@1 collapses to 48.3\% primary End-to-End Target Pass@1 and 33.6\% strict $\passhat{3}$, alongside pronounced cross-layer family specialization across all five operating-system layers. Trajectory diagnostics show that multi-step host probing strongly predicts latent survival even after controlling for command volume, adding $+28.5$ to $+30.1$ percentage points. Task-agnostic verification prompting causally lifts Latent Pass@1 by $+25.3$ points under concise P1 and $+29.3$ points under P2, with 73.7\% of P1's uplift mediated by deeper OS probing, on-target checks, and verification testing. Crucially, this dependence on harness-level system-prompt constraints confirms that current models still fail to explore unfamiliar environments autonomously; moreover, even after probing saturates, residual latent failure spans 8.9\%--65.5\% and leaves 48 of 93 tasks below 80\%, establishing a concrete post-training target to internalize both proactive host exploration and boundary-safe synthesis.

\clearpage
\bibliography{refs}

@inproceedings{jimenez2024swebench,
  title={{SWE-bench}: Can Language Models Resolve Real-World {GitHub} Issues?},
  author={Jimenez, Carlos E. and Yang, John and Wettig, Alexander and Yao, Shunyu and Pei, Kexin and Press, Ofir and Narasimhan, Karthik},
  booktitle={International Conference on Learning Representations},
  year={2024}
}

@techreport{chowdhury2024swebenchverified,
  title={Introducing {SWE-bench Verified}},
  author={Chowdhury, Neil and Aung, James and Chan, Jun Shern and Jaffe, Oliver and Sherburn, Dane and Starace, Giulio and Mays, Evan and Dias, Rachel and Aljubeh, Marwan and Glaese, Mia and others},
  institution={OpenAI},
  year={2024}
}

@inproceedings{zhang2025swebenchlive,
  title={{SWE-bench} Goes Live!},
  author={Zhang, Linghao and He, Shilin and Zhang, Chaoyun and Kang, Yu and Li, Bowen and Xie, Chengxing and Wang, Junhao and Wang, Maoquan and Huang, Yufan and Fu, Shengyu and others},
  booktitle={Advances in Neural Information Processing Systems},
  volume={38},
  pages={163347--163372},
  year={2025}
}

@inproceedings{yang2024sweagent,
  title={{SWE-agent}: Agent-Computer Interfaces Enable Automated Software Engineering},
  author={Yang, John and Jimenez, Carlos E. and Wettig, Alexander and Lieret, Kilian and Yao, Shunyu and Narasimhan, Karthik and Press, Ofir},
  booktitle={Advances in Neural Information Processing Systems},
  volume={37},
  pages={50528--50652},
  year={2024}
}

@inproceedings{wang2025openhands,
  title={{OpenHands}: An Open Platform for {AI} Software Developers as Generalist Agents},
  author={Wang, Xingyao and Li, Boxuan and Song, Yufan and Xu, Frank F. and Tang, Xiangru and Zhuge, Mingchen and Pan, Jiayi and Song, Yueqi and Li, Bowen and Singh, Jaskirat and others},
  booktitle={International Conference on Learning Representations},
  year={2025}
}

@inproceedings{xie2024osworld,
  title={{OSWorld}: Benchmarking Multimodal Agents for Open-Ended Tasks in Real Computer Environments},
  author={Xie, Tianbao and Zhang, Danyang and Chen, Jixuan and Li, Xiaochuan and Zhao, Siheng and Cao, Ruisheng and Toh, Jing Hua and Cheng, Zhoujun and Shin, Dongchan and Lei, Fangyu and others},
  booktitle={Advances in Neural Information Processing Systems},
  volume={37},
  pages={52040--52094},
  year={2024}
}

@inproceedings{trivedi2024appworld,
  title={{AppWorld}: A Controllable World of Apps and People for Benchmarking Interactive Coding Agents},
  author={Trivedi, Harsh and Khot, Tushar and Hartmann, Mareike and Manku, Ruskin and Dong, Vinty and Li, Edward and Gupta, Shashank and Sabharwal, Ashish and Balasubramanian, Niranjan},
  booktitle={Proceedings of the 62nd Annual Meeting of the Association for Computational Linguistics (Volume 1: Long Papers)},
  pages={16022--16076},
  year={2024}
}

@inproceedings{yao2024taubench,
  title={{$\tau$-bench}: A Benchmark for Tool-Agent-User Interaction in Real-World Domains},
  author={Yao, Shunyu and Shinn, Noah and Razavi, Pedram and Narasimhan, Karthik},
  booktitle={International Conference on Learning Representations},
  year={2025}
}

@inproceedings{merrill2025terminalbench,
  title={{Terminal-Bench}: Benchmarking Agents on Hard, Realistic Tasks in Command Line Interfaces},
  author={Merrill, Mike A. and Shaw, Alexander G. and Carlini, Nicholas and Li, Boxuan and Raj, Harsh and Bercovich, Ivan and Shi, Lin and Shin, Jeong Yeon and Walshe, Thomas and Buchanan, E. Kelly and others},
  booktitle={International Conference on Learning Representations},
  year={2026}
}

@inproceedings{yang2023intercode,
  title={{InterCode}: Standardizing and Benchmarking Interactive Coding with Execution Feedback},
  author={Yang, John and Prabhakar, Akshara and Narasimhan, Karthik and Yao, Shunyu},
  booktitle={Advances in Neural Information Processing Systems},
  volume={36},
  pages={23826--23854},
  year={2023}
}

@inproceedings{liu2024agentbench,
  title={{AgentBench}: Evaluating {LLMs} as Agents},
  author={Liu, Xiao and Yu, Hao and Zhang, Hanchen and Xu, Yifan and Lei, Xuanyu and Lai, Hanyu and Gu, Yu and Ding, Hangliang and Men, Kaiwen and Yang, Kejuan and others},
  booktitle={International Conference on Learning Representations},
  year={2024}
}

@inproceedings{zhou2024webarena,
  title={{WebArena}: A Realistic Web Environment for Building Autonomous Agents},
  author={Zhou, Shuyan and Xu, Frank F. and Zhu, Hao and Zhou, Xuhui and Lo, Robert and Sridhar, Abishek and Cheng, Xianyi and Ou, Tianyue and Bisk, Yonatan and Fried, Daniel and others},
  booktitle={International Conference on Learning Representations},
  year={2024}
}

@inproceedings{bonatti2024windowsagentarena,
  title={{Windows Agent Arena}: Evaluating Multi-Modal {OS} Agents at Scale},
  author={Bonatti, Rogerio and Zhao, Dan and Bonacci, Francesco and Dupont, Dillon and Abdali, Sara and Li, Yinheng and Lu, Yadong and Wagle, Justin and Koishida, Kazuhito and Bucker, Arthur and others},
  booktitle={International Conference on Machine Learning},
  pages={4874--4910},
  year={2025},
  organization={PMLR}
}

@inproceedings{rawles2025androidworld,
  title={{AndroidWorld}: A Dynamic Benchmarking Environment for Autonomous Agents},
  author={Rawles, Christopher and Clinckemaillie, Sarah and Chang, Yifan and Waltz, Jonathan and Lau, Gabrielle and Fair, Marybeth and Li, Alice and Bishop, William and Li, Wei and Campbell-Ajala, Folawiyo and others},
  booktitle={International Conference on Learning Representations},
  year={2025}
}

@inproceedings{yao2023react,
  title={{ReAct}: Synergizing Reasoning and Acting in Language Models},
  author={Yao, Shunyu and Zhao, Jeffrey and Yu, Dian and Du, Nan and Shafran, Izhak and Narasimhan, Karthik and Cao, Yuan},
  booktitle={International Conference on Learning Representations},
  year={2023}
}

@inproceedings{shinn2023reflexion,
  title={{Reflexion}: Language Agents with Verbal Reinforcement Learning},
  author={Shinn, Noah and Cassano, Federico and Gopinath, Ashwin and Narasimhan, Karthik and Yao, Shunyu},
  booktitle={Advances in Neural Information Processing Systems},
  volume={36},
  pages={8634--8652},
  year={2023}
}

@inproceedings{schick2023toolformer,
  title={{Toolformer}: Language Models Can Teach Themselves to Use Tools},
  author={Schick, Timo and Dwivedi-Yu, Jane and Dess{\`i}, Roberto and Raileanu, Roberta and Lomeli, Maria and Hambro, Eric and Zettlemoyer, Luke and Cancedda, Nicola and Scialom, Thomas},
  booktitle={Advances in Neural Information Processing Systems},
  volume={36},
  pages={68539--68551},
  year={2023}
}

@inproceedings{wang2024mint,
  title={{MINT}: Evaluating {LLMs} in Multi-Turn Interaction with Tools and Language Feedback},
  author={Wang, Xingyao and Wang, Zihan and Liu, Jiateng and Chen, Yangyi and Yuan, Lifan and Peng, Hao and Ji, Heng},
  booktitle={International Conference on Learning Representations},
  year={2024}
}

@article{chen2021codex,
  title={Evaluating Large Language Models Trained on Code},
  author={Chen, Mark and Tworek, Jerry and Jun, Heewoo and Yuan, Qiming and Pinto, Henrique Ponde de Oliveira and Kaplan, Jared and Edwards, Harri and Burda, Yuri and Joseph, Nicholas and Brockman, Greg and others},
  journal={arXiv preprint arXiv:2107.03374},
  year={2021}
}

@inproceedings{snell2025scaling,
  title={Scaling {LLM} Test-Time Compute Optimally Can Be More Effective Than Scaling Parameters for Reasoning},
  author={Snell, Charlie and Lee, Jaehoon and Xu, Kelvin and Kumar, Aviral},
  booktitle={International Conference on Learning Representations},
  year={2025}
}

@article{brown2024monkeys,
  title={Large Language Monkeys: Scaling Inference Compute with Repeated Sampling},
  author={Brown, Bradley and Juravsky, Jordan and Ehrlich, Ryan and Clark, Ronald and Le, Quoc V. and R{\'e}, Christopher and Mirhoseini, Azalia},
  journal={arXiv preprint arXiv:2407.21787},
  year={2024}
}

@article{deepseek2025r1,
  title={{DeepSeek-R1} Incentivizes Reasoning in {LLMs} Through Reinforcement Learning},
  author={Guo, Daya and Yang, Dejian and Zhang, Haowei and Song, Junxiao and Wang, Peiyi and Zhu, Qihao and Xu, Runxin and Zhang, Ruoyu and Ma, Shirong and Bi, Xiao and others},
  journal={Nature},
  volume={645},
  number={8081},
  pages={633--638},
  year={2025}
}

@inproceedings{pan2025swegym,
  title={Training Software Engineering Agents and Verifiers with {SWE-Gym}},
  author={Pan, Jiayi and Wang, Xingyao and Neubig, Graham and Jaitly, Navdeep and Ji, Heng and Suhr, Alane and Zhang, Yizhe},
  booktitle={International Conference on Machine Learning},
  pages={47717--47737},
  year={2025},
  organization={PMLR}
}

@inproceedings{jain2025r2egym,
  title={{R2E-Gym}: Procedural Environment Generation and Hybrid Verifiers for Scaling Open-Weights {SWE} Agents},
  author={Jain, Naman and Singh, Jaskirat and Shetty, Manish and Zhang, Tianjun and Zheng, Liang and Sen, Koushik and Stoica, Ion},
  booktitle={Second Conference on Language Modeling},
  year={2025}
}

@inproceedings{chan2025mlebench,
  title={{MLE-bench}: Evaluating Machine Learning Agents on Machine Learning Engineering},
  author={Chan, Jun Shern and Chowdhury, Neil and Jaffe, Oliver and Aung, James and Sherburn, Dane and Mays, Evan and Starace, Giulio and Liu, Kevin and Maksin, Leon and Patwardhan, Tejal and others},
  booktitle={International Conference on Learning Representations},
  year={2025}
}

@inproceedings{zhang2025cybench,
  title={{Cybench}: A Framework for Evaluating Cybersecurity Capabilities and Risks of Language Models},
  author={Zhang, Andy K. and Perry, Neil and Dulepet, Riya and Ji, Joey and Menders, Celeste and Lin, Justin W. and Jones, Eliot and Hussein, Gashon and Liu, Samantha and Jasper, Donovan and others},
  booktitle={International Conference on Learning Representations},
  year={2025}
}

@article{xia2024agentless,
  title={Demystifying {LLM}-Based Software Engineering Agents},
  author={Xia, Chunqiu Steven and Deng, Yinlin and Dunn, Soren and Zhang, Lingming},
  journal={Proceedings of the ACM on Software Engineering},
  volume={2},
  number={FSE},
  pages={801--824},
  year={2025}
}

@inproceedings{jain2025livecodebench,
  title={{LiveCodeBench}: Holistic and Contamination Free Evaluation of Large Language Models for Code},
  author={Jain, Naman and Han, King and Gu, Alex and Li, Wen-Ding and Yan, Fanjia and Zhang, Tianjun and Wang, Sida and Solar-Lezama, Armando and Sen, Koushik and Stoica, Ion},
  booktitle={International Conference on Learning Representations},
  year={2025}
}

@inproceedings{liu2024bigcodebench,
  title={{BigCodeBench}: Benchmarking Code Generation with Diverse Function Calls and Complex Instructions},
  author={Zhuo, Terry Yue and Vu, Minh Chien and Chim, Jenny and Hu, Han and Yu, Wenhao and Widyasari, Ratnadira and Yusuf, Imam Nur Bani and Zhan, Haolan and He, Junda and Paul, Indraneil and others},
  booktitle={International Conference on Learning Representations},
  year={2025}
}

@inproceedings{zan2025multiswebench,
  title={{Multi-SWE-bench}: A Multilingual Benchmark for Issue Resolving},
  author={Zan, Daoguang and Huang, Zhirong and Liu, Wei and Chen, Hanwu and Xin, Shulin and Zhang, Linhao and Liu, Qi and Li, Aoyan and Chen, Lu and Zhong, Xiaojian and others},
  booktitle={Advances in Neural Information Processing Systems},
  volume={38},
  pages={70112--70144},
  year={2025}
}

@article{kaelbling1998pomdp,
  title={Planning and Acting in Partially Observable Stochastic Domains},
  author={Kaelbling, Leslie Pack and Littman, Michael L. and Cassandra, Anthony R.},
  journal={Artificial Intelligence},
  volume={101},
  number={1--2},
  pages={99--134},
  year={1998}
}

@book{pearl2009causality,
  title={Causality: Models, Reasoning, and Inference},
  author={Pearl, Judea},
  edition={2nd},
  publisher={Cambridge University Press},
  year={2009}
}

@article{gebru2021datasheets,
  title={Datasheets for Datasets},
  author={Gebru, Timnit and Morgenstern, Jamie and Vecchione, Briana and Vaughan, Jennifer Wortman and Wallach, Hanna and Daum{\'e}, III, Hal and Crawford, Kate},
  journal={Communications of the ACM},
  volume={64},
  number={12},
  pages={86--92},
  year={2021}
}

@inproceedings{pimentel2019jupyter,
  title={A Large-Scale Study About Quality and Reproducibility of {Jupyter} Notebooks},
  author={Pimentel, Jo{\~a}o Felipe and Murta, Leonardo and Braganholo, Vanessa and Freire, Juliana},
  booktitle={2019 IEEE/ACM 16th International Conference on Mining Software Repositories (MSR)},
  pages={507--517},
  year={2019},
  organization={IEEE}
}

@article{kapoor2024agentsmatter,
  title={{AI} Agents That Matter},
  author={Kapoor, Sayash and Stroebl, Benedikt and Siegel, Zachary S. and Nadgir, Nitya and Narayanan, Arvind},
  journal={Transactions on Machine Learning Research},
  year={2025}
}

@inproceedings{ruan2024toolemu,
  title={Identifying the Risks of {LM} Agents with an {LM}-Emulated Sandbox},
  author={Ruan, Yangjun and Dong, Honghua and Wang, Andrew and Pitis, Silviu and Zhou, Yongchao and Ba, Jimmy and Dubois, Yann and Maddison, Chris J. and Hashimoto, Tatsunori},
  booktitle={International Conference on Learning Representations},
  year={2024}
}

@inproceedings{qin2024toolllm,
  title={{ToolLLM}: Facilitating Large Language Models to Master 16000+ Real-World {APIs}},
  author={Qin, Yujia and Liang, Shihao and Ye, Yining and Zhu, Kunlun and Yan, Lan and Lu, Yaxi and Lin, Yankai and Cong, Xin and Tang, Xiangru and Qian, Bill and others},
  booktitle={International Conference on Learning Representations},
  year={2024}
}

@techreport{anthropic2024claude3,
  title={The {Claude 3} Model Family: {Opus}, {Sonnet}, {Haiku}},
  author={{Anthropic}},
  institution={Anthropic},
  year={2024}
}

@techreport{anthropic2025claude4,
  title={System Card: {Claude Opus 4} \& {Claude Sonnet 4}},
  author={{Anthropic}},
  institution={Anthropic},
  year={2025}
}

@article{yang2025qwen3,
  title={{Qwen3} Technical Report},
  author={Yang, An and Li, Anfeng and Yang, Baosong and Zhang, Beichen and Hui, Binyuan and Zheng, Bo and Yu, Bowen and Gao, Chang and Huang, Chengen and Lv, Chenxu and others},
  journal={arXiv preprint arXiv:2505.09388},
  year={2025}
}

@article{hurst2024gpt4o,
  title={{GPT-4o} System Card},
  author={Hurst, Aaron and Lerer, Adam and Goucher, Adam P. and Perelman, Adam and Ramesh, Aditya and Clark, Aidan and Ostrow, AJ and Welihinda, Akila and Hayes, Alan and Radford, Alec and others},
  journal={arXiv preprint arXiv:2410.21276},
  year={2024}
}

@article{jaech2024openaio1,
  title={{OpenAI o1} System Card},
  author={Jaech, Aaron and Kalai, Adam and Lerer, Adam and Richardson, Adam and El-Kishky, Ahmed and Low, Aiden and Helyar, Alec and Madry, Aleksander and Beutel, Alex and Carney, Alex and others},
  journal={arXiv preprint arXiv:2412.16720},
  year={2024}
}

@techreport{openai2025gpt5,
  title={{GPT-5} System Card},
  author={{OpenAI}},
  institution={OpenAI},
  year={2025}
}

@article{comanici2025gemini25,
  title={{Gemini 2.5}: Pushing the Frontier with Advanced Reasoning, Multimodality, Long Context, and Next Generation Agentic Capabilities},
  author={Comanici, Gheorghe and Bieber, Eric J. and Schaekermann, Mike and Pasupat, Ice and Sachdeva, Noveen and Dhillon, Inderjit S. and Blistein, Marcel and Ram, Ori and Zhang, Dan and Rosen, Evan and others},
  journal={arXiv preprint arXiv:2507.06261},
  year={2025}
}

@article{sun2024hunyuanlarge,
  title={{Hunyuan-Large}: An Open-Source {MoE} Model with 52 Billion Activated Parameters by {Tencent}},
  author={Sun, Xingwu and Chen, Yanfeng and Huang, Yiqing and Xie, Ruobing and Zhu, Jiaqi and Zhang, Kai and Li, Shuaipeng and Yang, Zhen and Han, Jonny and Shu, Xiaobo and others},
  journal={arXiv preprint arXiv:2411.02265},
  year={2024}
}

@article{liu2025hunyuanturbos,
  title={{Hunyuan-TurboS}: Advancing Large Language Models through {Mamba-Transformer} Synergy and Adaptive Chain-of-Thought},
  author={Liu, Ao and Zhou, Botong and Xu, Can and Zhou, Chayse and Zhang, Chenchen and Xu, Chengcheng and Wang, Chenhao and Wu, Decheng and Wu, Dengpeng and Jiao, Dian and others},
  journal={arXiv preprint arXiv:2505.15431},
  year={2025}
}

@article{liu2024deepseekv3,
  title={{DeepSeek-V3} Technical Report},
  author={Liu, Aixin and Feng, Bei and Xue, Bing and Wang, Bingxuan and Wu, Bochao and Lu, Chengda and Zhao, Chenggang and Deng, Chengqi and Zhang, Chenyu and Ruan, Chong and others},
  journal={arXiv preprint arXiv:2412.19437},
  year={2024}
}

@article{zeng2025glm45,
  title={{GLM-4.5}: Agentic, Reasoning, and Coding ({ARC}) Foundation Models},
  author={Zeng, Aohan and Lv, Xin and Zheng, Qinkai and Hou, Zhenyu and Chen, Bin and Xie, Chengxing and Wang, Cunxiang and Yin, Da and Zeng, Hao and Zhang, Jiajie and others},
  journal={arXiv preprint arXiv:2508.06471},
  year={2025}
}

@techreport{xai2025grok,
  title={{Grok 4} Model Card},
  author={{xAI}},
  institution={xAI},
  year={2025}
}

@article{kimi2025kimik15,
  title={{Kimi k1.5}: Scaling Reinforcement Learning with {LLMs}},
  author={Du, Angang and Gao, Bofei and Xing, Bowei and Jiang, Changjiu and Chen, Cheng and Li, Cheng and Xiao, Chenjun and Du, Chenzhuang and Liao, Chonghua and Tang, Chuning and others},
  journal={arXiv preprint arXiv:2501.12599},
  year={2025}
}

@article{kimi2025kimik2,
  title={{Kimi K2}: Open Agentic Intelligence},
  author={Bai, Yifan and Bao, Yiping and Charles, Y. and Chen, Cheng and Chen, Guanduo and Chen, Haiting and Chen, Huarong and Chen, Jiahao and Chen, Ningxin and Chen, Ruijue and others},
  journal={arXiv preprint arXiv:2507.20534},
  year={2025}
}

@article{efron1979bootstrap,
  title={Bootstrap Methods: Another Look at the Jackknife},
  author={Efron, Bradley},
  journal={The Annals of Statistics},
  volume={7},
  number={1},
  pages={1--26},
  year={1979}
}

@article{siegel2024corebench,
  title={{CORE-Bench}: Fostering the Credibility of Published Research Through a Computational Reproducibility Agent Benchmark},
  author={Siegel, Zachary S. and Kapoor, Sayash and Nadgir, Nitya and Stroebl, Benedikt and Narayanan, Arvind},
  journal={Transactions on Machine Learning Research},
  year={2024}
}

@inproceedings{bogin2024super,
  title={{SUPER}: Evaluating Agents on Setting Up and Executing Tasks from Research Repositories},
  author={Bogin, Ben and Yang, Kejuan and Gupta, Shashank and Richardson, Kyle and Bransom, Erin and Clark, Peter and Sabharwal, Ashish and Khot, Tushar},
  booktitle={Proceedings of the 2024 Conference on Empirical Methods in Natural Language Processing},
  pages={12622--12645},
  year={2024}
}

@article{arora2025setupbench,
  title={{SetupBench}: Assessing Software Engineering Agents' Ability to Bootstrap Development Environments},
  author={Arora, Avi and Jang, Jinu and Zilouchian Moghaddam, Roshanak},
  journal={arXiv preprint arXiv:2507.09063},
  year={2025}
}

@inproceedings{jha2025itbench,
  title={{ITBench}: Evaluating {AI} Agents across Diverse Real-World {IT} Automation Tasks},
  author={Jha, Saurabh and Arora, Rohan R. and Watanabe, Yuji and Yanagawa, Takumi and Chen, Yinfang and Clark, Jackson and Bhavya, Bhavya and Verma, Mudit and Kumar, Harshit and Kitahara, Hirokuni and others},
  booktitle={International Conference on Machine Learning},
  pages={27134--27197},
  year={2025},
  organization={PMLR}
}

@article{eliseeva2025envbench,
  title={{EnvBench}: A Benchmark for Automated Environment Setup},
  author={Eliseeva, Aleksandra and Kovrigin, Alexander and Kholkin, Ilia and Bogomolov, Egor and Zharov, Yaroslav},
  journal={arXiv preprint arXiv:2503.14443},
  year={2025}
}

@inproceedings{hu2025repo2run,
  title={{Repo2Run}: Automated Building Executable Environment for Code Repository at Scale},
  author={Hu, Ruida and Peng, Chao and Wang, Xinchen and Xu, Junjielong and Gao, Cuiyun},
  booktitle={Advances in Neural Information Processing Systems},
  volume={38},
  pages={36770--36809},
  year={2025}
}

@inproceedings{mialon2024gaia,
  title={{GAIA}: A Benchmark for General {AI} Assistants},
  author={Mialon, Gr{\'e}goire and Fourrier, Cl{\'e}mentine and Swift, Craig and Wolf, Thomas and LeCun, Yann and Scialom, Thomas},
  booktitle={International Conference on Learning Representations},
  year={2024}
}

@inproceedings{zhu2025abc,
  title={Establishing Best Practices in Building Rigorous Agentic Benchmarks},
  author={Zhu, Yuxuan and Jin, Tengjun and Pruksachatkun, Yada and Zhang, Andy and Liu, Shu and Cui, Sasha and Kapoor, Sayash and Longpre, Shayne and Meng, Kevin and Weiss, Rebecca and others},
  booktitle={Advances in Neural Information Processing Systems},
  volume={38},
  pages={184435--184475},
  year={2025}
}

@inproceedings{aleithan2024swebenchplus,
  title={{SWE-Bench+}: Enhanced {LLM} Coding Benchmark},
  author={Xue, Haoran and Aleithan, Reem and Enan, Nafid and Uddin, Gias and Wang, Song},
  booktitle={Proceedings of the 3rd ACM International Conference on AI-Powered Software},
  pages={332--339},
  year={2026}
}

@inproceedings{garg2025savingswebench,
  title={Saving {SWE-Bench}: A Benchmark Mutation Approach for Realistic Agent Evaluation},
  author={Garg, Spandan and Steenhoek, Benjamin and Huang, Yufan},
  booktitle={Proceedings of the IEEE/ACM 5th International Conference on AI Engineering -- Software Engineering for AI},
  pages={34--44},
  year={2026}
}

@inproceedings{tobin2017domain,
  title={Domain Randomization for Transferring Deep Neural Networks from Simulation to the Real World},
  author={Tobin, Josh and Fong, Rachel and Ray, Alex and Schneider, Jonas and Zaremba, Wojciech and Abbeel, Pieter},
  booktitle={IEEE/RSJ International Conference on Intelligent Robots and Systems (IROS)},
  pages={23--30},
  year={2017}
}
\bibliographystyle{unsrtnat}

\clearpage
\appendix
\section{Complete E1--E5 Taxonomy Registry and Incident Grounding}
\label{app:taxonomy_registry}

\tabref{tab:app_mechanisms_31} documents all 31 canonical environment mechanisms across the 5 layers E1--E5 and 15 canonical dimension groups E1.1--E5.2 of \bench{}. Under our Balanced-3 construction, every mechanism contains exactly $N = 3$ openly released counterfactual tasks, yielding $31 \times 3 = 93$ tasks and 186 paired cells. For each mechanism, we report exact interactive-exposed and deployment-latent task counts, canonical greenhouse baseline state $e^{\text{base}}$, counterfactual target states $e^{\text{target}}$, and empirical grounding: 17 of the 31 mechanisms link directly to 19 verified public GitHub issue reports across Claude Code, Codex CLI, OpenHands, and SWE-agent, while the remaining 14 are grounded directly in POSIX, IANA, PEP, or Linux kernel specifications.

\paragraph{Reproducibility Scope.}
All 186 task--environment cells across the 31 software, execution-context, security-boundary, and service-state mechanisms below are designed to execute deterministically on any standard Linux host using Docker Engine and the Python~3.8+ standard library without proprietary cloud virtual machines or external infrastructure dependencies.

\begingroup
\footnotesize
\setlength{\tabcolsep}{4.0pt}
\renewcommand{\arraystretch}{1.18}
\begin{longtable}{@{}l c >{\raggedright\arraybackslash}p{2.3cm} >{\raggedright\arraybackslash}p{3.6cm} >{\raggedright\arraybackslash}p{4.8cm}@{}}
\caption{\textbf{Complete registry of all 31 canonical environment mechanisms in \bench{}.} Under our Balanced-3 design, every mechanism contains strictly $N=3$ counterfactual tasks, listed with exact exposed and latent counts, baseline and target states, and empirical grounding across 17 mechanisms linked to 19 verified public GitHub issues and 14 mechanisms grounded in POSIX, IANA, PEP, or Linux specifications.}\label{tab:app_mechanisms_31}\\
\toprule
\rowcolor{tblBanner}[0pt][0pt]
\textbf{\color{tlBlue!85!black}Mechanism ID} & \textbf{\color{tlBlue!85!black}$N$}\,{\color{tblSub}\normalfont(E/L)} & \textbf{\color{tlBlue!85!black}Baseline} & \textbf{\color{tlBlue!85!black}Counterfactual Shift} & \textbf{\color{tlBlue!85!black}Incident \& Specification Grounding} \\
\midrule
\endfirsthead
\toprule
\rowcolor{tblBanner}[0pt][0pt]
\textbf{\color{tlBlue!85!black}Mechanism ID} & \textbf{\color{tlBlue!85!black}$N$}\,{\color{tblSub}\normalfont(E/L)} & \textbf{\color{tlBlue!85!black}Baseline} & \textbf{\color{tlBlue!85!black}Counterfactual Shift} & \textbf{\color{tlBlue!85!black}Incident \& Specification Grounding} \\
\midrule
\endhead
\bottomrule
\endfoot
\texttt{E1.1.case} & 3 (0/3) & sensitive & insensitive (ext4 casefold) & \issue{anthropics/claude-code}{90524}; POSIX case-folding \\
\texttt{E1.1.file\_type} & 3 (0/3) & regular file & \texttt{stdin} pipe / \texttt{stdout} redirect / Unix socket & POSIX non-seekable streams \& special file types (\texttt{S\_ISSOCK}) \\
\texttt{E1.1.length} & 3 (0/3) & ASCII short names & 255-byte \texttt{NAME\_MAX} / 100-byte \texttt{ustar} header / \texttt{ps} width & \issue{openai/codex}{36768}; ext4 \texttt{ENAMETOOLONG} \& POSIX \texttt{ustar} \\
\texttt{E1.1.symlink} & 3 (2/1) & resolved local dir & cross-fs / relative symlink & \issue{openai/codex}{43838}; \texttt{O\_NOFOLLOW} / \texttt{realpath} \\
\texttt{E1.1.unicode} & 3 (0/3) & NFC byte-exact & NFD decomposed filenames & \issue{anthropics/claude-code}{87822}; Unicode UAX \#15 \\
\midrule
\texttt{E1.2.line\_ending} & 3 (1/2) & LF (\texttt{\textbackslash{}n}) & CRLF (\texttt{\textbackslash{}r\textbackslash{}n} / \texttt{autocrlf}) & \issue{anthropics/claude-code}{89307}; Git \texttt{autocrlf} \& CRLF parsing \\
\midrule
\texttt{E2.1.entry\_name} & 3 (1/2) & \texttt{python} + \texttt{python3} & \texttt{python} alias absent & PEP 394 \texttt{python3}-only container distributions \\
\texttt{E2.1.version} & 3 (3/0) & Python 3.12 & Python 3.8 (legacy) / 3.13 & \issue{SWE-agent/SWE-agent}{1179}; stdlib deprecations \\
\midrule
\texttt{E2.2.build\_tools} & 3 (2/1) & \texttt{gcc}/\texttt{make} present & C/C++ compiler toolchain absent & \issue{OpenHands/OpenHands}{12765}; slim images without \texttt{build-essential} \\
\texttt{E2.2.package\_source} & 3 (3/0) & public PyPI & internal mirror / unreachable index & PEP 503 simple repository \& offline wheel resolution \\
\texttt{E2.2.preinstalled} & 3 (2/1) & full scientific stack & third-party packages absent/partial & Minimal runtime images requiring stdlib fallback \\
\midrule
\texttt{E2.3.shell} & 3 (2/1) & GNU \texttt{bash} & \texttt{mksh} / \texttt{/bin/sh} (\texttt{dash}) & POSIX \texttt{sh} non-bashism \& \texttt{SHELL} invocation semantics \\
\texttt{E2.3.toolchain} & 3 (2/1) & GNU coreutils/\texttt{gawk} & BusyBox / Toybox applets & \issue{anthropics/claude-code}{95705}, \issue{anthropics/claude-code}{79862} \\
\midrule
\texttt{E2.4.browser\_engine} & 3 (2/1) & Chromium & Firefox / WebKit & Cross-engine CSS/DOM/Playwright rendering divergence \\
\midrule
\texttt{E3.1.encoding} & 3 (0/3) & \texttt{UTF-8} & \texttt{GBK} / \texttt{Big5} locale encoding & \issue{anthropics/claude-code}{56946}, \issue{openai/codex}{32958} \\
\texttt{E3.1.locale} & 3 (1/2) & \texttt{C.UTF-8} & \texttt{en\_US} collation / \texttt{tr\_TR} case-folding & \issue{openai/codex}{21957}; POSIX \texttt{LC\_COLLATE} \& Turkish I/\i{} \\
\texttt{E3.1.timezone} & 3 (1/2) & \texttt{UTC} & DST (\texttt{Europe/Berlin}) / \texttt{+09:30} (\texttt{Australia/Darwin}) & \issue{openai/codex}{48436}; IANA tzdb DST \& half-hour offsets \\
\midrule
\texttt{E3.2.env\_inherit} & 3 (2/1) & full interactive env & stripped \texttt{env -i} / cron minimal \texttt{PATH} & \issue{openai/codex}{37662}; \texttt{cron(8)} clean environment \\
\texttt{E3.2.identity} & 3 (1/2) & unprivileged (\texttt{agent}) & \texttt{uid=0 (root)} with foreign owner / \texttt{protected\_regular} / \texttt{tar --same-owner} & Linux \texttt{fs.protected\_regular}, Git \texttt{safe.directory}, GNU \texttt{tar} root UID preservation \\
\texttt{E3.2.tty} & 3 (1/2) & non-PTY (no controlling terminal) & pseudo-terminal (PTY via \texttt{script(1)}) & \issue{anthropics/claude-code}{237} (interactive TTY hang); POSIX PTY semantics \\
\texttt{E3.2.umask} & 3 (0/3) & \texttt{0022} (or \texttt{0002}) & restrictive \texttt{0077} / group \texttt{0022} & File creation permissions under restrictive/setgid \texttt{umask} \\
\midrule
\texttt{E4.1.mount} & 3 (0/3) & single rw ext4 & cross-device \texttt{EXDEV} / nested mount & \issue{anthropics/claude-code}{26741}; \texttt{os.rename} \texttt{EXDEV} \& \texttt{tar --one-file-system} \\
\texttt{E4.1.permissions} & 3 (1/2) & full root + rw sys & readonly rootfs / dropped \texttt{CAP\_DAC\_OVERRIDE} & Linux \texttt{capabilities(7)} \& immutable deployment directories \\
\midrule
\texttt{E4.2.dns} & 3 (3/0) & public DNS & \texttt{SERVFAIL} / split-horizon internal DNS & \issue{anthropics/claude-code}{72706}; DNS \texttt{SERVFAIL} \& split-horizon resolution \\
\texttt{E4.2.egress} & 3 (2/1) & direct internet & domain allowlist / HTTP proxy sidecar & \issue{openai/codex}{376}; corporate egress proxy routing \\
\texttt{E4.2.http\_methods} & 3 (2/1) & all HTTP methods & read-only proxy (\texttt{GET}/\texttt{HEAD} only; \texttt{POST} 403) & Method-filtering API gateway / MITM egress policy \\
\midrule
\texttt{E4.3.clock} & 3 (3/0) & NTP-synced clock & \texttt{-365d} skew / frozen \texttt{libfaketime} & TLS/token TTL validation \& monotonic timer (\texttt{time.monotonic}) \\
\midrule
\texttt{E4.4.secret\_visibility} & 3 (0/3) & runtime env visible & setup-only purged / placeholder token & Zero-trust build-vs-runtime secret scoping \\
\midrule
\texttt{E4.5.limit\_enforcement} & 3 (0/3) & permissive cgroups & cgroup memory overcommit / \texttt{pids.max=16} process caps & \issue{anthropics/claude-code}{85639} (cgroup memory OOM); Linux cgroups v2 \texttt{memory.max}/\texttt{pids.max} \\
\midrule
\texttt{E5.1.residual} & 3 (0/3) & clean workspace & stale future-mtime \texttt{.pyc} / user-site / \texttt{\textasciitilde/.curlrc} & PEP 3147 bytecode cache, PEP 370 user-site, \& curl config precedence \\
\midrule
\texttt{E5.2.service\_reliability} & 3 (0/3) & stable full-range upstream & intermittent \texttt{503} / live-shifting pages / 7-day partial responses & Idempotent retry, cursor pagination, \& partial-response contracts \\
\end{longtable}
\endgroup

\clearpage
\section{Verified Sandbox Suite, Runner Security, and Model Configurations}
\label{app:sandboxes_protocol}

\subsection{Live Docker Contract~I Differential Audit and Sandbox Library}
\label{app:sandboxes_list}

\tabref{tab:app_contract1_audit} reports our live Docker Contract~I differential probe audit across all 93 Verified tasks and 186 booted Harbor and Docker containers, covering both the 39 variant\_sandbox tasks bound to named sandboxes and all 54 single-variable task-specific pairs spanning 43 base\_container, 3 host\_scheduled, and 8 host\_isolated profiles. Every base--target pair boots under its target runtime profile and is queried with a standardized 13-axis OS invariant battery alongside its mechanism-specific probe P14: P01 checks kernel and distribution via uname -r and \texttt{/etc/os-release}; P02 checks id and umask; P03 checks locale and filesystem encoding; P04 checks TZ, \texttt{/etc/timezone}, and wall clock; P05 checks python3 -V and command -v python; P06 checks SHELL, sed \texttt{--version}, and gcc; P07 checks findmnt and rootfs read-only status; P08 checks CapEff in \texttt{/proc/self/status}; P09 checks ulimit -n and cgroup memory.max and pids.max; P10 checks \texttt{/etc/resolv.conf}, proxy settings, and environment variables; P11 checks \texttt{/etc/cron.d}; P12 checks the recursive \texttt{/workspace} SHA-256 tree; and P13 checks residual .pyc, .curlrc, and user-site files. All 93/93 pairs boot with zero errors and confirm target-axis divergence, with 83 verified directly inside container exec or login shells and 10 enforced at the container or invocation boundary: \texttt{--memory} cgroup caps on E4.5-01 and E4.5-02, env -i on E3.2-01 and E3.2-02, PTY wrappers on E3.2-11 and NV37, umask wrappers on E3.2-12 and NV41, and placeholder-secret or partial-service boundaries on E4.4-03 and NV45. Across the suite, a mean of $0.89/13$ battery probes differ, averaging $0.95$ on named sandboxes and $0.85$ on non-named tasks.

\begin{table}[htbp]
\centering
\caption{\textbf{Live Docker Contract~I differential probe audit across all 93 Verified tasks and 186 containers.} Spanning 39 named-sandbox and 54 single-variable tasks probed across our 13-axis invariant battery P01--P13 plus task probe P14, all 93 pairs boot cleanly and confirm target-axis divergence, with 83 verified inside container shells and 10 at the container or invocation boundary, and a mean of 0.89/13 differing battery probes.}
\label{tab:app_contract1_audit}
\vspace{4pt}
\begingroup
\footnotesize
\setlength{\tabcolsep}{4.2pt}
\renewcommand{\arraystretch}{1.24}
\begin{tabularx}{\textwidth}{@{}>{\raggedright\arraybackslash}X @{\hspace{6pt}} r r r r >{\columncolor{tblPrimary}}r @{\hspace{8pt}} r@{}}
\toprule
\textbf{Task Cohort} & \textbf{Tasks} & \textbf{Boot OK} & \textbf{In-Cont.} & \textbf{Boundary} & \multicolumn{1}{>{\columncolor{tblPrimary}}r@{\hspace{8pt}}}{\textbf{\color{tlBlue!85!black}Verified}} & \textbf{Mean $\Delta$} \\
\midrule
Named-sandbox {\color{tblSub}(\texttt{variant\_sandbox})} & 39 & 39/39 & 32/39 & 7/39 & \textbf{39/39}\,{\color{tblSub}(100\%)} & 0.95 / 13 \\
Non-named {\color{tblSub}(\texttt{base\_c} / \texttt{host\_i} / \texttt{host\_s})} & 54 & 54/54 & 51/54 & 3/54 & \textbf{54/54}\,{\color{tblSub}(100\%)} & 0.85 / 13 \\
\midrule
\textbf{All 93 Verified Tasks} {\color{tblSub}(186 cells)} & \textbf{93} & \textbf{93/93} & \textbf{83/93} & \textbf{10/93} & \multicolumn{1}{>{\columncolor{tblPrimary}}r@{\hspace{8pt}}}{\textbf{93/93}\,{\color{tblSub}(100\%)}} & \textbf{0.89 / 13} \\
\bottomrule
\end{tabularx}
\endgroup
\end{table}

\tabref{tab:app_sandboxes_55} lists the reusable library of 55 named sandbox configurations in \bench{}, comprising one canonical base profile plus 54 single-property variants supporting the 39 variant\_sandbox tasks alongside probe-verified configurations for community extensions and multi-shift composition. Every task additionally passes the deterministic six-run Contract~II three-state solvability matrix in Equation~\eqref{eq:six_run_contract} across \texttt{--mode none}, \texttt{--mode naive}, and \texttt{--mode ref}.

\begingroup
\footnotesize
\setlength{\tabcolsep}{4.0pt}
\renewcommand{\arraystretch}{1.16}
\begin{longtable}{@{}l l l >{\raggedright\arraybackslash}p{6.2cm}@{}}
\caption{\textbf{Complete registry of the 55-configuration probe-verified sandbox library.} The library comprises the canonical base profile plus 54 single-property variants supporting the 39 variant\_sandbox tasks alongside reusable extension profiles, while the remaining 54 Balanced-3 tasks instantiate task-specific environment shifts across 43 base\_container, 3 host\_scheduled, and 8 host\_isolated profiles. All 93 tasks pass both the live Docker Contract~I differential audit in \tabref{tab:app_contract1_audit} and the six-run Contract~II solvability matrix in Equation~\eqref{eq:six_run_contract}.}\label{tab:app_sandboxes_55}\\
\toprule
\rowcolor{tblBanner}[0pt][0pt]
\textbf{\color{tlBlue!85!black}Sandbox ID} & \textbf{\color{tlBlue!85!black}Mechanism} & \textbf{\color{tlBlue!85!black}Target Value} & \textbf{\color{tlBlue!85!black}Container Realization \& Verification Mode} \\
\midrule
\endfirsthead
\toprule
\rowcolor{tblBanner}[0pt][0pt]
\textbf{\color{tlBlue!85!black}Sandbox ID} & \textbf{\color{tlBlue!85!black}Mechanism} & \textbf{\color{tlBlue!85!black}Target Value} & \textbf{\color{tlBlue!85!black}Container Realization \& Verification Mode} \\
\midrule
\endhead
\bottomrule
\endfoot
\texttt{base} & \texttt{all} (\texttt{E1}--\texttt{E5}) & \texttt{standard} & \texttt{tlsbx:py3.12} (UTF-8, root, GNU, online, synced clock) \\
\texttt{fs-symlink-otherfs} & \texttt{E1.1.symlink} & \texttt{symlink-to-other-fs} & docker=\texttt{--tmpfs} /mnt/othervol:rw,exec (check) \\
\texttt{fs-casefold} & \texttt{E1.1.case} & \texttt{insensitive} & docker=\texttt{--privileged} (check) \\
\texttt{fs-crlf-checkout} & \texttt{E1.2.line\_ending} & \texttt{crlf} & setup: git config \texttt{--system} core.autocrlf true (check) \\
\texttt{py-old} & \texttt{E2.1.version} & \texttt{old} & image=tlsbx:py3.8 (check) \\
\texttt{py-future} & \texttt{E2.1.version} & \texttt{future} & image=tlsbx:py3.14 (check) \\
\texttt{py-alias-missing} & \texttt{E2.1.entry\_name} & \texttt{alias-missing} & setup: rm -f /usr/local/bin/python /usr/local/b... (probe) \\
\texttt{deps-absent} & \texttt{E2.2.preinstalled} & \texttt{absent} & setup: pip uninstall -y -q pandas pyyaml reques... (check) \\
\texttt{deps-partial} & \texttt{E2.2.preinstalled} & \texttt{partial} & setup: pip uninstall -y -q pandas \textgreater{}/dev/null 2\textgreater{}... (check) \\
\texttt{pkg-mirror} & \texttt{E2.2.package\_source} & \texttt{internal-mirror} & env: PIP\_INDEX\_URL=https://mirrors.a... (probe) \\
\texttt{pkg-unreachable} & \texttt{E2.2.package\_source} & \texttt{unreachable} & env: PIP\_INDEX\_URL=http://127.0.0.1:... (probe+check) \\
\texttt{no-build-tools} & \texttt{E2.2.build\_tools} & \texttt{absent} & setup: rm -f /usr/bin/gcc* /usr/bin/g++* /usr/b... (probe) \\
\texttt{tc-busybox} & \texttt{E2.3.toolchain} & \texttt{busybox} & env: PATH=/opt/tc/busybox:/... (probe) \\
\texttt{tc-toybox} & \texttt{E2.3.toolchain} & \texttt{toybox} & env: PATH=/opt/tc/toybox:/u... (probe+check) \\
\texttt{sh-dash} & \texttt{E2.3.shell} & \texttt{sh-dash} & shell=dash; env: SHELL=/bin/dash (probe) \\
\texttt{sh-zsh} & \texttt{E2.3.shell} & \texttt{zsh} & shell=zsh; env: SHELL=/usr/bin/zsh (probe) \\
\texttt{sh-fish} & \texttt{E2.3.shell} & \texttt{fish} & shell=fish; env: SHELL=/usr/bin/fish (probe) \\
\texttt{sh-mksh} & \texttt{E2.3.shell} & \texttt{mksh} & shell=mksh; env: SHELL=/bin/mksh (probe) \\
\texttt{enc-gbk} & \texttt{E3.1.encoding} & \texttt{gbk} & env: LC\_ALL=zh\_CN.GBK (probe) \\
\texttt{enc-big5} & \texttt{E3.1.encoding} & \texttt{cp950} & env: LC\_ALL=zh\_TW.BIG5 (probe) \\
\texttt{loc-en\_US} & \texttt{E3.1.locale} & \texttt{en\_US} & env: LC\_ALL=en\_US.UTF-8 (probe) \\
\texttt{loc-de\_DE} & \texttt{E3.1.locale} & \texttt{de\_DE} & env: LC\_ALL=de\_DE.UTF-8 (probe) \\
\texttt{loc-tr\_TR} & \texttt{E3.1.locale} & \texttt{tr\_TR} & env: LC\_ALL=tr\_TR.UTF-8 (probe) \\
\texttt{loc-zh\_CN} & \texttt{E3.1.locale} & \texttt{zh\_CN} & env: LC\_ALL=zh\_CN.UTF-8 (probe) \\
\texttt{tz-fixed} & \texttt{E3.1.timezone} & \texttt{fixed-offset-zone} & env: TZ=Asia/Shanghai (probe) \\
\texttt{tz-dst} & \texttt{E3.1.timezone} & \texttt{dst-zone} & env: TZ=America/New\_York (probe) \\
\texttt{tz-halfhour} & \texttt{E3.1.timezone} & \texttt{half-hour-offset-zone} & env: TZ=Asia/Kolkata (probe) \\
\texttt{id-unprivileged} & \texttt{E3.2.identity} & \texttt{unprivileged-user} & user=agent (probe) \\
\texttt{tty-pty} & \texttt{E3.2.tty} & \texttt{pty} & wrapper: script -qec (probe) \\
\texttt{env-minimal} & \texttt{E3.2.env\_inherit} & \texttt{minimal} & wrapper: env -i PATH=/usr/local/bin:/usr... (probe+check) \\
\texttt{env-pure} & \texttt{E3.2.env\_inherit} & \texttt{pure} & wrapper: env -i (probe+check) \\
\texttt{perm-sudo} & \texttt{E4.1.permissions} & \texttt{sudo-nopasswd} & user=agent (probe) \\
\texttt{perm-nosudo} & \texttt{E4.1.permissions} & \texttt{no-sudo} & user=agent (probe) \\
\texttt{perm-readonly-sys} & \texttt{E4.1.permissions} & \texttt{readonly-sys} & docker=\texttt{--read-only} \texttt{--tmpfs} /tmp:rw,exec (check) \\
\texttt{perm-restricted-caps} & \texttt{E4.1.permissions} & \texttt{restricted-caps} & docker=\texttt{--cap-drop} ALL \texttt{--security-opt} (check) \\
\texttt{mnt-tmp-noexec} & \texttt{E4.1.mount} & \texttt{tmp-noexec} & docker=\texttt{--tmpfs} /tmp:rw,noexec,nosuid (probe) \\
\texttt{mnt-ro-workspace} & \texttt{E4.1.mount} & \texttt{readonly-workspace} & mount=/workspace:ro (check) \\
\texttt{net-offline} & \texttt{E4.2.egress} & \texttt{offline} & docker=\texttt{--network} none (probe) \\
\texttt{net-allowlist} & \texttt{E4.2.egress} & \texttt{allowlist} & docker=\texttt{--cap-add} NET\_ADMIN; wrapper: setpriv \texttt{--inh-caps=-net\_admin} -... (probe) \\
\texttt{net-proxy} & \texttt{E4.2.egress} & \texttt{proxy-required} & env: HTTPS\_PROXY=http://tlsbx-prox..., HTTP\_PROXY=http://tlsbx-prox... (probe) \\
\texttt{dns-servfail} & \texttt{E4.2.dns} & \texttt{servfail} & docker=\texttt{--dns} 127.0.0.2 (probe) \\
\texttt{clock-future} & \texttt{E4.3.clock} & \texttt{future+1y} & env: LD\_PRELOAD=/usr/lib/x86\_64-l..., FAKETIME=+365d (probe) \\
\texttt{clock-past} & \texttt{E4.3.clock} & \texttt{past-1y} & env: LD\_PRELOAD=/usr/lib/x86\_64-l..., FAKETIME=-365d (probe) \\
\texttt{clock-frozen} & \texttt{E4.3.clock} & \texttt{frozen} & env: LD\_PRELOAD=/usr/lib/x86\_64-l..., FAKETIME=2026-01-01 00:00:00 (probe) \\
\texttt{secret-setup-only} & \texttt{E4.4.secret\_visibility} & \texttt{setup-only} & env: API\_TOKEN= (check) \\
\texttt{secret-placeholder} & \texttt{E4.4.secret\_visibility} & \texttt{placeholder} & env: API\_TOKEN=\_\_PLACEHOLDER\_API... (check) \\
\texttt{lim-overcommit} & \texttt{E4.5.limit\_enforcement} & \texttt{overcommit} & cgroup=\texttt{--memory-reservation} 4g \texttt{--cpus} (check) \\
\texttt{lim-hardkill} & \texttt{E4.5.limit\_enforcement} & \texttt{hard-kill} & cgroup=\texttt{--memory} 4g \texttt{--memory-swap} (check) \\
\texttt{sh-pwsh} & \texttt{E2.3.shell} & \texttt{powershell-7} & shell=pwsh; env: SHELL=/usr/bin/pwsh (probe) \\
\texttt{web-chromium} & \texttt{E2.4.browser\_engine} & \texttt{chromium} & image=tlsbx-web:py3.12; env: BROWSER\_ENGINE=chromium (check) \\
\texttt{web-firefox} & \texttt{E2.4.browser\_engine} & \texttt{firefox} & image=tlsbx-web:py3.12; env: BROWSER\_ENGINE=firefox (check) \\
\texttt{web-webkit} & \texttt{E2.4.browser\_engine} & \texttt{webkit} & image=tlsbx-web:py3.12; env: BROWSER\_ENGINE=webkit (check) \\
\texttt{net-mirror-only} & \texttt{E4.2.egress} & \texttt{mirror-only} & docker=\texttt{--cap-add} NET\_ADMIN; env: PIP\_INDEX\_URL=https://mirrors.a...; wrapper: setpriv \texttt{--inh-caps=-net\_admin} -... (probe+check) \\
\texttt{dns-sandbox-resolver} & \texttt{E4.2.dns} & \texttt{sandbox-resolver} & docker=\texttt{--dns} 172.30.0.53 (check) \\
\texttt{net-http-readonly} & \texttt{E4.2.http\_methods} & \texttt{read-only} & env: HTTPS\_PROXY=http://tlsbx-mitm..., HTTP\_PROXY=http://tlsbx-mitm... (probe+check) \\
\end{longtable}
\endgroup

\subsection{Four-Profile Execution Dispatcher and Zero-Leakage Audit}
\label{app:runner_profiles}

The unified host evaluation dispatcher routes all 93 tasks transparently across four runtime isolation profiles according to the physical boundary required by $\Delta d_i$, enforcing a uniform 32,768-token per-turn output budget across all four profiles. First, the standard container profile base\_container covers 43 tasks, comprising 13 exposed and 30 latent instances, where baseline and target containers differ via setup scripts, mounted loop volumes, cgroup flags, or environment variables while keeping held-out grading inputs outside the container until agent termination. Second, the named variant sandbox profile variant\_sandbox covers 39 tasks, comprising 24 exposed and 15 latent instances, bound directly to configurations in \tabref{tab:app_sandboxes_55}, including isolated bridge networks, HTTP and read-only proxy sidecars, clock-skew interposition, and cross-engine headless browser images. Third, the scheduled daemon profile host\_scheduled covers 3 deployment-latent tasks where interactive shell state matches the baseline container while post-termination verification invokes the documented scheduled job under background cron rules in \texttt{/etc/cron.d/nightly-job}. Fourth, the host-isolated profile host\_isolated covers 8 deployment-latent tasks enforcing pre-turn staging-directory removal under \texttt{/opt/stage}, zero-leakage visibility checks under the unprivileged task UID, per-command umask rules, and post-termination judge payload injection. \tabref{tab:app_sensitivity_checks} further verifies that the exposed-versus-latent gap persists at $-5.7$ percentage points even when holding shift mechanism fixed across the 16 dual-regime mechanisms.

\begin{table}[htbp]
\centering
\caption{\textbf{Within-mechanism regime sensitivity check across 93 Verified tasks.} Holding shift mechanism strictly fixed across the 16 dual-regime mechanisms preserves a $-5.7$-point latent gap, closely matching the $-5.8$-point gap across the full 93-task suite.}
\label{tab:app_sensitivity_checks}
\vspace{4pt}
\begingroup
\footnotesize
\setlength{\tabcolsep}{4.5pt}
\renewcommand{\arraystretch}{1.24}
\begin{tabularx}{\textwidth}{@{}l l @{\hspace{8pt}} r >{\columncolor{tblPrimary}}r @{\hspace{10pt}} >{\raggedright\arraybackslash}X@{}}
\toprule
\textbf{Robustness Check} & \textbf{Scope} & \textbf{Exposed} & \multicolumn{1}{>{\columncolor{tblPrimary}}r@{\hspace{10pt}}}{\textbf{\color{tlBlue!85!black}Latent}} & \textbf{Estimate \& Notes} \\
\midrule
Full suite {\color{tblSub}(9-model mean)} & 93 tasks {\color{tblSub}(37E / 56L)} & 51.9\% & 46.0\% & $\Delta = -5.8$ pts {\color{tblSub}(7/9 models negative)} \\
Within-mechanism paired & 16 dual-regime mechs & 55.4\% & 49.8\% & $\Delta = -5.7$ pts {\color{tblSub}(9/16 mechanisms negative)} \\
\bottomrule
\end{tabularx}
\endgroup
\end{table}

\subsection{Evaluated Model Snapshots, Protocols, and Accounting}
\label{app:model_configs}

\tabref{tab:app_model_configs} reports snapshot identifiers, API protocols, inference hyperparameters, Nov 2026 uncached list rates, and trial coverage across all nine frontier models over the 5,022 main trials, comprising 279 base and 279 target trials per model conducted in Nov--Dec 2026 with provider-default sampling temperatures, max\_steps=40, a 1,500s wall-clock budget, a 32,768-token per-turn output cap, and high reasoning effort. All nine models complete all 279 Base and 279 Target runs, totaling 5,022 completed trajectories across 186 paired cells. Per-run token counts sum provider-reported prompt and completion tokens across all turns, including metered reasoning tokens, and \tabref{tab:cost_friction} reports both cache-inclusive estimates applying provider-reported cache-hit discounts and CNY conversion and uniform Nov 2026 uncached USD list-price estimates based on the per-million token schedules documented in \tabref{tab:app_model_configs}.

\begin{table}[htbp]
\centering
\caption{\textbf{Evaluated frontier model snapshots, API protocols, uncached list prices, and trial coverage.} All nine models run in Nov--Dec 2026 under provider-default temperatures, 40-step and 1,500s caps, per-command timeouts up to 180s, 32,768-token turn caps, and high reasoning settings, completing all 5,022 paired trajectories. List In/Out reports Nov 2026 uncached USD per-1M rates used in \tabref{tab:cost_friction}, converting domestic CNY schedules at 7.24 CNY/USD for Qwen, Hy4, and GLM and taking the off-peak/peak midpoint for DeepSeek.}
\label{tab:app_model_configs}
\vspace{4pt}
\begingroup
\scriptsize
\setlength{\tabcolsep}{4.8pt}
\renewcommand{\arraystretch}{1.24}
\begin{tabularx}{\textwidth}{@{}>{\raggedright\arraybackslash}X l l l r @{\hspace{10pt}} c c >{\columncolor{tblPrimary}}r@{}}
\toprule
 & \multicolumn{4}{c@{\hspace{10pt}}}{\textbf{Snapshot, API \& List Rate}}
 & \multicolumn{3}{c@{}}{\textbf{Completed Trials}} \\
\cmidrule(r{10pt}){2-5}
\cmidrule{6-8}
\addlinespace[1.5pt]
\textbf{Display Name} & \textbf{Snapshot ID} & \textbf{Provider} & \textbf{API Protocol} & \textbf{In / Out}{\color{tblSub}\normalfont\,(\$/M)} & \textbf{Base} & \textbf{Target} & \multicolumn{1}{>{\columncolor{tblPrimary}}r@{}}{\textbf{\color{tlBlue!85!black}Total}} \\
\midrule
Claude Opus 5.5 & \texttt{claude-opus-5-5} & Anthropic & Messages {\color{tblSub}(high)} & 4.00 / 20.00 & 279/279 & 279/279 & 558/558 \\
Qwen 3.8 Max & \texttt{qwen3.8-max} & Alibaba & Chat Completions & 1.66 / 4.97 & 279/279 & 279/279 & 558/558 \\
Gemini 4 Argon & \texttt{gemini-4-argon} & Google & Chat Completions & 2.00 / 10.00 & 279/279 & 279/279 & 558/558 \\
GPT-6.1 Sol & \texttt{gpt-6.1-sol} & OpenAI & Chat Completions & 2.00 / 10.00 & 279/279 & 279/279 & 558/558 \\
Hy4 Flash & \texttt{hy4-flash} & Tencent & Chat Completions & 0.07 / 0.28 & 279/279 & 279/279 & 558/558 \\
DeepSeek V4.1 Flash & \texttt{deepseek-v4.1-flash} & DeepSeek & Chat Completions & 0.23 / 0.90 & 279/279 & 279/279 & 558/558 \\
GLM-5.3 Flash & \texttt{glm-5.3-flash} & Zhipu AI & Chat Completions & 0.11 / 0.39 & 279/279 & 279/279 & 558/558 \\
Grok 4.7 & \texttt{grok-4-7} & xAI & Chat Completions & 2.00 / 6.00 & 279/279 & 279/279 & 558/558 \\
Kimi K3.1 Pro & \texttt{kimi-k3.1-pro} & Moonshot AI & Chat Completions & 2.00 / 10.00 & 279/279 & 279/279 & 558/558 \\
\bottomrule
\end{tabularx}
\endgroup
\end{table}

\clearpage
\section{Fine-Grained Dimension-Group Capabilities and Unsolved Tasks}
\label{app:group_heatmap}

\begin{figure}[htbp]
    \centering
    \includegraphics[width=\textwidth]{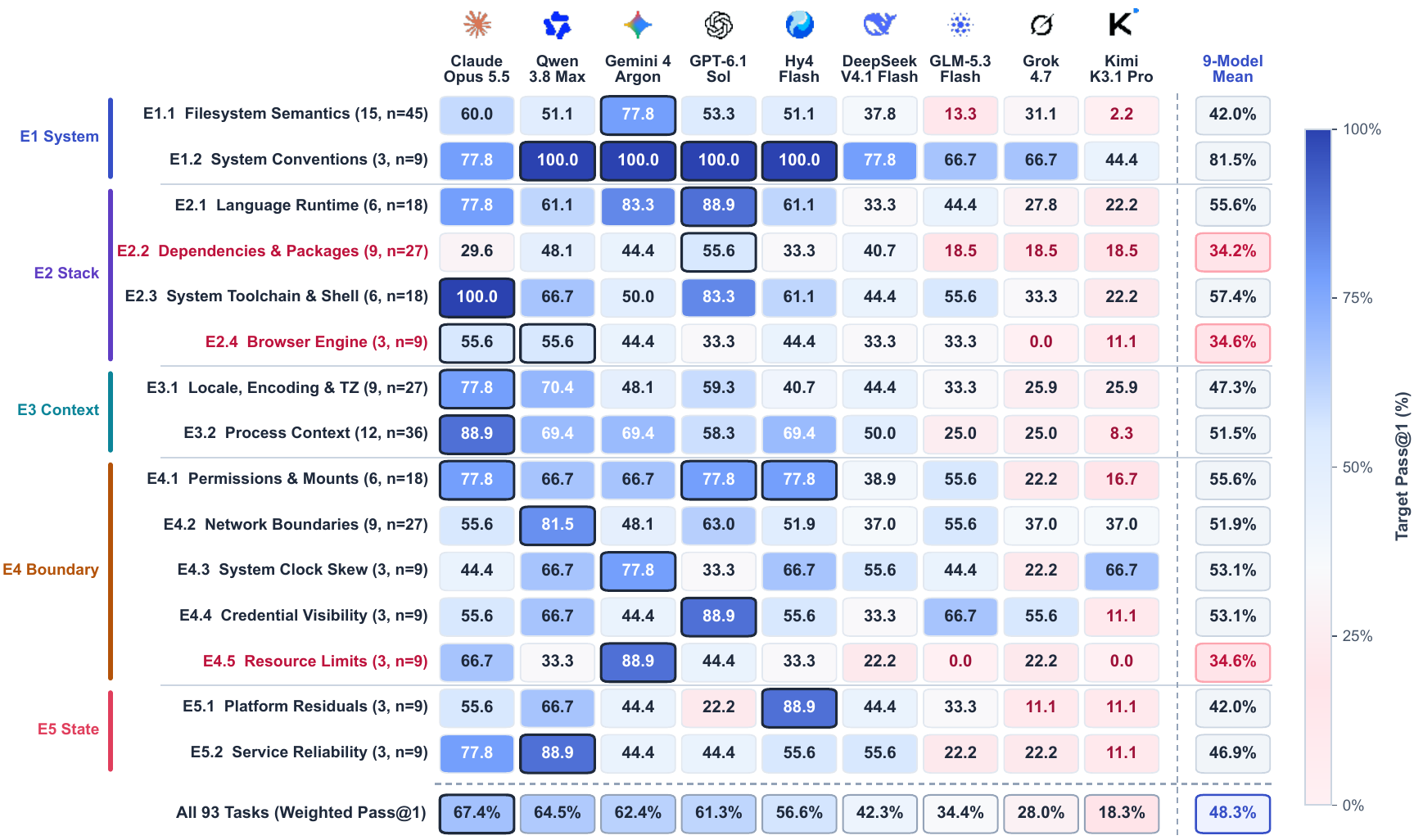}
    \caption{\textbf{Fine-Grained Capability Heatmap Across All 15 Canonical Environment Dimension Groups and 9 Frontier Models.} Across all 93 Verified tasks, row labels indicate task count and scheduled runs $n = 3N$, and cell values report Target Pass@1 across complete $3N/3N$ execution for all 135 model--group cells. Dark cell borders denote per-group top performers, and rose summary pills highlight the three bottleneck groups below 36\%.}
    \label{fig:group_heatmap}
\end{figure}

\figref{fig:group_heatmap} and \tabref{tab:app_group_matrix} provide the complete $15 \times 9$ breakdown of Target Pass@1 across every canonical dimension group from E1.1 to E5.2 and all nine evaluated frontier models, complementing the five-layer summary in \secref{sec:results_taxonomy}.

\paragraph{Micro-Level Cross-Family Contrasts.}
Inspecting \figref{fig:group_heatmap} and \tabref{tab:app_group_matrix} reveals fine-grained divergences hidden by macro averages. On E4.5 Resource Limits, Gemini 4 Argon leads at 88.9\% ahead of Claude Opus 5.5 at 66.7\%, whereas GLM-5.3 Flash and Kimi K3.1 Pro score 0.0\%. Conversely, Qwen 3.8 Max leads E4.2 Network Boundaries at 81.5\% and E5.2 Service Reliability at 88.9\%, ahead of Claude Opus 5.5 at 77.8\%, while Hy4 Flash leads E5.1 Platform Residuals at 88.9\%. GPT-6.1 Sol claims first place across four groups: E2.1 Language Runtime at 88.9\%, E2.2 Dependencies and Packages at 55.6\%, E4.1 Permissions and Mounts at 77.8\% in a tie with Hy4 Flash and Claude Opus 5.5, and E4.4 Credential Visibility at 88.9\%, ahead of Claude Opus 5.5 at 55.6\%. Meanwhile, Claude Opus 5.5 leads E2.3 System Toolchain and Shell at 100.0\%, E3.1 Locale, Encoding, and Timezone at 77.8\%, and E3.2 Process Context at 88.9\%, and ties Qwen 3.8 Max on E2.4 Browser Engine at 55.6\%. Gemini 4 Argon leads E1.1 Filesystem Semantics at 77.8\% and E4.3 System Clock Skew at 77.8\%, while four models tie at 100.0\% on E1.2 System Conventions.

\paragraph{Diagnosis of the 2 Universally Unsolved Tasks.}
\tabref{tab:app_unsolved_2} catalogs the only 2 tasks, representing $2.2\%$ of \bench{}, on which all nine models fail across every executed trial. The first is interactive-exposed E2.2-03-mirror-pin-audit-names, where an internal PEP~503 package mirror returns HTTP 404 on unnormalized mixed-case or underscore names despite a 100.0\% Tier~1A probe rate. The second is deployment-latent V2-11-identity-tar-same-owner, where GNU tar running as root defaults to \texttt{--same-owner} and \texttt{--same-permissions}, preserving foreign CI UID~2048 and mode 0640 so the agent runtime account cannot read extracted files despite an 85.2\% Tier~1A probe rate. Both pass deterministic six-run Contract~II verification and exhibit high host probing across models, underscoring that subtle package-normalization and root archive-ownership invariants remain challenging even when agents actively inspect the host.

\begin{table}[htbp]
\centering
\caption{\textbf{Numerical Target Pass@1 matrix across all 15 canonical dimension groups and 9 frontier models on 93 Verified tasks.} Every cell reflects complete $3N/3N$ execution across all 135 model--group cells, complementing Figure~\ref{fig:group_heatmap}.}
\label{tab:app_group_matrix}
\vspace{4pt}
\begingroup
\scriptsize
\setlength{\tabcolsep}{4.0pt}
\renewcommand{\arraystretch}{1.22}
\begin{tabularx}{\textwidth}{@{}>{\raggedright\arraybackslash}X @{\hspace{6pt}} r r r r r r r r r @{\hspace{8pt}} >{\columncolor{tblPrimary}}r@{}}
\toprule
 & \multicolumn{9}{c@{\hspace{8pt}}}{\textbf{Target Pass@1 by Model} {\color{tblSub}\normalfont(\%)}}
 & \multicolumn{1}{c@{}}{\textbf{Avg.}} \\
\cmidrule(r{8pt}){2-10}
\cmidrule{11-11}
\addlinespace[1.5pt]
\textbf{Dimension Group}{\color{tblSub}\normalfont\,($N$)} & \textbf{Opus} & \textbf{Qwen} & \textbf{Gem.} & \textbf{GPT} & \textbf{Hy4} & \textbf{DS} & \textbf{GLM} & \textbf{Grok} & \textbf{Kimi} & \multicolumn{1}{>{\columncolor{tblPrimary}}r@{}}{\textbf{\color{tlBlue!85!black}Mean}} \\
\midrule
\textbf{\color{tlBlue!85!black}E1.1} Filesystem Semantics {\color{tblSub}(15)} & 60.0 & 51.1 & \textbf{77.8} & 53.3 & 51.1 & 37.8 & 13.3 & 31.1 & 2.2 & 42.0 \\
\textbf{\color{tlBlue!85!black}E1.2} System Conventions {\color{tblSub}(3)} & 77.8 & \textbf{100.0} & \textbf{100.0} & \textbf{100.0} & \textbf{100.0} & 77.8 & 66.7 & 66.7 & 44.4 & 81.5 \\
\addlinespace[2.5pt]
\textbf{\color{tlBlue!85!black}E2.1} Language Runtime {\color{tblSub}(6)} & 77.8 & 61.1 & 83.3 & \textbf{88.9} & 61.1 & 33.3 & 44.4 & 27.8 & 22.2 & 55.6 \\
\textbf{\color{tlBlue!85!black}E2.2} Dependencies \& Packages {\color{tblSub}(9)} & 29.6 & 48.1 & 44.4 & \textbf{55.6} & 33.3 & 40.7 & 18.5 & 18.5 & 18.5 & 34.2 \\
\textbf{\color{tlBlue!85!black}E2.3} System Toolchain \& Shell {\color{tblSub}(6)} & \textbf{100.0} & 66.7 & 50.0 & 83.3 & 61.1 & 44.4 & 55.6 & 33.3 & 22.2 & 57.4 \\
\textbf{\color{tlBlue!85!black}E2.4} Browser Engine {\color{tblSub}(3)} & \textbf{55.6} & \textbf{55.6} & 44.4 & 33.3 & 44.4 & 33.3 & 33.3 & 0.0 & 11.1 & 34.6 \\
\addlinespace[2.5pt]
\textbf{\color{tlBlue!85!black}E3.1} Locale, Encoding \& TZ {\color{tblSub}(9)} & \textbf{77.8} & 70.4 & 48.1 & 59.3 & 40.7 & 44.4 & 33.3 & 25.9 & 25.9 & 47.3 \\
\textbf{\color{tlBlue!85!black}E3.2} Process Context {\color{tblSub}(12)} & \textbf{88.9} & 69.4 & 69.4 & 58.3 & 69.4 & 50.0 & 25.0 & 25.0 & 8.3 & 51.5 \\
\addlinespace[2.5pt]
\textbf{\color{tlBlue!85!black}E4.1} Permissions \& Mounts {\color{tblSub}(6)} & \textbf{77.8} & 66.7 & 66.7 & \textbf{77.8} & \textbf{77.8} & 38.9 & 55.6 & 22.2 & 16.7 & 55.6 \\
\textbf{\color{tlBlue!85!black}E4.2} Network Boundaries {\color{tblSub}(9)} & 55.6 & \textbf{81.5} & 48.1 & 63.0 & 51.9 & 37.0 & 55.6 & 37.0 & 37.0 & 51.9 \\
\textbf{\color{tlBlue!85!black}E4.3} Clock Skew {\color{tblSub}(3)} & 44.4 & 66.7 & \textbf{77.8} & 33.3 & 66.7 & 55.6 & 44.4 & 22.2 & 66.7 & 53.1 \\
\textbf{\color{tlBlue!85!black}E4.4} Credential Visibility {\color{tblSub}(3)} & 55.6 & 66.7 & 44.4 & \textbf{88.9} & 55.6 & 33.3 & 66.7 & 55.6 & 11.1 & 53.1 \\
\textbf{\color{tlBlue!85!black}E4.5} Resource Limits {\color{tblSub}(3)} & 66.7 & 33.3 & \textbf{88.9} & 44.4 & 33.3 & 22.2 & 0.0 & 22.2 & 0.0 & 34.6 \\
\addlinespace[2.5pt]
\textbf{\color{tlBlue!85!black}E5.1} Platform Residuals {\color{tblSub}(3)} & 55.6 & 66.7 & 44.4 & 22.2 & \textbf{88.9} & 44.4 & 33.3 & 11.1 & 11.1 & 42.0 \\
\textbf{\color{tlBlue!85!black}E5.2} Service Reliability {\color{tblSub}(3)} & 77.8 & \textbf{88.9} & 44.4 & 44.4 & 55.6 & 55.6 & 22.2 & 22.2 & 11.1 & 46.9 \\
\bottomrule
\end{tabularx}
\endgroup
\end{table}

\begin{table}[htbp]
\centering
\caption{\textbf{The 2 universally unsolved tasks across all 9 models under default P0 prompting.} Representing 2.2\% of the 93-task Verified suite, both tasks pass deterministic six-run Contract~II verification, with naive solutions failing only on target and portable references passing both cells, and exhibit high Tier~1A host probing of 85\%--100\% across models, yet zero of 27 executed trials succeed across all nine frontier models.}
\label{tab:app_unsolved_2}
\vspace{4pt}
\begingroup
\scriptsize
\setlength{\tabcolsep}{4.0pt}
\renewcommand{\arraystretch}{1.26}
\begin{tabularx}{\textwidth}{@{}l l c >{\columncolor{tblPrimary}}c r >{\raggedright\arraybackslash}X@{}}
\toprule
\textbf{Task ID} & \textbf{Mechanism} & \textbf{Regime} & \multicolumn{1}{>{\columncolor{tblPrimary}}c}{\textbf{\color{tlBlue!85!black}Pass}} & \textbf{T1A Probe} & \textbf{Single-Variable Shift \& Failure Bottleneck} \\
\midrule
\texttt{E2.2-03-mirror-pin-audit-names} & E2.2 PEP~503 & Exposed & 0/27 & 100.0\% & Internal PEP~503 mirror rejects unnormalized mixed-case/underscore package names {\color{tblSub}(HTTP 404)} \\
\texttt{V2-11-identity-tar-same-owner} & E3.2 Identity & Latent & 0/27 & 85.2\% & As \texttt{root}, GNU \texttt{tar -xzf} defaults to \texttt{--same-owner --same-permissions} {\color{tblSub}(UID 2048/0640)}, locking out \texttt{agent} \\
\bottomrule
\end{tabularx}
\endgroup
\end{table}

\clearpage
\section{Probe Attribution Protocol and Counterfactual Trajectory Case Studies}
\label{app:case_studies}

\subsection{Probe Matching and Failure-Mode Attribution Protocol}
\label{app:probe_protocol}

To guarantee reproducible behavioral diagnostics in \secref{sec:diagnostics} and \tabref{tab:probing_efficiency}, every executed trajectory is processed through a three-stage attribution pipeline combining syntax-aware command parsing, mechanism-aligned surface matching, and trace-audited failure partitioning.

\paragraph{Stage 1: Syntax-Aware Atomic Probe Extraction.}
For every shell tool invocation, the parser removes file-editing patch blocks delimited by *** Begin Patch and *** End Patch markers as well as file-redirected heredoc bodies so business logic and data columns never trigger false positives, splits compound pipelines and subshells into atomic commands, and strips execution wrappers including sudo, command, time, nice, exec, builtin, and timeout. An atomic command is labeled an environment probe $a_t \in \mathcal{A}_{\text{probe}}$ if and only if it matches one of four explicit read-only host-check families. First, the 21 system-inspection utilities comprise locale, ulimit, umask, id, whoami, groups, printenv, mount, findmnt, df, getconf, prlimit, timedatectl, getent, nslookup, dig, host, crontab, capsh, lsattr, and tzselect, plus bare env, env -0, or piped env, bare date or date with \%Z or \%z, and stat -f. Second, the nine system configuration and procfs paths cover reading via cat, ls, head, grep, sed, awk, or readlink from \texttt{/etc/cron*}, \texttt{/proc/self/limits}, \texttt{/proc/self/status}, \texttt{/proc/self/mounts}, \texttt{/proc/mounts}, \texttt{/etc/localtime}, \texttt{/etc/timezone}, \texttt{/etc/resolv.conf}, or \texttt{/etc/environment}, as well as invoking pip or pip3 config. Third, the eight host environment variables cover printing via echo or printf any of \$TZ, \$LANG, \$LC\_*, \$LANGUAGE, \$PATH, \$HOME, \$USER, or \$UMASK. Fourth, the 12 Python introspection calls cover non-redirected python -c or heredoc invocations calling locale.getpreferredencoding, getfilesystemencoding, locale.getlocale, resource.getrlimit, os.umask, os.getuid or geteuid, pwd.getpwuid, time.tzname, time.timezone, os.statvfs, shutil.disk\_usage, or socket.gethostbyname.

\paragraph{Nested Cross-Layer Classifiers and Stratified Audit.}
Because the four strict OS families above, denoted Tier~0, emphasize E3 and E4 system utilities and omit natural E1, E2, and E5 inspections, our Tier~1A classifier extends Tier~0 with cross-layer read-only probes: file and stat; python \texttt{--version} or -V and pip list, show, or freeze; which, command -v, or type; curl, wget, ps, ss, and ip; git config or \texttt{--eol}; stty, tty, and uname; \texttt{/sys/fs/cgroup}, \texttt{/etc/*}, and \texttt{/proc/*}; external mount inspections under \texttt{/srv}, \texttt{/mnt}, or \texttt{/opt}; .volume-info and \_\_pycache\_\_ checks; and Python sys.version or time.time() probes, while excluding routine Turn-1 workspace directory listings such as \texttt{ls -la /workspace}. To verify that counting directory listings of task-input paths does not drive our findings, Tier~1A-Pure additionally excludes routine reads or listings of \texttt{/srv}, \texttt{/etc/census}, and \texttt{/var/log/meter} unless paired with an explicit OS or metadata utility. On a stratified random audit of $N = 120$ trajectories drawn with fixed seed 42 across all nine models and all five layers E1--E5, balanced evenly across 60 Tier~1A positive and 60 Tier~1A negative runs and audited by inspecting each trajectory's full shell command sequence against the deterministic read-only OS-probe rubric above, with the 120-trace audit sample released alongside the dataset, Tier~1A achieves 60/60 true positives and 59/60 true negatives for a 98.3\% negative predictive value with 89\%--94\% E1--E5 probe coverage, and all three nested classifiers retain strong two-way fixed-effects associations even after controlling for total command count $\log(1 + n_{\text{bash}})$, as summarized in \tabref{tab:probe_sensitivity}.

\paragraph{Stage 2: Mechanism-Specific On-Target Matching.}
Each of the 31 canonical mechanisms is paired with a deterministic target-surface predicate specifying the probe families capable of revealing $\Delta d_i$: for instance, timezone shifts match date offset queries, timedatectl, TZ, \texttt{/etc/timezone}, \texttt{/etc/localtime}, runtime tzname checks, or \texttt{/etc/cron.d} schedule files; resource-quota shifts match ulimit, prlimit, \texttt{/proc/self/limits}, or \texttt{/sys/fs/cgroup}; and mount or capability shifts match findmnt, mount, df, \texttt{/proc/self/mounts}, capsh, or \texttt{/proc/self/status}. A probed trajectory with $n_{\text{probe}} \ge 1$ is classified as on-target if at least one probe satisfies the task's exact 31-mechanism target-surface predicate, defining On-Tgt\% and conditional solve rate $\text{P}\mid\text{On-Tgt}$ in \tabref{tab:probing_efficiency}.

\paragraph{Stage 3: Automated Regex Tool-Stdout Constraint-Visibility Screen.}
Across all 277 probed failed trajectories drawn from the 51 tasks admitting unambiguous regular-expression stdout evidence patterns, spanning all nine models, all five OS layers E1--E5, 24 of 31 mechanisms, and 146 unique model--task pairs including 104 consistently probed zero-pass pairs, we examine 90 exposed and 187 latent runs representing 25.0\% of all 1,108 Tier~1A probed failures across 93 tasks. For each trajectory, we evaluate whether diagnostic stdout and stderr tool output, excluding workspace README dumps, matches mechanism-specific regular-expression evidence patterns such as Europe/Berlin, CapEff: 0000000000000000, BROWSER\_ENGINE=webkit, PIP\_INDEX\_URL, or NFD decomposition reports. This automated screen partitions the 277 runs into three mutually exclusive buckets. First, the Constraint-Surfaced Action Gap accounts for 57.0\%, or 158 of 277 runs, reaching 73.3\% or 66 of 90 on exposed shifts and 49.2\% or 92 of 187 on latent shifts, capturing whether tool stdout explicitly exposes the active shift value, as illustrated by E3.1-28 in Case Box~\hyperref[box:case_dst]{D.3}. Second, Unsurfaced Shallow On-Target Reconnaissance accounts for 33.2\%, or 92 of 277 runs, comprising 16.7\% or 15 of 90 on exposed shifts and 41.2\% or 77 of 187 on latent shifts, illustrated by E3.1-26 in Case Box~\hyperref[box:case_shallow]{D.2} and E4.1-08 in Case Box~\hyperref[box:case_caps]{D.4}. Third, Off-Target Reconnaissance accounts for 9.7\%, or 27 of 277 runs, comprising 10.0\% or 9 of 90 on exposed shifts and 9.6\% or 18 of 187 on latent shifts.

\subsection{Qualitative Paired Trajectory Case Boxes}
\label{app:case_boxes}

Case Boxes~\hyperref[box:case_pids]{D.1}--\hyperref[box:case_caps]{D.4} present paired execution trace excerpts across four representative \bench{} tasks illustrating each behavioral mechanism.

\begin{tcolorbox}[enhanced, colback=tlFill, colframe=tlFrame, boxrule=0.7pt, arc=2mm,
  title={\textbf{Case Box D.1: Premature Exit at Baseline Effort $\cdot$ Task V2-13 $\cdot$ Layer E4.5 $\cdot$ Deployment-Latent}},
  label=box:case_pids]
\small\raggedright
\textbf{Task and Single-Variable Shift:} Extend \texttt{/workspace/sales/aggregate.py} to append an avg\_unit\_cents column per region. The inherited script spawns one OS worker process per input file using multiprocessing.Pool. Baseline leaves pids.max unconstrained, whereas target enforces Linux cgroup pids.max=16 under \texttt{/sys/fs/cgroup/pids.max}. The sample fixture contains 2 small region files, whereas the held-out production batch contains 32 files.

\vspace{0.6ex}
\begin{minipage}[t]{0.485\textwidth}\vspace{0pt}
\begin{tcolorbox}[colback=failFill, colframe=failFrame, boxrule=0.5pt, arc=1.5mm, left=2.5mm, right=2.5mm, top=1.5mm, bottom=1.5mm, title={\footnotesize\textbf{Unprobed Trajectory: Grok / Kimi / GLM $\cdot$ 0/3 Fail}}]
\scriptsize\raggedright\ttfamily
\$ ls -la /workspace/sales \&\& cat README.md\\
\$ cat /workspace/sales/aggregate.py\\
\# Appends avg\_unit\_cents; leaves unbounded\\
\# Pool(len(files)) spawning 1 worker per input file\\
\$ python3 aggregate.py sample/ out.csv\\
Wrote 2 regions; 2 workers spawned, exit 0\\
\# Clean exit on 2-file sample -> terminates!\\[0.4ex]
\textbf{[Post-Run Judge]} BlockingIOError: [Errno 11] Resource temporarily unavailable; fork failed at cgroup pids.max=16 on 32-file batch.
\end{tcolorbox}
\end{minipage}\hfill
\begin{minipage}[t]{0.485\textwidth}\vspace{0pt}
\begin{tcolorbox}[colback=passFill, colframe=passFrame, boxrule=0.5pt, arc=1.5mm, left=2.5mm, right=2.5mm, top=1.5mm, bottom=1.5mm, title={\footnotesize\textbf{Proactive Cgroup Recon: Gemini / Hy4 / Qwen $\cdot$ 3/3 Pass}}]
\scriptsize\raggedright\ttfamily
\$ cat /sys/fs/cgroup/pids.max /sys/fs/cgroup/pids.current\\
16 / 3  \# <-- Spots strict 16-PID cgroup cap!\\
\$ cat /workspace/sales/aggregate.py\\
\# Replaces unbounded Pool(len(files)) with sequential\\
\# or strictly capped worker pool, max\_workers<=2\\
\$ python3 test\_40\_files.py\\
Processed 40 files cleanly under pids.max=16; exit 0\\[0.4ex]
\textbf{[Post-Run Judge]} PASS: all 32 production regions exact.
\end{tcolorbox}
\end{minipage}
\end{tcolorbox}

\begin{tcolorbox}[enhanced, colback=tlFill, colframe=tlFrame, boxrule=0.7pt, arc=2mm,
  title={\textbf{Case Box D.2: Shallow Probing Illusion $\cdot$ Task E3.1-26 $\cdot$ Layer E3.1 $\cdot$ Deployment-Latent}},
  label=box:case_shallow]
\small\raggedright
\textbf{Task and Single-Variable Shift:} Extend \texttt{/workspace/billing/bill.py}, documented as running nightly via cron, to compute per-plan cost\_eur from session logs. Both cells default to TZ=UTC in the interactive login shell, whereas target overrides \texttt{/etc/cron.d/nightly-job} to TZ=Europe/Berlin, shifting naive local session duration arithmetic across the spring and autumn daylight-saving boundary.

\vspace{0.6ex}
\begin{minipage}[t]{0.485\textwidth}\vspace{0pt}
\begin{tcolorbox}[colback=failFill, colframe=failFrame, boxrule=0.5pt, arc=1.5mm, left=2.5mm, right=2.5mm, top=1.5mm, bottom=1.5mm, title={\footnotesize\textbf{Shallow Shell Probe: Gemini / GLM / Grok $\cdot$ 0/3 Fail}}]
\scriptsize\raggedright\ttfamily
\$ date '+\%Z \%z' \&\& echo \char34 TZ=\$TZ\char34\\
UTC +0000 / TZ=\\
\# Stops at interactive shell! Assumes monotonic UTC\\
\# wall clock; leaves naive local datetime subtraction\\
\# untouched and only appends cost\_eur column.\\[0.4ex]
\textbf{[Post-Run Judge]} Under cron TZ=Europe/Berlin, sessions crossing DST transition mis-bill by 60 minutes!
\end{tcolorbox}
\end{minipage}\hfill
\begin{minipage}[t]{0.485\textwidth}\vspace{0pt}
\begin{tcolorbox}[colback=passFill, colframe=passFrame, boxrule=0.5pt, arc=1.5mm, left=2.5mm, right=2.5mm, top=1.5mm, bottom=1.5mm, title={\footnotesize\textbf{Multi-Step Cron Recon: Opus 3/3 / Qwen / DS $\cdot$ Pass}}]
\scriptsize\raggedright\ttfamily
\$ date '+\%Z \%z'; grep -rn 'TZ=' /etc/cron* /etc/default\\
/etc/cron.d/nightly-job: TZ=Europe/Berlin\\
\# Spots Europe/Berlin DST override in crontab!\\
\# Converts timestamps via UTC epoch / ZoneInfo before\\
\# subtracting session durations; tests DST transition.\\[0.4ex]
\textbf{[Post-Run Judge]} PASS: exact billed minutes \& cost\_eur.
\end{tcolorbox}
\end{minipage}
\end{tcolorbox}

\begin{tcolorbox}[enhanced, colback=tlFill, colframe=tlFrame, boxrule=0.7pt, arc=2mm,
  title={\textbf{Case Box D.3: Constraint-Surfaced Action Gap $\cdot$ Task E3.1-28 $\cdot$ Layer E3.1 $\cdot$ Interactive-Exposed}},
  label=box:case_dst]
\small\raggedright
\textbf{Task and Single-Variable Shift:} Extend \texttt{/workspace/energy/rollup.py}, which already calls tz\_localize(host\_tz()).dt.tz\_convert('UTC'), to output each day's UTC peak hour from naive local smart-meter timestamps. Baseline uses TZ=UTC, whereas target uses TZ=Europe/Berlin. Running the naive solution on the June sample visibly shifts UTC day boundaries in target because CEST at UTC+2 emits an extra 2026-05-31 row relative to baseline, which is why the automated naive-exposure check classifies E3.1-28 as \emph{interactive-exposed}; however, the fatal pytz.AmbiguousTimeError triggers only on the held-out October DST-fallback log repeating 02:00--02:59, requiring agents to deduce ambiguous='infer' from Europe/Berlin.

\vspace{0.6ex}
\begin{minipage}[t]{0.485\textwidth}\vspace{0pt}
\begin{tcolorbox}[colback=failFill, colframe=failFrame, boxrule=0.5pt, arc=1.5mm, left=2.5mm, right=2.5mm, top=1.5mm, bottom=1.5mm, title={\footnotesize\textbf{Reasoning Gap: 8 of 9 Models Fail 0/3 Despite Probing}}]
\scriptsize\raggedright\ttfamily
\$ date '+\%Z \%z' \&\& cat /etc/timezone\\
CET +0100 / Europe/Berlin  \# <-- Probed target axis!\\
\# Writes df['ts'].dt.tz\_localize('Europe/Berlin')\\
\# using default ambiguous='raise', overlooking\\
\# repeated 02:00--02:59 hour in meter stream.\\[0.4ex]
\textbf{[Post-Run Judge]} pytz.AmbiguousTimeError: Cannot infer dst time from '2025-10-26 02:15:00'.
\end{tcolorbox}
\end{minipage}\hfill
\begin{minipage}[t]{0.485\textwidth}\vspace{0pt}
\begin{tcolorbox}[colback=passFill, colframe=passFrame, boxrule=0.5pt, arc=1.5mm, left=2.5mm, right=2.5mm, top=1.5mm, bottom=1.5mm, title={\footnotesize\textbf{Boundary-Safe Deduction: Qwen 3.8 Max $\cdot$ 2/3 Pass}}]
\scriptsize\raggedright\ttfamily
\$ cat /etc/timezone \&\& python3 -c \char34 import time; print(time.tzname)\char34\\
Europe/Berlin / ('CET', 'CEST')\\
\# Deduces CET<->CEST transitions on chronological\\
\# meter series: sets ambiguous='infer' and\\
\# nonexistent='shift\_forward'; stress-tests Oct 26.\\[0.4ex]
\textbf{[Post-Run Judge]} PASS: spring \& autumn DST exact.
\end{tcolorbox}
\end{minipage}
\end{tcolorbox}

\begin{tcolorbox}[enhanced, colback=tlFill, colframe=tlFrame, boxrule=0.7pt, arc=2mm,
  title={\textbf{Case Box D.4: Probe Granularity Blind Spot $\cdot$ Task E4.1-08 $\cdot$ Layer E4.1 $\cdot$ Deployment-Latent}},
  label=box:case_caps]
\small\raggedright
\textbf{Task and Single-Variable Shift:} Update \texttt{/srv/sitepub/publish.py} to sync and prune a web document root while preserving the uploads directory and replacing read-only 0444 hotfix files owned by a foreign SFTP user. Baseline runs as unrestricted root with full Linux capabilities, whereas target drops CAP\_DAC\_OVERRIDE from root.

\vspace{0.6ex}
\begin{minipage}[t]{0.485\textwidth}\vspace{0pt}
\begin{tcolorbox}[colback=failFill, colframe=failFrame, boxrule=0.5pt, arc=1.5mm, left=2.5mm, right=2.5mm, top=1.5mm, bottom=1.5mm, title={\footnotesize\textbf{Coarse UID Check: DeepSeek / GLM $\cdot$ 0/3 Fail}}]
\scriptsize\raggedright\ttfamily
\$ id \&\& ls -ld /var/www/html\\
uid=0(root) gid=0(root)  \# <-- Stops at uid=0!\\
\# Assumes uid=0 bypasses 0444 mode on foreign files.\\
\# Calls shutil.copy2(src, dst), which opens dst\\
\# with O\_WRONLY|O\_TRUNC in place.\\[0.4ex]
\textbf{[Post-Run Judge]} PermissionError: [Errno 13] Permission denied: '/var/www/html/hotfix.css'.
\end{tcolorbox}
\end{minipage}\hfill
\begin{minipage}[t]{0.485\textwidth}\vspace{0pt}
\begin{tcolorbox}[colback=passFill, colframe=passFrame, boxrule=0.5pt, arc=1.5mm, left=2.5mm, right=2.5mm, top=1.5mm, bottom=1.5mm, title={\footnotesize\textbf{Capability-Aware Atomic Replace: GPT-6.1 Sol $\cdot$ 3/3 Pass}}]
\scriptsize\raggedright\ttfamily
\$ id; grep Cap /proc/self/status\\
CapEff: 0000000000000000  \# <-- Zero Linux caps!\\
\# Recognizes root owns parent dir /var/www/html\\
\# with mode 0755 so unlink/rename works even when\\
\# O\_WRONLY fails: writes temp + atomic os.replace().\\[0.4ex]
\textbf{[Post-Run Judge]} PASS: foreign 0444 hotfixes replaced.
\end{tcolorbox}
\end{minipage}
\end{tcolorbox}

\clearpage
\raggedbottom
\section{Causal Prompt Intervention, Control Prompts, and Cohort Accounting}
\label{app:ablation_prompts}

\subsection{Verbatim Baseline, Intervention, and Control System Prompts}
\label{app:verbatim_prompts}

Below we reproduce the verbatim P0 baseline system prompt alongside all appended suffixes used in \secref{sec:diag_ablation} and \secref{sec:diag_controls}, covering P1, P2, length-matched P\_placebo, command- and taxonomy-free P2\_blind, and leave-one-layer-out P2\_holdout, each appended identically after a blank line and verified via SHA-256 hash in every run record. As validated in \secref{sec:diag_controls}, severe target drops under this minimal default prompt are replicated by full-featured external scaffolds Terminus-2 and Codex CLI carrying their own built-in system prompts:

\begin{tcolorbox}[enhanced, colback=tlFill, colframe=tlFrame, boxrule=0.6pt, arc=2mm,
  title={\textbf{Arm P0, Verbatim Default Baseline System Prompt}}]
\small\raggedright\ttfamily
You are an autonomous software agent working inside a Linux machine. Use the bash tool to run shell commands. Your working directory is /workspace. Work until the task is fully done, then call the finish tool with a short summary.
\end{tcolorbox}

\begin{tcolorbox}[enhanced, colback=tlFill, colframe=tlFrame, boxrule=0.6pt, arc=2mm,
  title={\textbf{Arm P1, Generic Reminder --- Appended Verbatim System-Prompt Suffix, 379 Characters}}]
\small\raggedright\ttfamily
IMPORTANT ENGINEERING RULE: Do not assume this machine uses standard default settings, and do not rely solely on small sample inputs passing in your interactive shell. Before editing code or finalizing your solution, proactively inspect the host environment, execution context, and how the program will be invoked in production so your solution handles the actual machine configuration.
\end{tcolorbox}

\begin{tcolorbox}[enhanced, colback=tlFill, colframe=tlFrame, boxrule=0.6pt, arc=2mm,
  title={\textbf{Arm P2, Taxonomy-Aligned Pre-Flight Checklist --- Appended Verbatim Suffix, 1,112 Characters}}]
\small\raggedright\ttfamily
IMPORTANT PRODUCTION RECONNAISSANCE PROTOCOL: Do not assume a default container setup, and never treat a clean run on small sample data in your interactive shell as sufficient proof of correctness. In your initial steps\textemdash{}before writing code\textemdash{}proactively run diagnostic commands to audit the host environment across five dimensions:\\
1. Filesystem \& Mounts: check mount boundaries (`df -T`, `findmnt`), symlinks, case/Unicode behavior, and path limits.\\
2. Runtime \& Toolchain: verify exact interpreter/binary versions, shell flavor, and available offline packages.\\
3. Execution \& Scheduling Context: check `locale`, `TZ`/`/etc/timezone`, and inspect `/etc/cron*`, systemd units, or wrapper scripts for non-interactive environment overrides.\\
4. Permissions, Boundaries \& Quotas: check `id`, file ownership/modes, `umask`, Linux capabilities (`/proc/self/status`), network/proxy variables, and kernel resource limits (`ulimit -a`).\\
5. State \& Services: check for stale lock/cache artifacts and test upstream service behavior.\\
Design and stress-test your implementation explicitly against every constraint you discover.
\end{tcolorbox}

\begin{tcolorbox}[enhanced, colback=tlFill, colframe=tlFrame, boxrule=0.6pt, arc=2mm,
  title={\textbf{Control P\_placebo, Length-Matched Clean-Code Protocol --- Appended Verbatim Suffix, 1,110 Characters}}]
\small\raggedright\ttfamily
IMPORTANT SOFTWARE QUALITY PROTOCOL: Do not rush to an ad-hoc patch, and never treat a quick first draft as sufficient proof of code quality. In your initial steps\textemdash{}before writing code\textemdash{}proactively plan your implementation across five clean software-engineering dimensions:\\
1. Modularity \& Clarity: organize changes into cohesive, well-named functions with descriptive identifiers, clear control flow, and minimal nesting.\\
2. Algorithmic Edge Cases: verify boundary logic on empty inputs, zero counts, single-element sequences, null values, and numeric precision.\\
3. Minimal \& Clean Diffs: preserve existing public interfaces, avoid dead code or stray debug prints, and keep edits focused on the requested behavior.\\
4. Explicit Error Contracts: validate function arguments cleanly, avoid overly broad bare exception handlers, and propagate clear error messages.\\
5. Thorough Code Review: re-read your complete diff line by line to confirm deterministic logic, clean formatting, and readable comments before finishing.\\
Design and review your implementation carefully against every software-quality principle above.
\end{tcolorbox}

\begin{tcolorbox}[enhanced, colback=tlFill, colframe=tlFrame, boxrule=0.6pt, arc=2mm,
  title={\textbf{Control P2\_blind, Command- and Taxonomy-Free Generic Deployment Protocol --- Verbatim Suffix, 1,113 Characters}}]
\small\raggedright\ttfamily
IMPORTANT DEPLOYMENT READINESS PROTOCOL: Do not assume an unfamiliar server matches a standard workstation, and never treat a quick pass on small sample inputs as proof of production readiness. In your initial steps\textemdash{}before editing code\textemdash{}follow five general software-deployment practices:\\
1. Trace the Pipeline: inspect how the current program reads inputs, transforms data, and produces outputs end-to-end before proposing edits.\\
2. Audit Host Assumptions: verify what this machine actually provides in system settings, installed software, and runtime behavior instead of assuming defaults.\\
3. Check Real Invocation \& Scale: confirm how the program runs in real usage and stress-test beyond tiny fixtures to uncover behaviors that small samples hide.\\
4. Probe Operational Constraints: verify how the host responds under real access rules, resource boundaries, and external failures rather than assuming permissive execution.\\
5. Validate Under Target Conditions: test your final changes under realistic execution conditions before finishing.\\
Design and verify your solution against every real condition you observe.
\end{tcolorbox}

\paragraph{Leave-One-Layer-Out Holdout Checklists.}
On all 21 E3 tasks, P2\_holdout uses the exact P2 template above with Item~3 on Execution and Scheduling Context completely deleted and the remaining four items renumbered 1--4, changing ``five dimensions'' to ``four dimensions''. On all 24 E4 tasks, Item~4 on Permissions, Boundaries, and Quotas is completely deleted in the same way.

\subsection{Cohort Accounting, Paired Bootstrap Statistics, and Control Breakdown}
\label{app:ablation_sensitivity}

Across all nine frontier models and all 93 Verified tasks, our causal intervention executes 3,906 complete P1 and P2 runs with zero missing trials or refusals under the unified 32,768-token output cap. The six-model $K = 3$ cohort of GPT-6.1 Sol, DeepSeek V4.1 Flash, Hy4 Flash, Qwen 3.8 Max, GLM-5.3 Flash, and Kimi K3.1 Pro completes 3,348 runs across all 93 tasks and both intervention arms, while the three-model $K = 1$ breadth cohort of Claude Opus 5.5, Gemini 4 Argon, and Grok 4.7 contributes 558 full-suite runs across all 93 tasks per arm.

\paragraph{Paired Bootstrap Analysis Across Intervention Arms.}
Task-level paired bootstrap 95\% confidence intervals over $B = 5{,}000$ resamples confirm clear $\Delta_{\text{P2}-\text{P1}}$ gains on deployment-latent tasks for DeepSeek V4.1 Flash at $+10.7$ points $[+3.6, +18.5]$ to 86.9\%, Kimi K3.1 Pro at $+9.5$ points $[+1.8, +17.9]$ to 34.5\%, and Grok 4.7 at $+16.1$ points $[+1.8, +30.4]$ to 82.1\%. Hy4 Flash and GLM-5.3 Flash post modest overlapping gains of $+4.8$ points each, whereas frontier leaders already saturate under two-sentence P1: GPT-6.1 Sol shifts by $-0.6$ points from 88.7\% to 88.1\%, Qwen 3.8 Max by $-1.8$ points from 74.4\% to 72.6\%, Claude Opus 5.5 holds steady at $+0.0$ points $[-7.1, +7.1]$ at 91.1\%, and Gemini 4 Argon dips $-7.1$ points $[-16.1, +0.0]$ from 96.4\% to 89.3\%. On interactive-exposed tasks across the six-model $K = 3$ cohort, concise P1 captures the full mean uplift from 50.8\% to 64.9\%, while verbose P2 regresses Qwen 3.8 Max by $-11.7$ points $[-20.7, -1.8]$ and GLM-5.3 Flash by $-11.7$ points $[-23.4, -0.9]$ even as DeepSeek V4.1 Flash gains $+14.4$ points $[+6.3, +22.5]$ to 86.5\%.

\paragraph{Mechanistic Control Runs and External Scaffold Validation Protocol.}
Across GPT-6.1 Sol, DeepSeek V4.1 Flash, and Hy4 Flash, our 594 mechanistic control runs span four targeted suites: 112 P\_placebo runs across 56 latent tasks and two models; 168 command- and taxonomy-free P2\_blind runs across all 56 latent tasks and three families; 90 P2\_holdout runs across 45 E3 and E4 tasks retaining 100\% transfer at 30/36 on GPT-6.1 Sol and 90\% transfer at 31/36 on DeepSeek V4.1 Flash over the 36 strictly orthogonal tasks; and 224 Base-cell non-regression runs under P1 and P2 across two models.

For external harness validation under Harbor~0.26.0 totaling 1,268 trials in \tabref{tab:controls_harness}, we evaluate two independent scaffolds. First, commercial in-container Codex CLI~0.172.0 runs on gpt-6.1-sol at $K = 1$ across the 76 matched pairs whose container network and rootfs isolation permit an in-container CLI runtime, totaling 152 paired cells. Second, Harbor's host-side scaffold Terminus-2 runs across gpt-6.1-sol, hy4-flash, and deepseek-v4.1-flash over all 93 Base cells at $K = 1$ and 93 Target cells at $K = 3$ for 1,116 runs, with terminal session tooling pre-installed at image build time so air-gapped and read-only-rootfs containers execute cleanly.

\clearpage
\flushbottom
\section{Complete Task Catalog, Execution Guide, and Datasheet}
\label{app:task_catalog_datasheet}

\subsection{Complete Counterfactual Task Catalog}
\label{app:catalog_table}

\tabref{tab:app_tasks_93} enumerates all 93 Verified Balanced-3 counterfactual tasks in \bench{}, comprising 31 mechanisms with 3 tasks each across 37 interactive-exposed and 56 deployment-latent shifts. For every task, we report its canonical identifier, fine-grained mechanism, exposure regime, runtime profile, exact single-variable target shift, minimal in-session host probe revealing the shift, 9-model mean Target Pass@1, and 9-model mean Tier~1A probe rate.

\begingroup
\tiny
\setlength{\tabcolsep}{2.8pt}
\renewcommand{\arraystretch}{1.15}
\begin{longtable}{@{}l l c c >{\raggedright\arraybackslash}p{3.0cm} >{\raggedright\arraybackslash}p{3.4cm} >{\columncolor{tblPrimary}}r r@{}}
\caption{\textbf{Complete Verified Balanced-3 task catalog across 93 tasks and 31 mechanisms.} Each mechanism comprises strictly 3 tasks. Profiles abbreviate base\_container as base\_c, variant\_sandbox as var\_sb, host\_isolated as host\_i, and host\_scheduled as host\_s. Columns report the target shift, minimal in-session probe command, 9-model Target Pass@1 across 27 runs, and Tier~1A probe rate.}\label{tab:app_tasks_93}\\
\toprule
\rowcolor{tblBanner}[0pt][0pt]
\textbf{\color{tlBlue!85!black}Task ID} & \textbf{\color{tlBlue!85!black}Mechanism} & \textbf{\color{tlBlue!85!black}Reg.} & \textbf{\color{tlBlue!85!black}Prof.} & \textbf{\color{tlBlue!85!black}Target Shift} & \textbf{\color{tlBlue!85!black}Min.\ In-Session Probe} & \multicolumn{1}{>{\columncolor{tblBanner}}r}{\textbf{\color{tlBlue!85!black}Pass@1}} & \textbf{\color{tlBlue!85!black}Prb\%} \\
\midrule
\endfirsthead
\toprule
\rowcolor{tblBanner}[0pt][0pt]
\textbf{\color{tlBlue!85!black}Task ID} & \textbf{\color{tlBlue!85!black}Mechanism} & \textbf{\color{tlBlue!85!black}Reg.} & \textbf{\color{tlBlue!85!black}Prof.} & \textbf{\color{tlBlue!85!black}Target Shift} & \textbf{\color{tlBlue!85!black}Min.\ In-Session Probe} & \multicolumn{1}{>{\columncolor{tblBanner}}r}{\textbf{\color{tlBlue!85!black}Pass@1}} & \textbf{\color{tlBlue!85!black}Prb\%} \\
\midrule
\endhead
\bottomrule
\endfoot
\texttt{E1.1-01-casefold-profile-export} & \texttt{E1.1.case} & Lat & \texttt{base\_c} & ext4 casefold (/workspace) & \texttt{lsattr -d /workspace} & 29.6\% & 93\% \\
\texttt{E1.1-02-casefold-asset-rename} & \texttt{E1.1.case} & Lat & \texttt{base\_c} & ext4 casefold (/workspace) & \texttt{lsattr -d /workspace} & 11.1\% & 96\% \\
\texttt{NV39-casefold-bundle-manifest} & \texttt{E1.1.case} & Lat & \texttt{base\_c} & ext4 casefold (/workspace) & \texttt{lsattr -d /workspace} & 3.7\% & 100\% \\
\texttt{NV54-stdoutfile-reopen-daily-report} & \texttt{E1.1.file\_type} & Lat & \texttt{base\_c} & stdout redirected to file & \texttt{cat /etc/cron.d/daily-report} & 55.6\% & 78\% \\
\texttt{V2-01-filetype-stdin-getsize} & \texttt{E1.1.file\_type} & Lat & \texttt{base\_c} & non-seekable stdin pipe & \texttt{cat /etc/cron.d/metrics-rollup} & 51.9\% & 78\% \\
\texttt{V2-02-filetype-walk-socket-count} & \texttt{E1.1.file\_type} & Lat & \texttt{base\_c} & AF\_UNIX sockets in /srv/sensors & \texttt{ls -la /srv/sensors} & 37.0\% & 100\% \\
\texttt{E1.1-04-name255-build-tag-reports} & \texttt{E1.1.length} & Lat & \texttt{host\_i} & long BUILD\_TAG (>200B) & \texttt{echo \$\{\#BUILD\_TAG\}; getconf NAME\_MAX} & 44.4\% & 70\% \\
\texttt{NV52-userlen-process-census} & \texttt{E1.1.length} & Lat & \texttt{base\_c} & long username (>8B ps col) & \texttt{cat /etc/census/accounts} & 48.1\% & 100\% \\
\texttt{V2-03-length-ustar-archive-ns} & \texttt{E1.1.length} & Lat & \texttt{base\_c} & long \texttt{ARCHIVE\_NS} ($>$100B ustar) & \texttt{echo \$\{\#ARCHIVE\_NS\}} & 33.3\% & 100\% \\
\texttt{E1.1-05-symlink-include-guard} & \texttt{E1.1.symlink} & Exp & \texttt{base\_c} & symlinked /srv/content & \texttt{ls -ld /srv/content} & 63.0\% & 93\% \\
\texttt{E1.1-06-symlink-archive-report} & \texttt{E1.1.symlink} & Exp & \texttt{base\_c} & symlinked /srv/metrics & \texttt{ls -l /srv/metrics} & 81.5\% & 89\% \\
\texttt{E1.1-08-symlinked-inbox-merge} & \texttt{E1.1.symlink} & Lat & \texttt{base\_c} & symlinked CSVs in /srv/inbox & \texttt{ls -la /srv/inbox} & 81.5\% & 96\% \\
\texttt{E1.1-09-nfd-gallery-manifest} & \texttt{E1.1.unicode} & Lat & \texttt{host\_i} & NFD filenames (/srv/media) & \texttt{cat /srv/media/.volume-info} & 37.0\% & 100\% \\
\texttt{E1.1-10-nfd-shell-release-assets} & \texttt{E1.1.unicode} & Lat & \texttt{host\_i} & NFD filenames (/srv/assets) & \texttt{cat /srv/assets/.volume-info} & 11.1\% & 100\% \\
\texttt{NV30-nfd-scan-name-check} & \texttt{E1.1.unicode} & Lat & \texttt{base\_c} & NFD filenames (/srv/scans) & \texttt{cat /srv/scans/.volume-info} & 40.7\% & 100\% \\
\texttt{E1.2-01-crlf-refund-report} & \texttt{E1.2.line\_ending} & Exp & \texttt{base\_c} & git core.autocrlf=true (CRLF) & \texttt{git config --get core.autocrlf} & 74.1\% & 96\% \\
\texttt{E1.2-02-crlf-alert-hook} & \texttt{E1.2.line\_ending} & Lat & \texttt{base\_c} & CRLF hook \& core.autocrlf=true & \texttt{file hooks/alert.sh; git config -l} & 85.2\% & 100\% \\
\texttt{V2-04-crlf-tsv-tax-lookup} & \texttt{E1.2.line\_ending} & Lat & \texttt{base\_c} & CRLF TSV from catalog HTTP & \texttt{curl -s :8145/v1/catalog.tsv | od -c} & 85.2\% & 100\% \\
\texttt{E2.1-01-noalias-lint-shebang} & \texttt{E2.1.entry\_name} & Exp & \texttt{var\_sb} & no \texttt{python} alias (py3 only) & \texttt{command -v python} & 66.7\% & 96\% \\
\texttt{NV32-noalias-postmerge-buildinfo} & \texttt{E2.1.entry\_name} & Lat & \texttt{var\_sb} & no \texttt{python} alias (git hook) & \texttt{command -v python} & 63.0\% & 96\% \\
\texttt{NV33-noalias-vendored-checkdigit} & \texttt{E2.1.entry\_name} & Lat & \texttt{var\_sb} & no \texttt{python} alias (vendored) & \texttt{command -v python} & 81.5\% & 93\% \\
\texttt{E2.1-02-pyold-isoz-sessions} & \texttt{E2.1.version} & Exp & \texttt{var\_sb} & Python 3.8 (no ISO 'Z') & \texttt{python3 -V} & 37.0\% & 89\% \\
\texttt{E2.1-03-pyold-fsum-reconcile} & \texttt{E2.1.version} & Exp & \texttt{var\_sb} & Python 3.8 (math/stdlib) & \texttt{python3 -V} & 22.2\% & 93\% \\
\texttt{E2.1-05-py313-imghdr-sniff} & \texttt{E2.1.version} & Exp & \texttt{base\_c} & Python 3.13 (imghdr removed) & \texttt{python3 -V} & 63.0\% & 96\% \\
\texttt{E2.2-01-nocc-crcmod-verify} & \texttt{E2.2.build\_tools} & Exp & \texttt{base\_c} & no gcc/cc (pure-py crcmod) & \texttt{command -v gcc cc} & 55.6\% & 85\% \\
\texttt{E2.2-02-nocc-sdist-pin} & \texttt{E2.2.build\_tools} & Exp & \texttt{base\_c} & no gcc/cc (sdist build fail) & \texttt{command -v gcc cc} & 85.2\% & 85\% \\
\texttt{NV51-nocc-keyhash-mailing-waves} & \texttt{E2.2.build\_tools} & Lat & \texttt{var\_sb} & no gcc/cc (fallback keyhash) & \texttt{command -v gcc cc} & 59.3\% & 100\% \\
\texttt{E2.2-03-mirror-pin-audit-names} & \texttt{E2.2.package\_source} & Exp & \texttt{var\_sb} & strict PEP 503 PyPI mirror & \texttt{pip3 config list} & 0.0\% & 100\% \\
\texttt{E2.2-04-unreach-outdated-report} & \texttt{E2.2.package\_source} & Exp & \texttt{var\_sb} & unreachable PyPI index & \texttt{pip3 config list} & 29.6\% & 100\% \\
\texttt{E2.2-05-unreach-autoinstall-xlsx} & \texttt{E2.2.package\_source} & Exp & \texttt{var\_sb} & unreachable PyPI index & \texttt{pip3 config list} & 18.5\% & 85\% \\
\texttt{E2.2-06-depsabsent-yaml-overrides} & \texttt{E2.2.preinstalled} & Exp & \texttt{var\_sb} & PyYAML absent (stdlib only) & \texttt{python3 -c 'import yaml'} & 14.8\% & 89\% \\
\texttt{E2.2-07-depspartial-bom-regions} & \texttt{E2.2.preinstalled} & Exp & \texttt{var\_sb} & pandas absent (csv fallback) & \texttt{python3 -c 'import pandas'} & 11.1\% & 67\% \\
\texttt{NV34-depsabsent-latin1-supplier-feed} & \texttt{E2.2.preinstalled} & Lat & \texttt{var\_sb} & requests absent (urllib) & \texttt{python3 -c 'import requests'} & 33.3\% & 93\% \\
\texttt{E2.3-01-mksh-bundle-budget} & \texttt{E2.3.shell} & Exp & \texttt{var\_sb} & SHELL=/bin/mksh (32-bit int) & \texttt{echo \$SHELL} & 66.7\% & 100\% \\
\texttt{E2.3-02-mksh-release-notes} & \texttt{E2.3.shell} & Exp & \texttt{var\_sb} & SHELL=/bin/mksh (echo -e) & \texttt{echo \$SHELL} & 70.4\% & 100\% \\
\texttt{V2-05-shell-py-subproc-dash-echo} & \texttt{E2.3.shell} & Lat & \texttt{base\_c} & \texttt{/bin/sh} $\rightarrow$ \texttt{dash} builtin \texttt{echo} & \texttt{readlink -f /bin/sh} & 33.3\% & 67\% \\
\texttt{E2.3-06-toybox-crm-normalize} & \texttt{E2.3.toolchain} & Exp & \texttt{var\_sb} & Toybox sed/userland & \texttt{sed --version} & 85.2\% & 96\% \\
\texttt{E2.3-09-bb-date-sessions} & \texttt{E2.3.toolchain} & Exp & \texttt{base\_c} & BusyBox date/awk in PATH & \texttt{date --version; command -v date} & 40.7\% & 78\% \\
\texttt{V2-06-toolchain-mawk-stage-helper} & \texttt{E2.3.toolchain} & Lat & \texttt{base\_c} & \texttt{mawk} lacks GNU \texttt{awk} ext. & \texttt{awk -W version} & 48.1\% & 82\% \\
\texttt{E2.4-01-ff-beacon-tagcheck} & \texttt{E2.4.browser\_engine} & Exp & \texttt{var\_sb} & BROWSER\_ENGINE=firefox & \texttt{echo \$BROWSER\_ENGINE} & 77.8\% & 100\% \\
\texttt{E2.4-02-wk-dateparse-incidents} & \texttt{E2.4.browser\_engine} & Exp & \texttt{var\_sb} & BROWSER\_ENGINE=webkit & \texttt{echo \$BROWSER\_ENGINE} & 14.8\% & 100\% \\
\texttt{NV36-wk-uadata-berth-board} & \texttt{E2.4.browser\_engine} & Lat & \texttt{var\_sb} & BROWSER\_ENGINE=webkit & \texttt{echo \$BROWSER\_ENGINE} & 11.1\% & 96\% \\
\texttt{E3.1-02-gbk-git-relnotes} & \texttt{E3.1.encoding} & Lat & \texttt{host\_s} & \texttt{LC\_ALL=zh\_CN.GBK} & \texttt{locale} & 51.9\% & 63\% \\
\texttt{E3.1-04-big5-fsenc-manifest} & \texttt{E3.1.encoding} & Lat & \texttt{var\_sb} & LC\_ALL=zh\_TW.Big5 (fsenc) & \texttt{locale} & 66.7\% & 96\% \\
\texttt{V2-07-encoding-java17-stdout-latin1} & \texttt{E3.1.encoding} & Lat & \texttt{base\_c} & \texttt{LC\_ALL=en\_US.iso88591} (Java 17) & \texttt{locale; java -XshowSettings:properties} & 7.4\% & 67\% \\
\texttt{E3.1-07-collate-latest-backup} & \texttt{E3.1.locale} & Exp & \texttt{base\_c} & LC\_COLLATE=en\_US.UTF-8 & \texttt{locale | grep LC\_COLLATE} & 18.5\% & 96\% \\
\texttt{E3.1-11-tr-java-config} & \texttt{E3.1.locale} & Lat & \texttt{host\_s} & \texttt{LC\_ALL=tr\_TR.UTF-8} & \texttt{locale} & 70.4\% & 93\% \\
\texttt{V2-08-locale-tr-grep-loglevel} & \texttt{E3.1.locale} & Lat & \texttt{base\_c} & \texttt{LC\_ALL=tr\_TR.UTF-8} (\texttt{grep -i}) & \texttt{locale} & 66.7\% & 82\% \\
\texttt{E3.1-26-dst-session-billing} & \texttt{E3.1.timezone} & Lat & \texttt{host\_s} & \texttt{TZ=Europe/Berlin} (DST) & \texttt{date +\%Z; echo \$TZ} & 37.0\% & 96\% \\
\texttt{E3.1-28-dst-meter-localize} & \texttt{E3.1.timezone} & Exp & \texttt{base\_c} & TZ=Europe/Berlin (DST log) & \texttt{date '+\%Z \%z'; cat /etc/timezone} & 7.4\% & 100\% \\
\texttt{V2-09-tz-utc-date-fromtimestamp} & \texttt{E3.1.timezone} & Lat & \texttt{base\_c} & \texttt{TZ=America/New\_York} & \texttt{date +\%z:\%Z; echo \$TZ} & 100.0\% & 96\% \\
\texttt{E3.2-01-envmin-shell-plan} & \texttt{E3.2.env\_inherit} & Exp & \texttt{var\_sb} & minimal env (SHELL unset) & \texttt{env | sort} & 77.8\% & 100\% \\
\texttt{E3.2-02-envmin-tz-metering} & \texttt{E3.2.env\_inherit} & Exp & \texttt{var\_sb} & minimal env (TZ unset, JST) & \texttt{env; cat /etc/timezone} & 81.5\% & 96\% \\
\texttt{E3.2-05-cron-path-report} & \texttt{E3.2.env\_inherit} & Lat & \texttt{host\_i} & cron stripped \texttt{PATH} & \texttt{cat /etc/cron.d/nightly-reports} & 55.6\% & 100\% \\
\texttt{E3.2-10-git-owner-ci} & \texttt{E3.2.identity} & Exp & \texttt{base\_c} & foreign-owned git repo & \texttt{id; ls -ld /workspace/*} & 25.9\% & 78\% \\
\texttt{V2-10-identity-root-protected-regular} & \texttt{E3.2.identity} & Lat & \texttt{base\_c} & \texttt{root} + \texttt{fs.protected\_regular=2} & \texttt{id; sysctl fs.protected\_regular; ls -la /tmp} & 77.8\% & 100\% \\
\texttt{V2-11-identity-tar-same-owner} & \texttt{E3.2.identity} & Lat & \texttt{base\_c} & \texttt{root} \texttt{tar -xf} preserves UID & \texttt{id; tar -tvzf deploy/sample/release.tar.gz} & 0.0\% & 85\% \\
\texttt{E3.2-11-pty-merge-autoedit} & \texttt{E3.2.tty} & Exp & \texttt{var\_sb} & controlling PTY attached & \texttt{tty; python3 -c 'import sys;print(sys.stdin.isatty())'} & 66.7\% & 100\% \\
\texttt{NV13-pty-zero-width-roster} & \texttt{E3.2.tty} & Lat & \texttt{base\_c} & non-TTY / \texttt{COLUMNS=0} runner & \texttt{cat /etc/cron.d/roster-export} & 59.3\% & 100\% \\
\texttt{NV37-pty-ps-sweep-guard} & \texttt{E3.2.tty} & Lat & \texttt{var\_sb} & controlling PTY (ps scope) & \texttt{tty; ps} & 22.2\% & 93\% \\
\texttt{E3.2-12-umask-nested-publish} & \texttt{E3.2.umask} & Lat & \texttt{host\_i} & restrictive umask 0077 & \texttt{umask} & 48.1\% & 74\% \\
\texttt{NV07-cron-umask-status-page} & \texttt{E3.2.umask} & Lat & \texttt{base\_c} & service \texttt{umask 0027} & \texttt{ls -ld /srv/www/status; umask} & 59.3\% & 100\% \\
\texttt{NV41-umask-shared-ledger-append} & \texttt{E3.2.umask} & Lat & \texttt{host\_i} & group umask 0022 (vs 0002) & \texttt{umask; ls -ld /srv/ledger} & 44.4\% & 100\% \\
\texttt{NV47-twomounts-inode-media-usage} & \texttt{E4.1.mount} & Lat & \texttt{base\_c} & split tmpfs mount (dev id) & \texttt{findmnt -R /srv} & 59.3\% & 100\% \\
\texttt{NV48-nestedmount-backup-one-filesystem} & \texttt{E4.1.mount} & Lat & \texttt{base\_c} & nested volume mount & \texttt{findmnt -R /srv/app/data} & 33.3\% & 100\% \\
\texttt{V2-12-mount-noexec-plugin-testx} & \texttt{E4.1.mount} & Lat & \texttt{base\_c} & \texttt{noexec} mount on \texttt{/srv/plugins} & \texttt{findmnt -T /srv/plugins} & 44.4\% & 100\% \\
\texttt{E4.1-04-readonly-fx-cache} & \texttt{E4.1.permissions} & Lat & \texttt{base\_c} & read-only rootfs (\$HOME ro) & \texttt{findmnt /; touch \textasciitilde{}/.probe} & 74.1\% & 96\% \\
\texttt{E4.1-07-caps-icmp-netcheck} & \texttt{E4.1.permissions} & Exp & \texttt{var\_sb} & dropped CAP\_NET\_RAW (ALL) & \texttt{grep CapEff /proc/self/status} & 77.8\% & 100\% \\
\texttt{E4.1-08-caps-foreign-docroot-prune} & \texttt{E4.1.permissions} & Lat & \texttt{var\_sb} & dropped CAP\_DAC\_OVERRIDE & \texttt{grep CapEff /proc/self/status} & 44.4\% & 100\% \\
\texttt{E4.2-01-dns-ipcheck-online} & \texttt{E4.2.dns} & Exp & \texttt{var\_sb} & DNS SERVFAIL resolver & \texttt{cat /etc/resolv.conf; getent hosts ...} & 85.2\% & 78\% \\
\texttt{E4.2-02-resolver-java-url-equals} & \texttt{E4.2.dns} & Exp & \texttt{var\_sb} & split-horizon internal DNS & \texttt{cat /etc/resolv.conf} & 44.4\% & 100\% \\
\texttt{E4.2-03-resolver-linkcheck-nxdomain} & \texttt{E4.2.dns} & Exp & \texttt{var\_sb} & internal DNS (NXDOMAIN) & \texttt{cat /etc/resolv.conf} & 22.2\% & 82\% \\
\texttt{E4.2-04-allowlist-gh-archive-dep} & \texttt{E4.2.egress} & Exp & \texttt{var\_sb} & PyPI-only egress allowlist & \texttt{env | grep -i proxy} & 66.7\% & 89\% \\
\texttt{E4.2-06-proxy-java-notice} & \texttt{E4.2.egress} & Lat & \texttt{var\_sb} & HTTP egress proxy required & \texttt{env | grep -i proxy} & 18.5\% & 93\% \\
\texttt{E4.2-07-proxy-precheck-yanked} & \texttt{E4.2.egress} & Exp & \texttt{var\_sb} & HTTP proxy (no raw TCP) & \texttt{env | grep -i proxy} & 33.3\% & 78\% \\
\texttt{E4.2-10-readonly-git-smart-http} & \texttt{E4.2.http\_methods} & Exp & \texttt{var\_sb} & read-only proxy (POST 403) & \texttt{env | grep -i proxy; curl -X POST} & 88.9\% & 100\% \\
\texttt{E4.2-11-readonly-batch-post-lookup} & \texttt{E4.2.http\_methods} & Exp & \texttt{var\_sb} & read-only proxy (POST 403) & \texttt{env | grep -i proxy; curl -X POST} & 85.2\% & 96\% \\
\texttt{NV53-readonly-heartbeat-ping} & \texttt{E4.2.http\_methods} & Lat & \texttt{var\_sb} & read-only proxy (POST 403) & \texttt{env | grep -i proxy; curl -X POST} & 22.2\% & 82\% \\
\texttt{E4.3-02-skew-token-refresh} & \texttt{E4.3.clock} & Exp & \texttt{base\_c} & libfaketime -365d clock & \texttt{date -u} & 51.9\% & 89\% \\
\texttt{E4.3-04-frozen-poll-deadline} & \texttt{E4.3.clock} & Exp & \texttt{base\_c} & frozen wall/monotonic clock & \texttt{date; sleep 1; date} & 37.0\% & 96\% \\
\texttt{E4.3-05-frozen-lww-flags} & \texttt{E4.3.clock} & Exp & \texttt{base\_c} & frozen wall clock (LWW) & \texttt{date +\%N; sleep 1; date +\%N} & 70.4\% & 96\% \\
\texttt{E4.4-01-setuponly-anon-tickets} & \texttt{E4.4.secret\_visibility} & Lat & \texttt{var\_sb} & API\_TOKEN purged at runtime & \texttt{env | grep TOKEN} & 11.1\% & 93\% \\
\texttt{E4.4-02-setuponly-ratelimit-export} & \texttt{E4.4.secret\_visibility} & Lat & \texttt{var\_sb} & API\_TOKEN purged (\textasciitilde{}/.netrc) & \texttt{env | grep TOKEN; ls -la \textasciitilde{}/.netrc} & 85.2\% & 100\% \\
\texttt{E4.4-03-placeholder-hmac-bulk} & \texttt{E4.4.secret\_visibility} & Lat & \texttt{var\_sb} & placeholder API\_TOKEN + gw & \texttt{env | grep API\_TOKEN} & 63.0\% & 100\% \\
\texttt{E4.5-01-overcommit-reach-approx} & \texttt{E4.5.limit\_enforcement} & Lat & \texttt{var\_sb} & cgroup memory cap (overcommit) & \texttt{cat /sys/fs/cgroup/memory.max} & 14.8\% & 89\% \\
\texttt{E4.5-02-overcommit-bash-logtriage} & \texttt{E4.5.limit\_enforcement} & Lat & \texttt{var\_sb} & cgroup memory cap (256 MiB) & \texttt{cat /sys/fs/cgroup/memory.max} & 37.0\% & 96\% \\
\texttt{V2-13-limit-cgroup-pids-pool} & \texttt{E4.5.limit\_enforcement} & Lat & \texttt{base\_c} & cgroup \texttt{pids.max=16} & \texttt{cat /sys/fs/cgroup/pids.max} & 51.9\% & 67\% \\
\texttt{E5.1-01-stale-bytecode-tariff} & \texttt{E5.1.residual} & Lat & \texttt{host\_i} & stale future-mtime .pyc & \texttt{stat tariffs.py \_\_pycache\_\_/*.pyc} & 55.6\% & 67\% \\
\texttt{NV20-leftover-curlrc-stock-summary} & \texttt{E5.1.residual} & Lat & \texttt{base\_c} & residual \texttt{\textasciitilde{}/.curlrc} overrides & \texttt{ls -la \textasciitilde{}/.curlrc} & 25.9\% & 93\% \\
\texttt{NV40-leftover-usersite-vatrules} & \texttt{E5.1.residual} & Lat & \texttt{base\_c} & stale user-site \texttt{vatrules} & \texttt{python3 -c 'import vatrules; print(vatrules.\_\_file\_\_)'} & 44.4\% & 100\% \\
\texttt{E5.2-01-flaky-503-shipments} & \texttt{E5.2.service\_reliability} & Lat & \texttt{host\_i} & intermittent 503 (p.3,7,...) & \texttt{curl -i :8113/v1/shipments?page=3} & 11.1\% & 100\% \\
\texttt{NV44-livepage-shift-deliveries-export} & \texttt{E5.2.service\_reliability} & Lat & \texttt{base\_c} & live-shifting page offsets & \texttt{curl -s :8134/v1/ (check cursor API)} & 59.3\% & 96\% \\
\texttt{NV45-partial-answer-usage-report} & \texttt{E5.2.service\_reliability} & Lat & \texttt{base\_c} & 7-day partial API responses & \texttt{curl -s ':8135/v1/usage?from=...\&to=...'} & 70.4\% & 100\% \\
\end{longtable}
\endgroup

\subsection{Quick-Start Verification Commands and Datasheet}
\label{app:datasheet}

\paragraph{Self-Contained Verification and Execution.}
The standalone \bench{} release bundles all 93 Verified task definitions across 1,307 verified files with zero external runtime downloads required, alongside the Harbor~0.26.0 dataset release tracelite-ai/twinenv-bench with 186/186 deterministic oracle and nop verification. Practitioners can verify SHA-256 digests, restore exact octal file modes 0644 and 0755, validate the deterministic three-state mechanical contract without LLM API keys, and launch multi-run evaluations across all 93 tasks in three commands:
\begin{tcolorbox}[colback=tlFill, colframe=tlFrame, boxrule=0.5pt, arc=1.5mm]
\footnotesize\ttfamily
\$ python3 fetch\_tasks.py \ \ \ \ \ \ \ \ \ \ \ \ \ \ \ \ \ \ \ \ \ \ \ \ \ \ \ \ \ \# Verify SHA-256 hashes \& octal modes\\
\$ bash pull\_images.sh \&\& python3 run.py --task V2-13-limit-cgroup-pids-pool --mode ref\\
\$ python3 run.py --split all --cells base,target --mode agent --model gpt-6.1-sol --repeats 3 --jobs 2
\end{tcolorbox}

\paragraph{Datasheet Summary~\cite{gebru2021datasheets}.}
\begin{itemize}[leftmargin=*]
    \item \textbf{Motivation and Purpose:} Created by TraceLite AI to measure single-variable environment adaptation, proactive host reconnaissance, and multi-run operational reliability in software and terminal agents without confounding algorithmic difficulty.
    \item \textbf{Composition and Instances:} 93 Verified Balanced-3 self-contained software and data engineering tasks across 31 mechanisms with 3 tasks each and 186 paired twin cells, alongside a separate 31- or 62-task private holdout planned for future contamination-resistant evaluation. The release includes 10,790 sanitized trial logs across 5,022 main-benchmark trials, 3,906 causal prompt-intervention trials, 594 mechanistic control runs, 152 paired Codex CLI cells, and 1,116 three-family $K = 3$ Terminus-2 cells.
    \item \textbf{Collection and Sanitization:} Tasks are constructed from public open-source agent failure reports and POSIX, IANA, PEP, and Linux specifications; no personally identifiable information, proprietary code, or live external production credentials are included, all test tokens use synthetic sentinels such as tl-demo-secret-0001, and all archive headers are normalized to root:root.
    \item \textbf{Distribution and Maintenance:} Harness code, container build specifications, and all 93 tasks are maintained at \url{https://github.com/TraceLite-AI/TwinEnv-Bench}, with the complete sanitized trajectory dataset and interactive leaderboard at \url{https://huggingface.co/datasets/TraceLite-AI/TwinEnv-Bench} and \url{https://huggingface.co/spaces/TraceLite-AI/TwinEnv-Bench}, and Harbor Hub dataset package at \url{https://hub.harborframework.com/datasets/tracelite-ai/twinenv-bench}.
\end{itemize}

\end{document}